%% file: sn-article.tex
\documentclass[pdflatex,sn-nature]{sn-jnl}

\usepackage{graphicx}%
\usepackage{multirow}%
\usepackage{amsmath,amssymb,amsfonts}%
\usepackage{amsthm}%
\usepackage{mathrsfs}%
\usepackage[title]{appendix}%
\usepackage{xcolor}%
\usepackage{textcomp}%
\usepackage{manyfoot}%
\usepackage{booktabs}%
\usepackage{algorithm}%
\usepackage{algorithmicx}%
\usepackage{algpseudocode}%
\usepackage{listings}%

\usepackage{graphicx}%
\usepackage{multirow}%
\usepackage{amsmath,amssymb,amsfonts}%
\usepackage{amsthm}%
\usepackage{mathrsfs}%
\usepackage[title]{appendix}%
\usepackage{xcolor}%
\usepackage{textcomp}%
\usepackage{manyfoot}%
\usepackage{booktabs}%
\usepackage{algorithm}%
\usepackage{algorithmicx}%
\usepackage{algpseudocode}%
\usepackage{listings}%
\usepackage{longtable} 
\usepackage{breakurl}
\usepackage{caption}
\usepackage{booktabs}  
\usepackage{xurl}      
\usepackage{array}
\usepackage{hyperref}
\usepackage{longtable}
\usepackage{makecell}
\usepackage{tcolorbox}
\usepackage{colortbl}
\usepackage{color}
\usepackage{adjustbox}
\usepackage{geometry}
\AddToHook{cmd/addressfont/after}{\leftskip=0pt\relax\raggedright}
\usepackage{changepage}
\usepackage{threeparttable}
\usepackage[figuresright]{rotating}
\usepackage{pdflscape}
\usepackage{placeins}
\usepackage{afterpage}
\AddToHook{cmd/printabstract/before}{\clearpage}
\usepackage[sectionbib]{chapterbib}

\newtcolorbox{myframed}{
    colback=lightgray!20,  
    colframe=white,        
    boxrule=0pt,           
    arc=0pt,               
    left=3pt,              
    right=6pt,             
    top=6pt,               
    bottom=6pt             
}

\theoremstyle{thmstyleone}%
\theoremstyle{thmstyletwo}%

\theoremstyle{thmstylethree}%

\newcommand{\ModelName}{PathMarker}


\NewDocumentEnvironment{breakablefigure}{O{0 0 0 0} m m m +b}{%
  \afterpage{%
    \begingroup
    {\centering
      \includegraphics[width=\textwidth,trim=#1,clip,keepaspectratio]{#2}\par}%
    \refstepcounter{figure}%
    \phantomsection%
    \label{#3}%
    \small%
    \vspace{6pt}%
    \noindent\textbf{Fig.~\thefigure\ #4} #5\par
    \normalsize\addvspace{18pt}%
    \endgroup
  }%
}{}

\begin{document}
\input{sections/frontmatter.tex}

\include{sections/main_text}
\include{sections/supplementary_information}





\end{document}

%% file: sections/frontmatter.tex
\title[A Unified Foundation Model for Quantitative Tumor Profiling and Interpretable Biomarker Discovery]{A Unified Foundation Model for Quantitative Tumor Profiling and Interpretable Biomarker Discovery}


\author[1]{\fnm{Qian} \sur{Zeng}}
\equalcont{These authors contributed equally to this work.}
\author[1]{\fnm{Dejia} \sur{Cai}}
\equalcont{These authors contributed equally to this work.}
\author[1]{\fnm{Junlin} \sur{Hou}}
\author[1]{\fnm{Yihui} \sur{Wang}}
\author[1]{\fnm{Yingxue} \sur{Xu}}
\author[2,3]{\fnm{Hongxuan} \sur{Tan}}
\author[4,5]{\fnm{Danyi} \sur{Li}}
\author[4,5]{\fnm{Zhengyu} \sur{Zhang}}
\author[1]{\fnm{Zhixuan} \sur{Chen}}
\author[1]{\fnm{Ling} \sur{Liang}}
\author[1]{\fnm{Jiabo} \sur{Ma}}
\author[1]{\fnm{Fengtao} \sur{Zhou}}
\author[1]{\fnm{Linshan} \sur{Wu}}
\author[1]{\fnm{Yu} \sur{Cai}}
\author[1]{\fnm{Ali} \sur{Abdollahi}}
\author[1]{\fnm{Siyuan} \sur{Duan}}
\author[1]{\fnm{Yuxi} \sur{Chen}}
\author[1]{\fnm{Sylvia Yan Shan} \sur{Chung}}
\author[6]{\fnm{Yali} \sur{Xu}}
\author[7]{\fnm{Lijuan} \sur{Qu}}
\author[8]{\fnm{Zhenhui} \sur{Li}}
\author[9]{\fnm{Qing} \sur{Chen}}
\author[9]{\fnm{Xiuming} \sur{Zhang}}
\author[4,5]{\fnm{Li} \sur{Liang}}
\author[2,3]{\fnm{Ronald Cheong Kin} \sur{Chan}}
\author*[1,10,11,12,13,14]{\fnm{Hao} \sur{Chen}}\email{jhc@ust.hk}

\affil[1]{\orgdiv{Department of Computer Science and Engineering}, \orgname{Hong Kong University of Science and Technology}, \orgaddress{\city{Hong Kong}, \country{China}}}

\affil[2]{\orgdiv{Department of Anatomical and Cellular Pathology}, \orgname{The Chinese University of Hong Kong}, \orgaddress{\city{Hong Kong SAR}, \country{China}}}

\affil[3]{\orgdiv{Pathology Artificial Intelligence Development and Assessment Laboratory, State Key Laboratory of Translational Oncology}, \orgname{The Chinese University of Hong Kong}, \orgaddress{\city{Hong Kong SAR}, \country{China}}}

\affil[4]{\orgdiv{Department of Pathology, Nanfang Hospital}, \orgname{Southern Medical University}, \orgaddress{\city{Guangzhou}, \country{China}}}

\affil[5]{\orgdiv{Department of Pathology, School of Basic Medical Sciences}, \orgname{Southern Medical University}, \orgaddress{\city{Guangzhou}, \country{China}}}

\affil[6]{\orgdiv{Department of Pathology}, \orgname{Shandong Provincial Hospital affiliated to Shandong First Medical University}, \orgaddress{\city{Ji'nan}, \country{China}}}

\affil[7]{\orgdiv{Department of Pathology}, \orgname{The 900th Hospital of Joint Logistic Support Force, PLA}, \orgaddress{\city{Fuzhou}, \state{Fujian}, \postcode{350001}, \country{China}}}

\affil[8]{\orgdiv{Department of Radiology}, \orgname{The Third Affiliated Hospital of Kunming Medical University, Yunnan Cancer Hospital}, \orgaddress{\city{Kunming}, \country{China}}}

\affil[9]{\orgdiv{Department of Pathology}, \orgname{The First Affiliated Hospital, School of Medicine, Zhejiang University}, \orgaddress{\city{Hangzhou}, \country{China}}}

\affil[10]{\orgdiv{Department of Chemical and Biological Engineering}, \orgname{Hong Kong University of Science and Technology}, \orgaddress{\city{Hong Kong}, \country{China}}}

\affil[11]{\orgdiv{Division of Life Science}, \orgname{Hong Kong University of Science and Technology}, \orgaddress{\city{Hong Kong}, \country{China}}}

\affil[12]{\orgname{HKUST Shenzhen-Hong Kong Collaborative Innovation Research Institute}, \orgaddress{\city{Futian, Shenzhen}, \country{China}}}

\affil[13]{\orgdiv{State Key Laboratory of Nervous System Disorders}, \orgname{The Hong Kong University of Science and Technology}, \orgaddress{\city{Hong Kong}, \country{China}}}

\affil[14]{\orgdiv{SIAT-HKUST Joint Laboratory for Brain Science}, \orgname{The Hong Kong University of Science and Technology}, \orgaddress{\city{Hong Kong}, \country{China}}}


\abstract{
Histopathology images capture tissue architecture and cellular organization that reflect tumor biology and clinical outcomes, yet quantifying these patterns at scale remains challenging.
Here we present \ModelName{}, a promptable pathology foundation model pretrained on 3.86 million image--concept pairs by aligning image regions with hierarchical pathology concepts in hyperbolic space.
Across 46 datasets, \ModelName{} outperformed the strongest foundation model baselines by 7.0 and 6.3 percentage points (pp) in mean Dice for tissue and cellular structures, respectively.
These gains were particularly pronounced for challenging targets, reaching 20.5 pp for highly irregular tissues, 15.0 pp for small cells and 13.2 pp for densely packed cells.
Building on \ModelName{}, we developed a scalable framework that transforms segmentation results into quantitative tumor profiles for clinical prediction and biomarker discovery.
Across 17 clinical cohorts comprising 8,863 patients with breast, colorectal, thyroid and gastric cancers, the framework identified a total of 165 task-specific biomarkers for predicting ER, PR and HER2 status, molecular subtype, pathological stage, mismatch repair status, BRAF mutation status and survival.
The resulting biomarker panels predicted overall and disease-free survival in independent external cohorts (C-indices up to 0.76), with individual spatial immune biomarkers also demonstrating high prognostic value.
Notably, among patients with stage III colorectal cancer, the association between adjuvant chemotherapy and survival varied with tumor--lymphocyte proximity (interaction {\unboldmath $P < 0.01$}), with longer survival observed in treated patients with low proximity.
These findings establish \ModelName{} as a foundation for quantitative tumor profiling and systematic biomarker discovery from routine histology.
}




%% file: sections/main_text.tex
\maketitle
\input{sections/introduction.tex}
\input{sections/results.tex}

\FloatBarrier
\input{sections/discussion.tex}
\input{sections/methods.tex}

\input{sections/data_availability.tex}
\input{sections/code_availability.tex}
\input{sections/funding_acknowledgement.tex}
\input{sections/author_contributions.tex}

\backmatter

\section*{Declarations}
The authors have no conflicts of interest to declare.

\bibliographystyle{bst/sn-nature}
\bibliography{sn-bibliography}

%% file: sections/introduction.tex
\section{Introduction}\label{sec:introduction}
Pathology remains the gold standard for cancer diagnosis, providing the morphological foundation of clinical oncology~\cite{campanella2019clinical}.
Beyond routine visual assessment, computational pathology has shown that hematoxylin and eosin (H\&E)-stained images contain rich visual signals that enable the prediction of transcriptomic profiles, clinical outcomes, and even treatment response~\cite{schmauch2020rnaseq,fu2020pancancer,wang2022tilinteraction}.
However, translating these complex tissue architectures into interpretable biological insights requires accurate quantitative profiling of the tumor microenvironment~\cite{diao2021hif,saltz2018spatial}.

Recent quantitative workflows have derived interpretable pathomic features for prognostic stratification, molecular characterization and spatial biomarker discovery across cancers~\cite{diao2021hif,amgad2024hips,liang2026pathprism,li2026canvas}.
However, extending the measurement process to new cancers or biological targets can still require additional annotations and specialized model training~\cite{liang2026pathprism,li2026canvas,amgad2024hips,li2026lsr}.
Moving toward a general biomedical analysis framework therefore calls for a robust, unified segmentation model that supports tissue and cellular measurements across scales and cancer types.
Such a foundation would facilitate the adaptation of quantitative analyses and task-specific biomarker discovery to new clinical or biological questions.

The emergence of deep learning is transforming pathology image segmentation~\cite{ronneberger2015unet,isensee2021nnunet,graham2020hovernet,stringer2021cellpose}.
Early efforts focused on specialist models designed for specific tasks or datasets~\cite{ronneberger2015unet,isensee2021nnunet,graham2020hovernet,stringer2021cellpose,greenwald2021mesmer}.
While these models achieve high accuracy on their training data, the immense structural diversity in real-world clinical practice severely limits their broader application~\cite{vu2019methods,kumar2017dataset}.
Foundation models have emerged as a powerful data-driven paradigm to overcome this limitation~\cite{kirillov2023segmentanything,cheng2023sammed2d,ma2024medsam,zhao2025biomedparse}.
By training on millions of medical images, promptable frameworks such as MedSAM and BiomedParse have made significant strides toward universal segmentation, enabling users to extract specific anatomical structures using simple text or bounding-box prompts~\cite{ma2024medsam,zhao2025biomedparse}.
This success has inspired the translation of this scalable strategy to pathology through domain-specific models~\cite{zhang2023sampath,chen2025pathsegmentor,liang2026vistapath}, which adapt these interactive architectures to segment diverse tissue and cellular compartments in histology.
For example, PathSegmentor leveraged 275k image--mask--label triplets for text-guided pathology segmentation~\cite{chen2025pathsegmentor}.
Pushing this paradigm further, VISTA-PATH utilizes over 1.6 million triplets to facilitate class-aware segmentation, integrating text and bounding-box prompts for interactive refinement~\cite{liang2026vistapath}.
However, their reliance on dense pixel-level annotations limits the scale and breadth of segmentation training~\cite{zhao2025biomedparse,chen2025pathsegmentor,liang2026vistapath}.

In parallel, recent advances in general-purpose pathology foundation models have demonstrated the value of large-scale pretraining on diverse pathology data~\cite{chen2024uni,lu2024conch,huang2023plip,vorontsov2023virchow,zimmermann2024virchow2,ma2024gpfm}.
By scaling up on millions of pathology data, these models learn transferable representations for image- and slide-level analysis~\cite{chen2024uni,lu2024conch,xiang2025musk,ma2024gpfm,ding2024titan}.
Despite the respective successes of pathology segmentation models and general-purpose foundation models, these two lines of work remain largely disconnected~\cite{chen2024uni,lu2024conch,chen2025pathsegmentor}.
Segmentation models remain dependent on manually annotated datasets, whereas large-scale pretraining paradigms typically lack dense prediction capabilities~\cite{chen2024uni,lu2024conch,chen2025pathsegmentor}.
These limitations constrain the use of off-the-shelf models as a unified foundation for a quantitative biomedical analysis framework.

To address this gap, we present \ModelName{}, a pathology segmentation foundation model pretrained on large-scale pathology images paired with fine-grained textual descriptions. Beyond segmentation, we build on \ModelName{} to establish a scalable framework for quantitative tumor profiling and interpretable biomarker discovery. Our main contributions are as follows:

\begin{itemize}

\item We curate a pretraining corpus of 2 million pathology images and 3.86 million image--concept pairs spanning 153 concepts and 27 anatomical sites. We further assemble a comprehensive segmentation benchmark comprising 378,425 image--concept--mask triplets covering 141 concepts across 42 anatomical sites.

\item We develop a fine-grained pretraining paradigm that aligns image regions with pathology concepts. By encoding parent--child relationships among pathology concepts through a hyperbolic hierarchy objective, the model preserves semantic correlations between related concepts and their corresponding image regions, bridging vision--language pretraining and semantically aware segmentation.

\item Across 46 datasets, \ModelName{} improves mean Dice over the strongest foundation models by 7.0~pp for tissue structures and 6.3~pp for cellular structures. In the most challenging morphologies, \ModelName{} leads the strongest models by 20.5~pp for irregular tissues, 15.0~pp for tiny cellular instances and 13.2~pp for densely packed cells.

\item We establish a scalable framework built on \ModelName{} for tumor profiling and biomarker discovery, evaluated across 16 clinical tasks involving 8,863 patients with breast, colorectal, thyroid and gastric cancer. The framework yields a total of 165 predictive biomarkers across receptor status, molecular subtype, pathological stage, mismatch repair status, BRAF mutation and survival.

\item We identify four spatial immune biomarkers associated with survival across cancer types and further assess the potential of tumor--lymphocyte proximity to stratify survival benefit from adjuvant chemotherapy based on our framework.

\end{itemize}

%% file: sections/results.tex
\section{Results}\label{sec:results}

\input{sections/results/01_overview.tex}
\input{sections/results/02_segmentation_accuracy.tex}
\input{sections/results/03_challenging_objects.tex}
\input{sections/results/04_spatial_prompts.tex}
\input{sections/results/05_tumour_profiling.tex}
\input{sections/results/06_biomarker_discovery.tex}

%% file: sections/results/01_overview.tex
\subsection{Overview of data and architecture}\label{sec:results-datasets}

Pixel-level pathology annotation is difficult to scale because it requires substantial time and specialist expertise.
Image collections paired with labels or reports provide broader supervision, but their text does not directly localize the structures described.
We therefore developed \ModelName{} to convert heterogeneous pathology text into fine-grained concept supervision and transfer this supervision to promptable segmentation (Fig.~\ref{fig:maps-overview}).

\begin{breakablefigure}{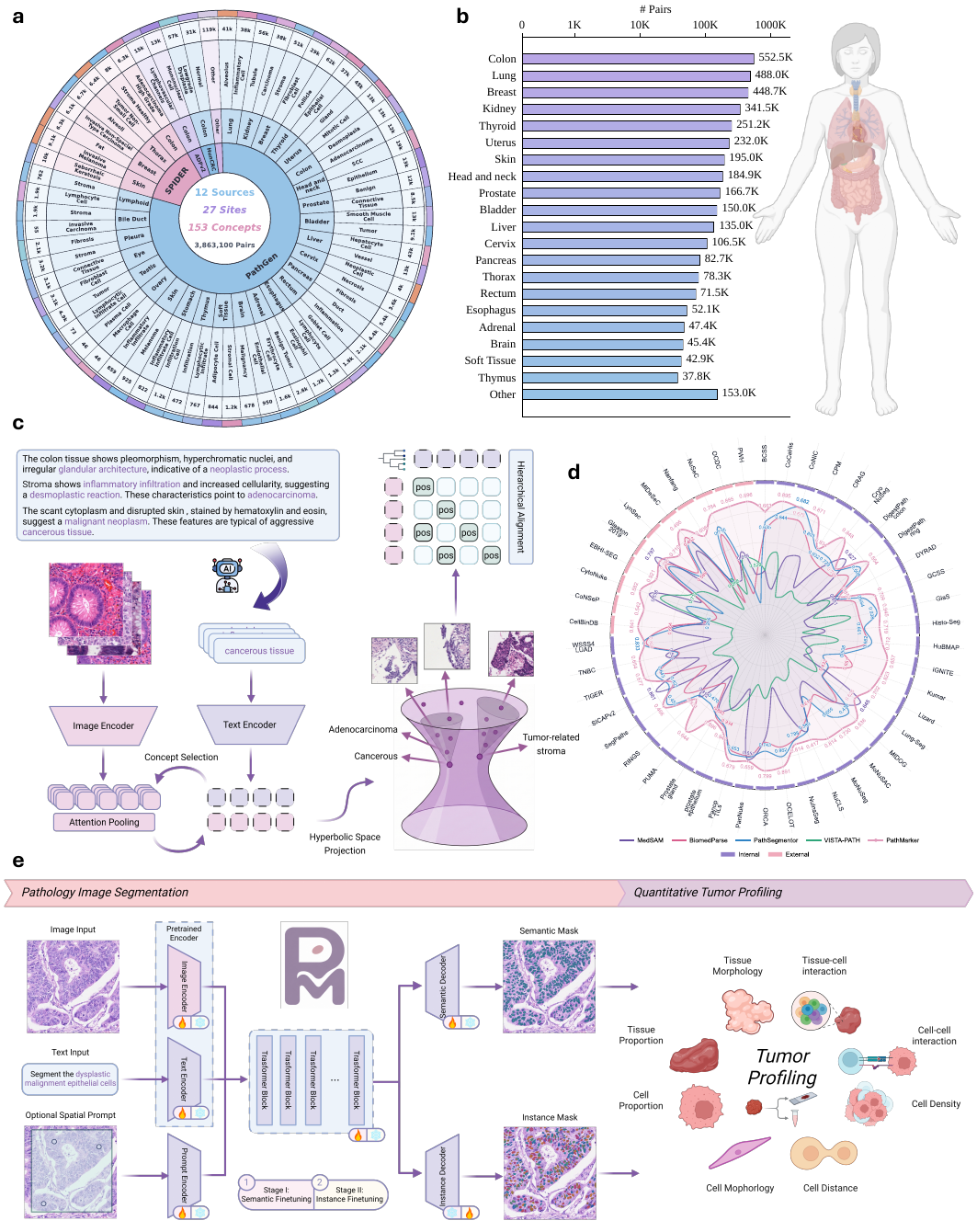}{fig:maps-overview}{Overview of \ModelName{} data and architecture.}
a, Pretraining corpus composition by data source, anatomical site and pathology concept.
b, Distribution of pretraining image--concept pairs by anatomical site. The 20 most represented sites are shown individually, with the remaining seven grouped as other.
c, Hierarchical fine-grained contrastive pretraining aligns concept-relevant visual representations with pathology concepts in hyperbolic space.
d, Dataset-level mean Dice scores for \ModelName{} and four segmentation foundation models across 46 datasets.
e, Semantic and instance segmentation architecture with text and optional spatial prompts, followed by quantitative tumor profiling.
\end{breakablefigure}

We assembled the pretraining corpus from 12 public datasets (Fig.~\ref{fig:maps-overview}a and Supplementary Tables~\ref{tab:pretraining-data-sources}--\ref{tab:pretraining-overview}).
Source labels and report-derived findings were mapped to 153 canonical pathology concepts spanning 27 anatomical sites.
After exclusion of overlaps with downstream data, the corpus contained 1,997,008 images and 3,863,100 image--concept pairs.
The downstream resource comprised 46 canonical datasets, including the private Nanfang and PWH cohorts (Supplementary Tables~\ref{tab:downstream-data-sources}--\ref{tab:finetuning-histological-structure-summary}).
It comprised 378,425 image--concept--mask triplets from 322,087 images, covering 42 anatomical sites and 141 canonical concepts.
These concepts were grouped into two histological structure levels: tissue and cellular, with the cellular level encompassing both cell and nucleus targets.
The distribution of benchmark triplets across sources, anatomical sites and histological structure levels is shown in Supplementary Fig.~\ref{fig:segmentation-benchmark-distribution}.
The two levels comprised 81 and 60 concepts, represented by 241,787 and 136,638 triplets, respectively.
Thirty-five datasets contributed training and internal held-out test partitions, whereas 11 datasets were excluded from finetuning stages and reserved for external evaluation (see Methods, section~\ref{sec:methods-data}).

Here, a pathology concept denotes a canonical semantic category, whereas a pathology object denotes its spatially localized occurrence within an image.
A text prompt specifies the concept of interest, while optional spatial prompts provide point- or box-based localization cues.
\ModelName{} used concept-conditioned attention to aggregate concept-relevant visual representations and align them with compatible pathology concepts (Fig.~\ref{fig:maps-overview}c).
By embedding pathology concepts in a shared hyperbolic space, the hierarchy objective captures their hierarchical relationships and refines contrastive targets to account for semantic overlap.
The pretrained encoders were subsequently coupled with semantic and instance decoders for region delineation and object separation (see Methods, section~\ref{sec:methods-model}).
This architecture connected scalable vision--language pretraining to a unified interface for multiscale pathology segmentation and quantitative tumor profiling (Fig.~\ref{fig:maps-overview}e).

%% file: sections/results/02_segmentation_accuracy.tex
\subsection{Accurate and generalizable segmentation across diverse pathology concepts}\label{sec:results-generalization}

We benchmarked \ModelName{} across all 46 datasets to evaluate segmentation accuracy and generalizability.
For the 35 internal datasets, we strictly held out test records from finetuning.
To prevent data leakage, we removed verified patient-level overlaps between these datasets and the pretraining corpus using available patient identifiers (Supplementary Methods~\ref{sec:supp-datasets}).
The remaining 11 datasets were reserved for external evaluation.
We compared \ModelName{} with MedSAM~\cite{ma2024medsam}, BiomedParse~\cite{zhao2025biomedparse}, PathSegmentor~\cite{chen2025pathsegmentor} and VISTA-PATH~\cite{liang2026vistapath} across all datasets, and with dataset-specific nnU-Net models~\cite{isensee2021nnunet} on the internal datasets.
All foundation models were finetuned on our benchmark datasets, and nnU-Net was trained separately on each dataset using its official configuration.
In the primary protocol, MedSAM received one union box, the smallest bounding box enclosing the complete target mask, while each text-guided model received one text prompt.
In a separate spatial-prompt analysis, we evaluated instance-box prompting, which used one bounding box for each target instance (see Methods, section~\ref{sec:methods-segmentation}).

\ModelName{} led the 46-dataset benchmark with a mean Dice score of 0.737, exceeding PathSegmentor, the second-best foundation model, by 10.6~pp ($P < 0.001$; Figs.~\ref{fig:maps-overview}d and \ref{fig:segmentation-results}a).
This advantage was consistent across datasets: among the four state-of-the-art foundation models, \ModelName{} ranked first on 40 of the 46 datasets, outperforming BiomedParse and VISTA-PATH on 46, MedSAM on 42 and PathSegmentor on 43 (Fig.~\ref{fig:segmentation-results}b).
Thus, the overall improvement was broadly distributed across datasets rather than being driven by a small subset.
Across all benchmark samples, \ModelName{} exceeded the best-performing foundation model in mean Dice by 7.0~pp for tissue targets and 6.3~pp for cellular targets.

\begin{breakablefigure}{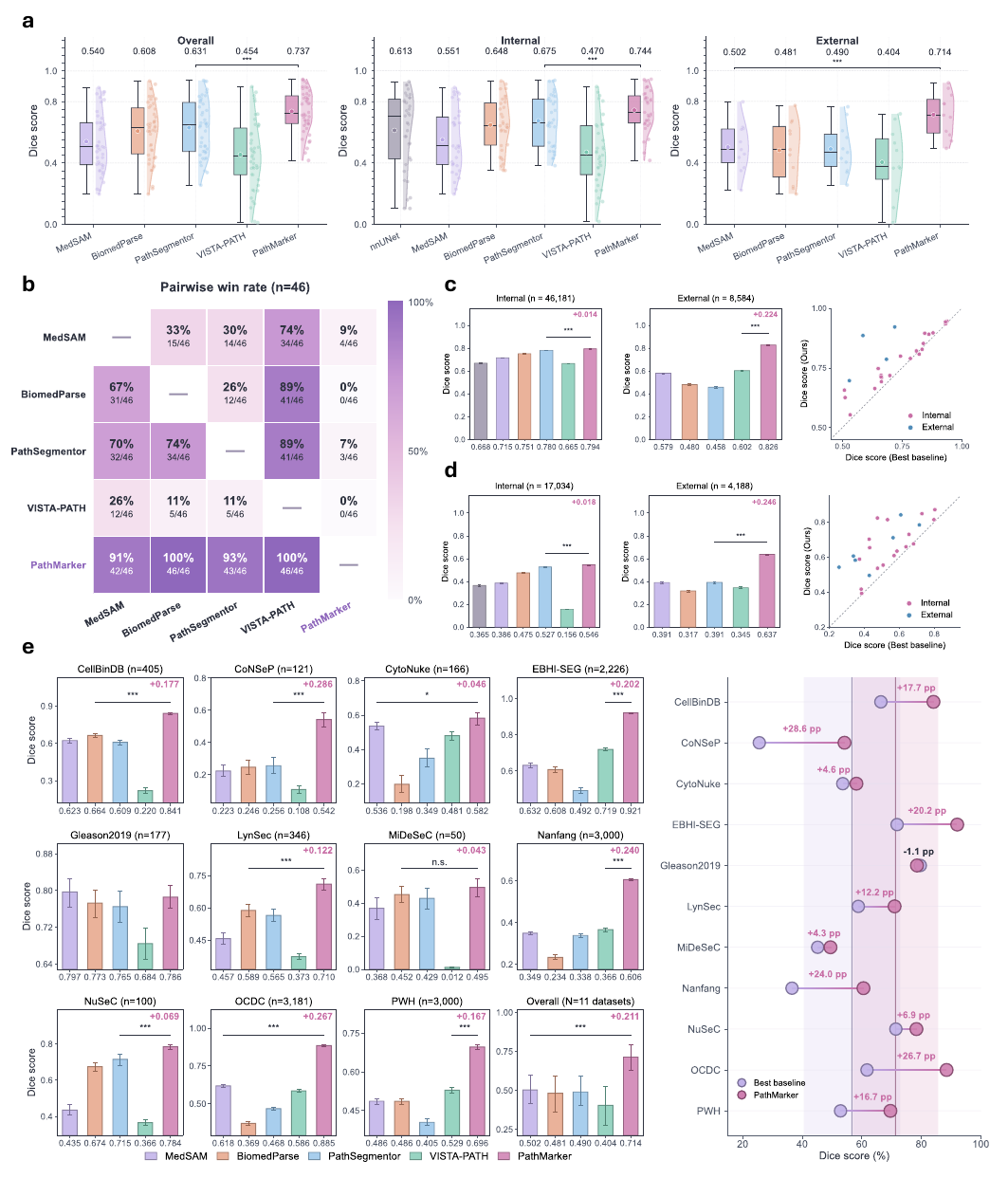}{fig:segmentation-results}{Accurate and generalizable segmentation across diverse pathology datasets.}
a, Dataset-level mean Dice distributions for the overall ($n=46$), internal ($n=35$) and external ($n=11$) evaluations. Values above denote means.
b, Pairwise dataset-level win rates. Cells report the proportion and number of datasets won by the row model against the column model.
c,d, Segmentation performance for tissue (c) and cellular (d) targets. Bar plots show sample-level mean Dice scores in the internal and external evaluations. Scatter plots compare dataset-level mean Dice scores between \ModelName{} and the best comparator. Each point represents one dataset, and dashed lines indicate equal performance.
e, Mean Dice scores on the 11 external datasets and their overall mean.
Error bars in c--e show 95\% bootstrap confidence intervals (CIs). Brackets compare \ModelName{} with the best-performing comparator.
$n$ denotes the number of evaluated segmentation samples in c--e.
Two-sided paired Student's $t$-tests: *$P<0.05$, **$P<0.01$ and ***$P<0.001$. n.s., not significant.
\end{breakablefigure}

On the held-out test sets, \ModelName{} achieved a mean Dice score of 0.744, compared with 0.613 for dataset-specific nnU-Net models and 0.675 for PathSegmentor (Supplementary Fig.~\ref{fig:nnunet-comparison} and Supplementary Table~\ref{tab:finetuning-internal}).
It outperformed nnU-Net and PathSegmentor on 32 of the 35 datasets, and outperformed BiomedParse and VISTA-PATH on all datasets. 
The corresponding mean improvements over nnU-Net and PathSegmentor were 13.2 and 6.9~pp, respectively (both $P < 0.001$).
This advantage extended to both tissue and cellular targets, with \ModelName{} achieving Dice scores of 0.794 and 0.546, respectively, compared with 0.780 and 0.527 for the strongest comparator.

These advantages were also maintained across 11 independent external datasets (Supplementary Fig.~\ref{fig:internal-benchmark}).
\ModelName{} achieved a mean Dice score of 0.714, compared with 0.502 for the strongest model, and ranked first on 10 of the 11 datasets (Fig.~\ref{fig:segmentation-results}a,e).
The only exception was Gleason2019, where MedSAM slightly outperformed \ModelName{} (Dice 0.797 versus 0.786).
The largest gains over the best-performing model within each dataset were observed on CoNSeP, OCDC, Nanfang and EBHI-SEG, ranging from 20.2 to 28.6~pp (all $P < 0.001$).
These improvements spanned diverse structures, including densely packed cells and irregular tissue.
Stratified by histological structure level, \ModelName{} exceeded the strongest comparator by 22.4~pp for tissue targets and 24.6~pp for cellular targets (Fig.~\ref{fig:segmentation-results}c,d).
Notably, VISTA-PATH remained highly competitive for tissue segmentation on external datasets (Dice 0.602), but its performance declined substantially for cellular targets (Dice 0.345).
This disparity may reflect limitations in decoder resolution, which can hinder the delineation of small or densely packed cellular structures.

%% file: sections/results/03_challenging_objects.tex
\subsection{Robust segmentation of challenging objects}\label{sec:results-challenging-objects}

Average performance can obscure model failures on morphologically challenging structures, including tissues with irregular boundaries and small or densely packed cellular instances.
Such structures remain difficult for segmentation models~\cite{graham2020hovernet,graham2021lizard}.
We therefore quantified segmentation difficulty along three complementary morphological axes: irregularity, defined as the area-weighted complement of tissue-region circularity and reflecting boundary complexity; relative instance size, defined as mean object area divided by image area, with smaller instances considered more challenging; and instance density, defined from median nearest-neighbor centroid distance normalized by image size and reflecting spatial crowding.
Irregularity was evaluated for tissue-level structures, while instance size and density were evaluated for cellular-level structures, reflecting the distinct morphological challenges at each histological scale.
For the cellular analyses of instance size and density, we included only images with instance masks.
For each metric, the evaluated samples were divided into ten equal-frequency bins according to metric value (Fig.~\ref{fig:challenging-objects}a and Supplementary Tables~\ref{tab:finetuning-irregularity-intervals}--\ref{tab:finetuning-instance-density-intervals}; see Methods, Section~\ref{sec:methods-segmentation}).

\begin{breakablefigure}{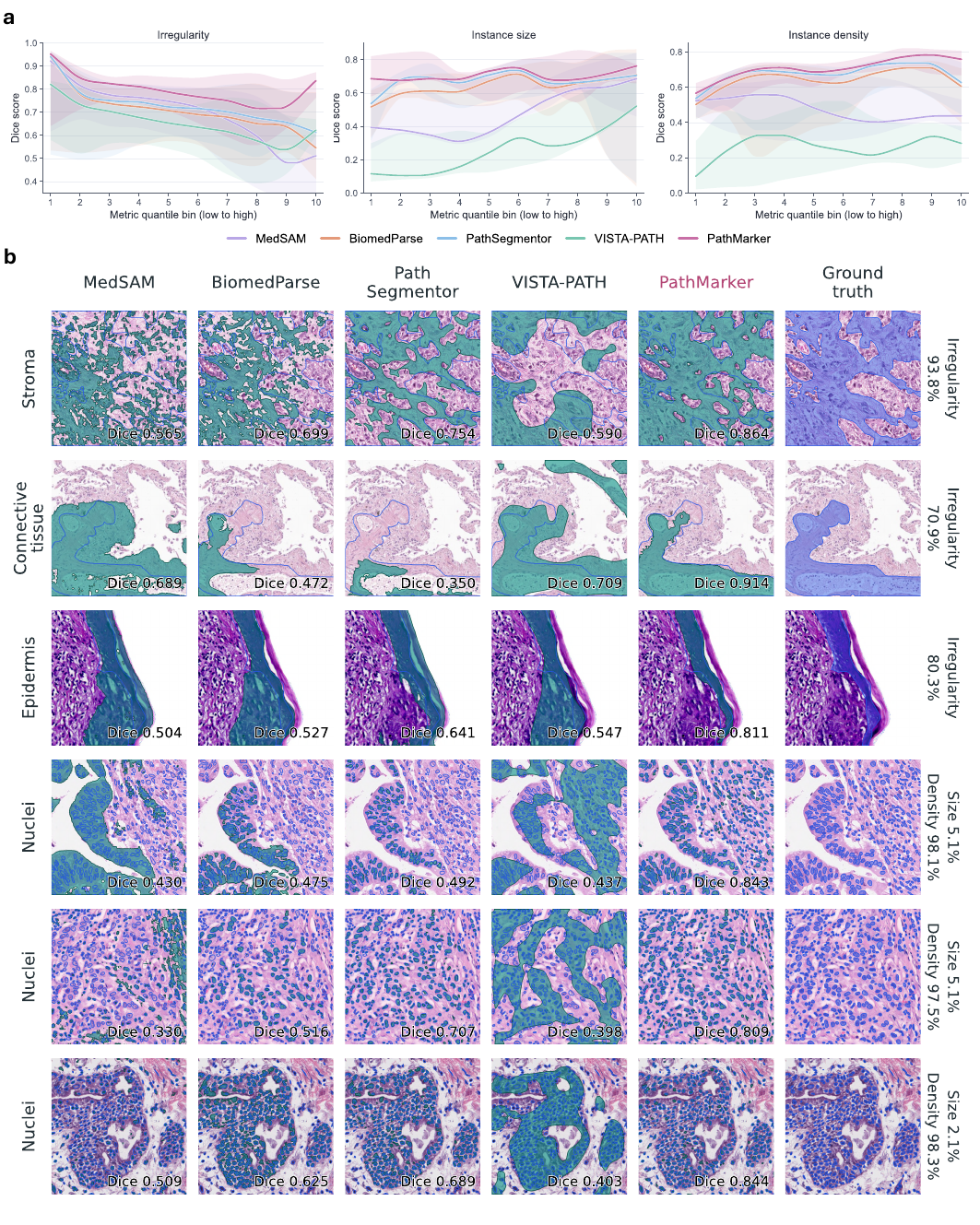}{fig:challenging-objects}{Robust segmentation across tissue irregularity, instance size and density.}
a, Dice scores across ten equal-frequency bins of tissue irregularity, relative instance size and instance density.
Lines show binned means and shading indicates 95\% dataset-bootstrap CIs.
b, Representative segmentations from \ModelName{} and four foundation models compared with ground truth.
\end{breakablefigure}

Across all four state-of-the-art foundation models, \ModelName{} achieved the highest performance in all 10 irregularity deciles, 8/10 instance-size deciles and 9/10 instance-density deciles.
The margin over the strongest baseline was larger in the most challenging than in the least challenging strata: 20.5 versus 1.2~pp for irregularity, 15.0 versus 5.4~pp for relative instance size, and 13.2 versus 3.0~pp for density (Fig.~\ref{fig:challenging-objects}a).
These stratified results show that \ModelName{}'s advantage is even more substantial in the hardest morphology strata.

Qualitative comparisons showed that \ModelName{} delineated complex tissue boundaries and resolved densely packed cellular structures in examples where competing models oversegmented or undersegmented the targets (Fig.~\ref{fig:challenging-objects}b).
Notably, although VISTA-PATH shows robustness in tissue segmentation even for irregular shapes, it often merged adjacent nuclei into confluent regions when segmenting cellular targets. This limitation may be because of its coarse spatial feature representation, which requires substantial upsampling during mask decoding and may compromise the recovery of fine cellular boundaries~\cite{liang2026vistapath}.

%% file: sections/results/04_spatial_prompts.tex
\subsection{Sparse spatial prompts substantially improve segmentation accuracy}\label{sec:results-spatial-prompts}

Text prompts specify the pathology concept to segment, while spatial prompts provide complementary localization cues.
We assessed the accuracy gains and prompt efficiency of sparse spatial guidance across tissue and cellular targets.
Across the 46 datasets, adding a single point increased sample-level mean Dice from 0.734 with text alone to 0.778, with ten points further raising it to 0.845 ($P < 0.001$ for both comparisons with text alone).
A single union bounding box yielded a sample-level mean Dice of 0.799 (Fig.~\ref{fig:spatial-prompts}a).
With a single box per target mask, \ModelName{} exceeded the strongest union-box comparator by 19.1~pp overall, 15.6~pp for tissue targets and 28.3~pp for cellular targets.

\begin{breakablefigure}{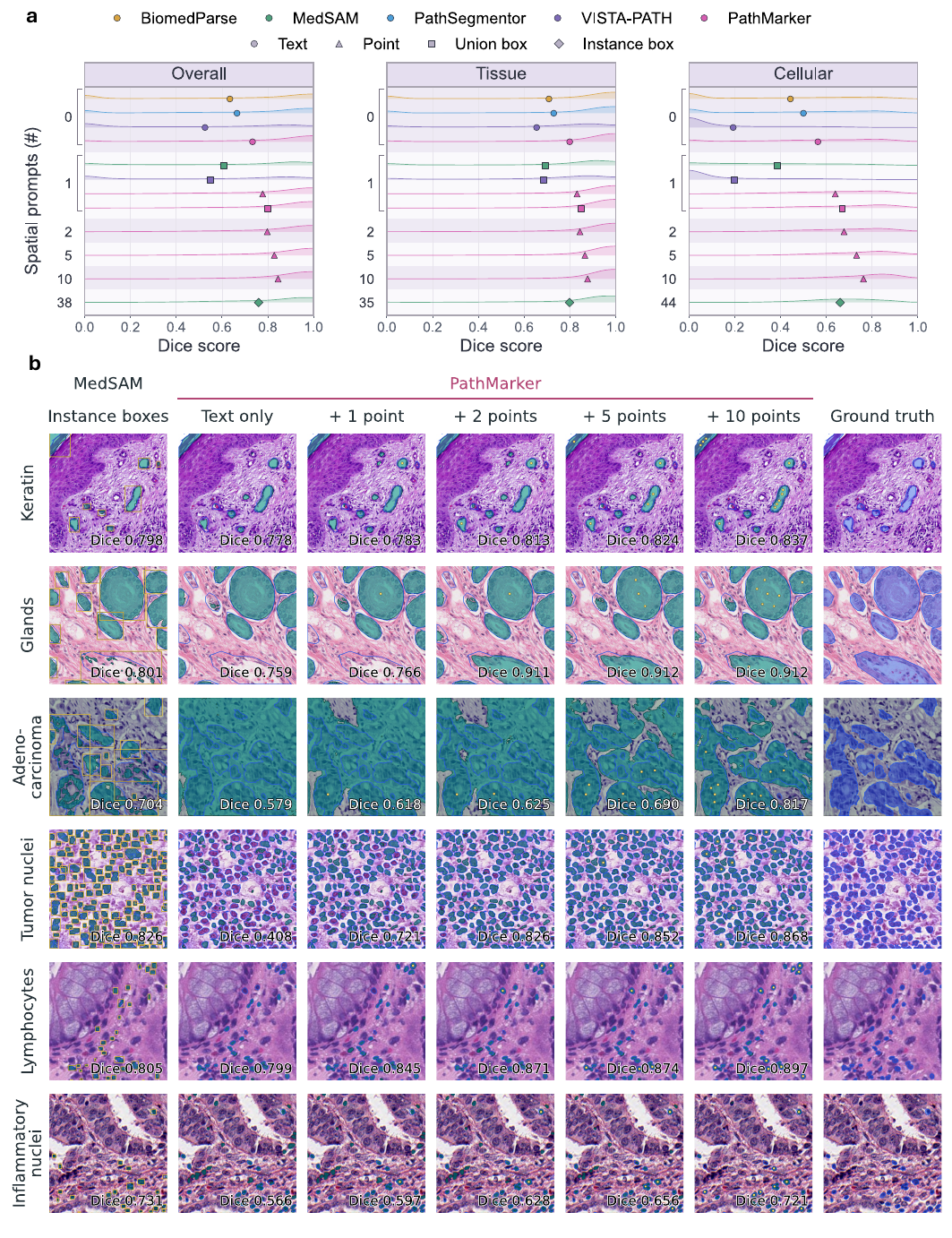}{fig:spatial-prompts}{Segmentation refinement with sparse spatial guidance.}
a, Sample-level mean Dice scores for text and spatial-prompt settings, shown overall and by histological structure level.
Markers show means across segmentation samples with 95\% sample-bootstrap CIs. Shaded ridges show the distributions of sample Dice scores. Colors denote models and shapes denote prompt types.
b, Representative segmentations for MedSAM with instance boxes and \ModelName{} with text only or 1, 2, 5 or 10 additional points.
Yellow boxes and points mark spatial prompts.
\end{breakablefigure}

Point-based refinement improved segmentation at both structural levels. From text alone to ten points, sample-level mean Dice increased from 0.564 to 0.763 for cellular targets, a gain of 19.9~pp, and from 0.799 to 0.877 for tissue targets, a gain of 7.8~pp.
Across the 11 external datasets, ten point prompts increased dataset-level mean Dice from 0.714 to 0.802 (Supplementary Table~\ref{tab:pastel-prompt-external}).
Representative examples illustrated these improvements, showing how sparse point prompts recovered missed targets in tissue regions and crowded cellular fields (Fig.~\ref{fig:spatial-prompts}b).

We next assessed spatial prompt efficiency by comparing \ModelName{} with MedSAM, which was supplied with one bounding box per annotated object (instance boxes).
MedSAM achieved a sample-level mean Dice of 0.760 using an average of 38 instance boxes, whereas \ModelName{} reached 0.778 with a text prompt and a single point, using approximately 97\% fewer spatial prompts (Fig.~\ref{fig:spatial-prompts}a).
In clinical practice, pathologists may further improve prompting efficiency by selecting points to target residual segmentation errors, beyond the random prompt sampling used in this benchmark.
Overall, these results show that sparse spatial guidance substantially improves segmentation across structural levels and enables \ModelName{} to achieve a higher performance than state-of-the-art models with far fewer spatial prompts.

\clearpage

%% file: sections/results/05_tumour_profiling.tex
\subsection{Tumor profiling from routine histology reveals biomarkers across cancers}\label{sec:results-microenvironment-profiling}

Building on \ModelName{}, we developed a computational framework that converts H\&E slides into quantitative tumor profiles for clinical prediction and biomarker discovery.
In this scalable framework, we used \ModelName{} to segment five tissue compartments and seven cell types for each patient and extracted over 1,400 pathomic features describing tissue composition, spatial architecture, structural topology, and cellular neighborhoods.
We then fitted logistic regression models for classification and discrete-time hazard models for survival prediction, with LASSO regularization applied in each task (Fig.~\ref{fig:tme-profiling}a; see Methods, Section~\ref{sec:methods-tumour-profiling}).

We evaluated nine classification and seven survival tasks in 8,863 patients with breast, colorectal, thyroid and gastric cancer.
In external cohorts, our framework successfully predicted estrogen receptor (ER) status (AUROC 0.809), progesterone receptor (PR) status (AUROC 0.839), molecular subtype (macro-AUROC 0.758), pathological T stage (AUROC 0.848), N stage (AUROC 0.760), overall pathological stage (AUROC 0.770) and mismatch repair status (AUROC 0.793).
HER2 status (AUROC 0.753) and BRAF mutation status (AUROC 0.759) were more challenging among all tasks (Fig.~\ref{fig:tme-profiling}b; Supplementary Table~\ref{tab:lasso-performance}).
Prognostic tasks such as overall survival (C-indices 0.674--0.761) and disease-free survival (C-indices 0.661--0.711) were also highly predictable.
The Kaplan--Meier analyses also showed clear risk stratification between risk groups across all seven survival tasks within each external cohort (Fig.~\ref{fig:tme-profiling}d).
Supplementary Fig.~\ref{fig:external-clinical-performance} shows the ROC and Kaplan--Meier curves for all 16 tasks in their corresponding external cohorts.

For each task, the final model retained a subset of features with nonzero coefficients that may contribute to its predictions (Fig.~\ref{fig:tme-profiling}c). For exploratory biomarker discovery, we ranked these features by the absolute magnitude of their log odds ratios (ORs) or log hazard ratios (HRs) in the development cohorts. We shortlisted up to ten features per task or subtype and excluded features whose estimated effects had opposite directions in different cohorts (Supplementary Table~\ref{tab:lasso-biomarker-features}).
In breast cancer, the fraction of tumor cells with at least one neutrophil within 80~$\mu$m in the tumor compartment ranked among the top features for ER status, PR status and molecular subtype.
A higher fraction was associated with lower odds of ER positivity in both the development cohort (OR 0.26) and the external cohort of 1,518 patients (OR 0.29).
This pattern is consistent with the greater prevalence of tumor-associated neutrophils reported in triple-negative than in hormone-receptor-positive, HER2-negative breast cancers~\cite{soto2017neutrophils,kakumoto2024neutrophils}.
In colorectal cancer, a smaller fraction of intratumoral neutrophils located within 80~$\mu$m of the tumor boundary was associated with higher odds of T3--T4 versus T1--T2 disease (development OR 2.41, external OR 2.39), consistent with the greater neutrophil infiltration previously reported in pT1--T2 colorectal tumors~\cite{governa2017interplay}.

Prognostic analyses identified associations with both cellular neighborhoods and tissue architecture.
In breast cancer, higher stromal lymphocyte density was associated with longer disease-free survival in both the development and external cohorts (HR per interquartile-range increase, 0.56 and 0.45, respectively), consistent with the favorable prognosis associated with greater stromal lymphocytic infiltration in early-stage triple-negative breast cancer~\cite{loi2019stromal,leonferre2024lymphocytes}.
In thyroid cancer, greater neutrophil coverage along the tumor boundary was associated with shorter disease-free survival, with similar effect estimates in the development and external cohorts (HR per interquartile-range increase, 1.71 and 1.70, respectively; Supplementary Table~\ref{tab:lasso-biomarker-features}).
This spatial finding is consistent with the shorter recurrence-free survival previously reported in thyroid cancers with a higher neutrophil gene-expression signature~\cite{lee2024neutrophil}.

\begin{breakablefigure}{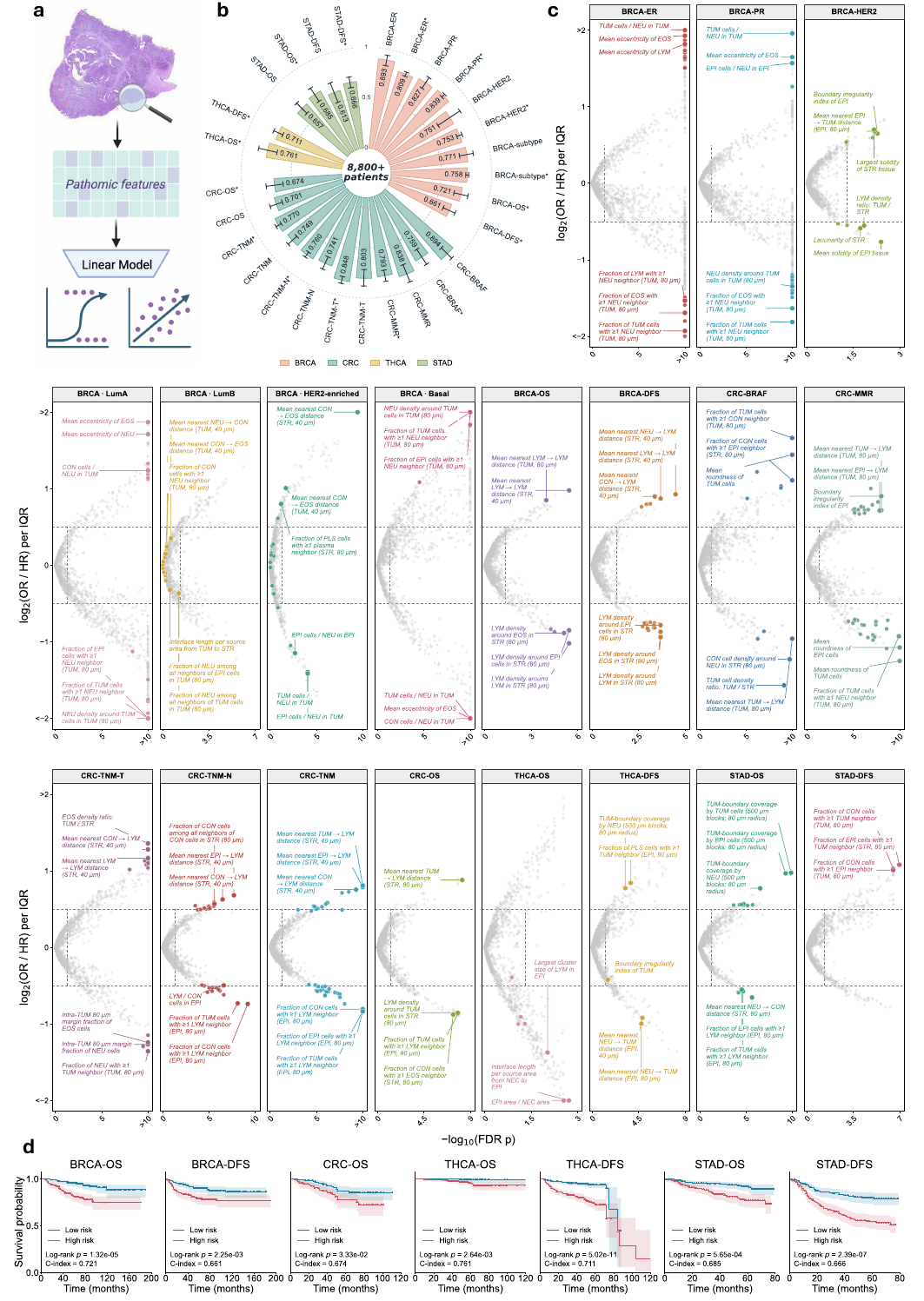}{fig:tme-profiling}{Quantitative tumor profiling uncovers biomarkers across breast, colorectal, thyroid and gastric cancers.}
a, Workflow for extracting quantitative pathomic features and integrating them for clinical prediction.
b, Performance across 16 classification and survival tasks involving 8,863 patients with breast, colorectal, thyroid and gastric cancer.
Bars show AUROC for classification and C-index for survival. An asterisk (*) denotes evaluation on an external cohort.
c, Associations between pathomic features and clinical outcomes.
Each point represents a feature, with $-\log_{10}$ FDR-adjusted $P$ values on the horizontal axis and log$_2$ odds or hazard ratios per feature interquartile range on the vertical axis.
Colored points highlight important features with nonzero coefficients, with representative features annotated.
d, Kaplan--Meier curves for low- and high-risk groups across seven survival tasks.
OS, overall survival; DFS, disease-free survival; FDR, false discovery rate.
\end{breakablefigure}

\FloatBarrier

%% file: sections/results/06_biomarker_discovery.tex
\subsection{Spatial immune biomarkers stratify prognostic and treatment outcomes}\label{sec:results-biomarker-signatures}

Across the survival prediction tasks, prognostic biomarkers frequently captured immune-cell spatial distribution and local abundance (Fig.~\ref{fig:tme-profiling}c and Supplementary Table~\ref{tab:lasso-biomarker-features}). To evaluate their standalone prognostic value, we selected one representative spatial immune biomarker per cancer type for overall survival (OS) risk stratification in the external cohorts using the median biomarker value recalibrated in each external cohort (Fig.~\ref{fig:biomarker-signatures}a). Specifically, longer OS was associated with shorter distances among stromal lymphocytes in breast cancer ($<11.46\,\mu\mathrm{m}$ versus $>11.46\,\mu\mathrm{m}$; log-rank $P=0.0085$, C-index $=0.65$), a higher fraction of tumor cells with a nearby lymphocyte in colorectal cancer (CRC; $>0.66$ versus $<0.66$; log-rank $P=0.0080$, C-index $=0.70$), larger lymphocyte cluster size in thyroid cancer ($>657$ cells versus $\leq 657$ cells; log-rank $P=0.065$, C-index $=0.64$), and shorter stromal lymphocyte--eosinophil distances in gastric cancer ($<40.77\,\mu\mathrm{m}$ versus $>40.77\,\mu\mathrm{m}$; log-rank $P=0.0007$, C-index $=0.66$). The Kaplan--Meier analyses also showed that the four immune spatial biomarkers stratified patients into low- and high-risk groups in their respective cancer type.

In our framework, these spatial biomarkers are inherently interpretable and can be traced directly back to routine H\&E slides. To illustrate their underlying tissue and cellular patterns, we projected the tumor profiles into principal-component space and visualized the corresponding H\&E slides and spatial maps from low- and high-risk cases (Fig.~\ref{fig:biomarker-signatures}b and Supplementary Fig.~\ref{fig:spatial-biomarker-examples}). The four immune biomarkers reflect distinct and recognizable tumor microenvironmental architectures, consistent with prior studies of immune-cell organization in these cancers~\cite{danenberg2022structures,eng2025spatial,schurch2020neighbourhoods,elomaa2022proximity,li2025indolentptc,liao2025spatialthyroid,gao2026gastric}. For example, the low-risk breast tumor showed closely spaced stromal lymphocytes, whereas the high-risk example displayed a more dispersed lymphocytic infiltrate, in keeping with the prognostic relevance of lymphocyte infiltration and organization in breast cancer~\cite{eng2025spatial,loi2019stromal,leonferre2024lymphocytes}. Similarly, in CRC, the high-risk example showed extensive epithelial regions in which tumor-lymphocyte interaction is highly sparse, whereas the low-risk example showed widespread tumor--lymphocyte proximity, consistent with previous studies linking greater tumor--T-cell proximity to better survival outcomes~\cite{elomaa2022proximity,nearchou2019budding,azimi2024spatial}.

Given prior studies of immune infiltration and adjuvant chemotherapy outcomes~\cite{mlecnik2020immunoscore,quasar2024cd3cd8}, we further investigated whether these spatial immune biomarkers could inform therapeutic decision-making. Specifically, we examined whether the association between adjuvant chemotherapy (ACT) and OS varied with tumor--lymphocyte proximity in CRC (Fig.~\ref{fig:biomarker-signatures}c). The analysis included 869 patients with recorded ACT status across TCGA-COAD, TCGA-READ, CPTAC-COAD and Nanfang-CRC, of whom 476 received ACT and 393 did not. We stratified patients by the median fraction of tumor cells with a lymphocyte neighbor in the epithelial compartment (0.6824) and applied the same cutoff to the full cohort and the stage III subgroup. In the full cohort, ACT was associated with longer OS in the low-proximity group (log-rank $P=0.00054$), whereas little survival stratification was observed in the high-proximity group (log-rank $P=0.665$). The biomarker--ACT interaction was evident in these patients (interaction HR $2.00$, 95\% CI $1.05$--$3.80$, $P=0.0342$). This pattern was more pronounced among 250 patients with stage III disease, where ACT was associated with substantially longer OS in the low-proximity group (log-rank $P=3.75\times10^{-12}$), with smaller separation in the high-proximity group (log-rank $P=0.0771$). This yielded a significant biomarker--treatment interaction in stage III patients (interaction HR $5.23$, 95\% CI $1.54$--$17.81$, $P=0.0082$). In summary, these results highlight the potential of spatial biomarkers derived from our framework to stratify patient survival and guide precision therapy in clinical practice.

\begin{breakablefigure}{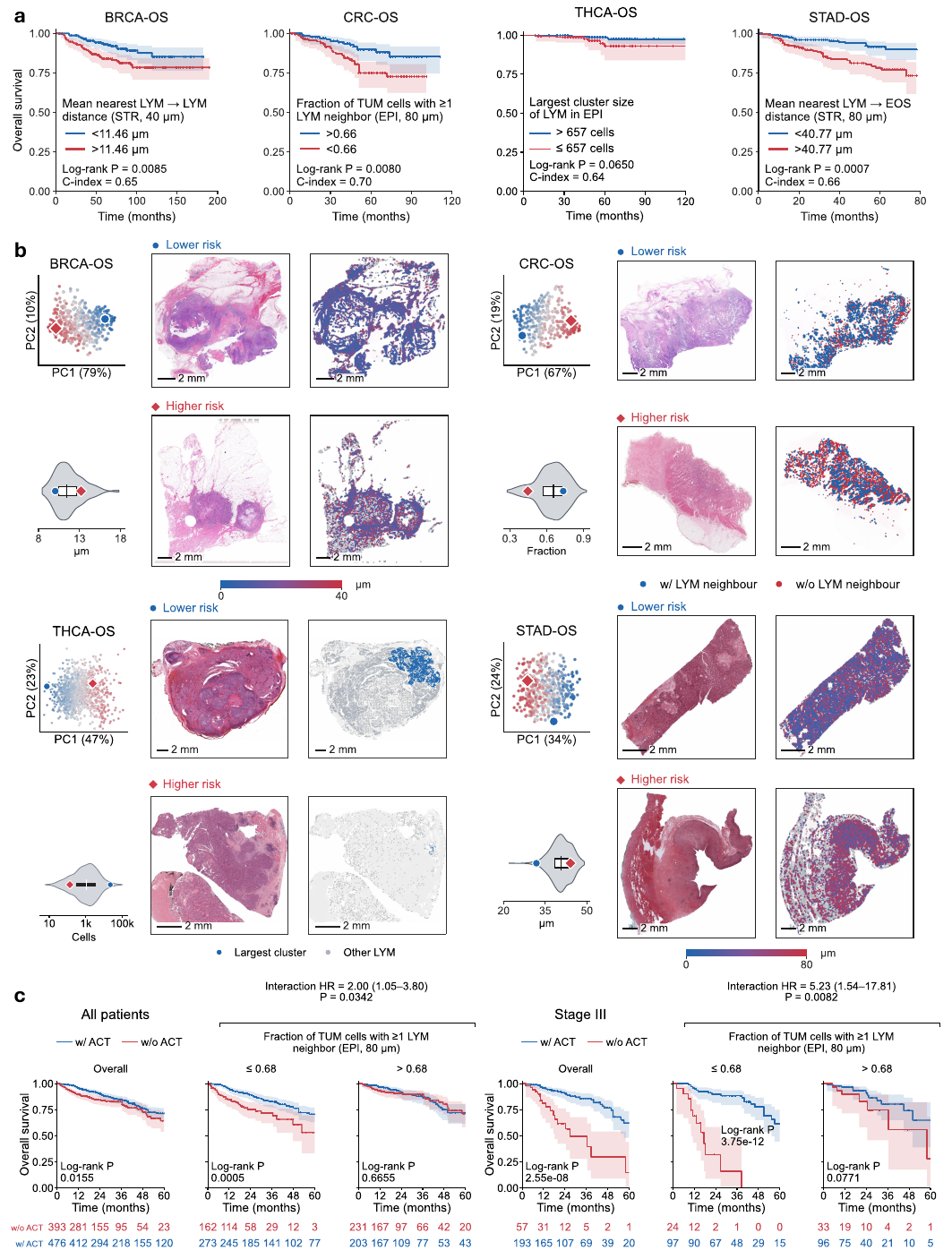}{fig:biomarker-signatures}{Spatial immune biomarkers stratify survival and inform treatment outcome.}
a, Kaplan--Meier curves for overall survival stratified by spatial immune biomarkers in breast, colorectal, thyroid and gastric cancer.
b, Principal-component projections, biomarker distributions and visualizations of H\&E slides with corresponding spatial biomarker maps. Blue circles and red diamonds identify the lower- and higher-risk cases. Maps show cell--cell distances, neighborhood densities or the cluster size, as indicated.
c, Overall survival with and without adjuvant chemotherapy (ACT) in colorectal cancer, stratified by the fraction of tumor cells with at least one lymphocyte neighbor within an 80-$\mu$m neighborhood in the epithelial compartment.
Patients were grouped by the median biomarker value.
Log-rank $P$ values, treatment--biomarker interaction hazard ratios and numbers at risk are shown.
\end{breakablefigure}

\clearpage

%% file: sections/discussion.tex
\section{Discussion}\label{sec:discussion}

\ModelName{} establishes a scalable framework in which a unified segmentation foundation model bridges tissue and cellular delineation with quantitative tumor profiling and interpretable biomarker discovery.
Evaluated across 46 segmentation datasets, \ModelName{} achieves state-of-the-art performance across diverse anatomical sites and histological structures.
Furthermore, validation across 8,863 patients from 17 clinical cohorts also yielded a total of 165 pathomic biomarkers predictive of 16 different tasks, underscoring both the segmentation fidelity of the foundation model and the translational utility of the whole framework.

As the core of this quantitative framework, \ModelName{} bridges large-scale pathology pretraining with promptable segmentation across tissue and cellular structures.
General-purpose pathology foundation models pretrain on millions of images to learn transferable representations, but their application to segmentation requires fine-grained spatial modeling to delineate tissue boundaries and individual cells~\cite{chen2024uni,lu2024conch,ma2024gpfm,xu2024gigapath,xiang2025musk,ding2024titan,huang2023plip}.
Conversely, pathology segmentation models provide dense prediction capabilities, yet their training remains heavily dependent on pixel-level annotations~\cite{zhao2025biomedparse,chen2025pathsegmentor}.
This creates a critical resource mismatch: the vocabulary of pathology structures is vast, whereas pixel-level annotations remain costly and difficult to scale.
\ModelName{} addresses this bottleneck by shifting the primary supervision from pixel-level masks to a massive pretraining corpus of 3.86 million image--concept pairs.
Although pixel-level annotations remain essential for downstream segmentation training, \ModelName{} provides a route for learning broadly transferable pathology representations before the most expensive form of supervision is introduced.

Translating concept-level supervision to dense prediction further introduces a challenge that is rarely encountered in coarse, image-level tasks.
Fine-grained pathology concepts are inherently related and non-exclusive, meaning that a single histological region can often match multiple descriptions.
Conventional fine-grained contrastive learning can therefore create frequent false-negative pairs by forcing these compatible concepts apart.
The hyperbolic hierarchy objective in \ModelName{} resolves this by embedding the pathology vocabulary into a structured semantic space~\cite{desai2023hyperbolic}.
By explicitly learning hierarchical relationships and integrating them into the image--concept alignment, the model naturally accommodates overlapping descriptions instead of treating them as competing classes.
More broadly, organizing pathology terminology as an interconnected network, rather than a flat list of mutually exclusive labels, will become essential as foundation models advance to capture more complex features within the tumor microenvironment.

Beyond accurate delineation, the framework extends segmentation into a reusable workflow for clinical analysis.
Previous studies have demonstrated the value of pathomic profiling in cancer research~\cite{amgad2024hips,liang2026pathprism,li2026canvas}.
Building on these advances, \ModelName{} derives an extensible pathomic feature atlas grounded in its quantitative precision across both tissue and cellular structures.
This atlas provides a standardized basis for tumor profiling and biological analysis, enabling interpretable biomarker discovery across diverse clinical tasks.
We demonstrated this versatility by identifying 165 biomarkers spanning ER, PR, HER2, molecular subtype, pathological stage, MSI, BRAF mutation, and survival.
Researchers can readily adapt the same workflow to new endpoints and expand the atlas by incorporating additional segmentation targets and task-relevant features.
Moving beyond black-box prediction, our framework enables clinicians and researchers to trace model predictions directly back to observable histological patterns and translate predictive associations into testable hypotheses about tumor biology.

While \ModelName{} demonstrates the value of linking accurate pathology segmentation to quantitative tumor profiling and interpretable biomarker discovery, several challenges remain.
First, our ablation studies reveal diminishing performance gains at the current data scale and do not yet establish a definitive scaling law for pathology representations.
Future efforts should therefore prioritize quality-controlled data expansion to determine the theoretical limits of large-scale pretraining for dense prediction.
Second, although the observed biomarkers show robust associations with their respective tasks, their clinical utility requires prospective validation in multicenter trials to establish their role in precision oncology.
Third, deploying segmentation foundation models across gigapixel whole-slide images entails substantial computational demands.
Improving inference efficiency through model compression, knowledge distillation, or compact architectures will be critical for seamless integration into clinical workflows.

%% file: sections/methods.tex
\section{Methods}\label{sec:methods}

\input{sections/methods/01_study_design.tex}
\input{sections/methods/02_datasets.tex}

\input{sections/methods/03_architecture_and_pretraining.tex}

\input{sections/methods/04_segmentation_evaluation.tex}
\input{sections/methods/05_tumour_profiling.tex}
\input{sections/methods/07_ethics.tex}

%% file: sections/methods/01_study_design.tex
\subsection{Study design and data sources}\label{sec:methods-study}

This computational study consisted of two sequential stages. 
In the first stage, we developed \ModelName{} for promptable semantic segmentation, evaluated it on internal test sets and fully independent external datasets, and trained an auxiliary instance decoder to enable instance-level analysis.
In the second stage, we used \ModelName{} segmentations of H\&E whole-slide images to construct interpretable tumor profiles, derive task-specific pathomic biomarkers and evaluate prediction across molecular, pathological and prognostic endpoints.
Downstream outcome labels were not used to train or select the segmentation model.

We distinguished four analysis units.
A case was a patient-level unit, a slide was one whole-slide image, and a segmentation sample was the unit used for Dice evaluation.
An image--concept--mask triplet paired an image with a canonical pathology concept and its target mask.
Here, a \emph{pathology concept} denotes a canonical semantic category.
A \emph{pathology object} denotes one spatially distinct tissue region, cell or nucleus represented by a mask.
A \emph{text prompt} specifies a pathology concept; a \emph{spatial prompt} comprises one or more points or boxes.

The pretraining resource contained 12 public datasets.
The downstream segmentation resource contained 46 datasets, including the external Nanfang and PWH cohorts.
Nanfang comprised 3,000 colorectal segmentation samples spanning five classes from Nanfang Hospital of Southern Medical University. 
PWH comprised 3,000 samples spanning three breast tissue classes from Prince of Wales Hospital. 
Both cohorts were used only for external testing.
Dataset sources, annotation units and sample counts are reported in Supplementary Tables~\ref{tab:pretraining-data-sources}--\ref{tab:pretraining-overview} and \ref{tab:downstream-data-sources}.
The primary benchmark evaluated semantic masks because they provided a shared endpoint across heterogeneous datasets and compatible state-of-the-art models~\cite{zhao2025biomedparse,chen2025pathsegmentor}.
Development samples with instance annotations were used separately to train the decoder required for tumor profiling.

For tumor profiling and biomarker discovery, we used 13,078 H\&E whole-slide images with clinical or molecular annotations from 8,863 patients across 17 breast, colorectal, thyroid and gastric cancer cohorts (Supplementary Table~\ref{tab:clinical-cohort-counts}). Data were obtained from TCGA, CPTAC, ICGC ARGO and participating hospitals. Patients were included in each task if the relevant annotations and at least one H\&E slide with a tumor profile were available. The nine classification tasks comprised estrogen receptor, progesterone receptor and HER2 status and molecular subtype in breast cancer, and BRAF mutation status, mismatch repair status, pathological T and N categories and overall pathological stage in colorectal cancer. The seven survival tasks comprised overall survival in all four cancers and disease-free survival in breast, thyroid and gastric cancer.

%% file: sections/methods/02_datasets.tex
\subsection{Construction of the pretraining and downstream segmentation datasets}\label{sec:methods-data}

\noindent\textbf{Pretraining corpus.} We harmonized categorical labels and report-derived findings into a unified pathology concept vocabulary.
For datasets accompanied by pathology reports, we used DeepSeek-V3.1-Terminus to extract explicitly stated and spatially localizable findings.
The extraction prompt excluded negated, speculative and abstract descriptions and retained at most four high-confidence findings per report.
Extracted findings and categorical source labels were canonicalized and mapped to the pathology concept vocabulary.
This process produced image--concept pairs without using pixel-level annotations.
The extraction prompt, schema and normalization rules are provided in Supplementary Methods~\ref{sec:supp-concepts}.

Before model development, we used available patient-level identifiers to remove verified overlaps with downstream segmentation datasets from the pretraining corpus.
The resulting corpus comprised 1,997,008 images and 3,863,100 image--concept pairs spanning 27 anatomical sites.
A fixed 5\% partition of the pretraining corpus was reserved for validation.
Dataset sources and corpus composition are reported in Supplementary Tables~\ref{tab:pretraining-data-sources}--\ref{tab:pretraining-overview}.

\noindent\textbf{Downstream segmentation data.} Over the 46 benchmark datasets, 35 were designated as internal datasets and 11 were reserved as fully independent external test datasets.
Within each internal dataset, we retained source-defined disjoint training and test partitions when available. For datasets without predefined partitions, records were assigned to training and internal test sets at an 80:20 ratio, with all records sharing an available patient-level identifier retained in the same partition. 
For each downstream dataset, we extracted all concepts from its metadata and converted the corresponding annotations into image--concept--mask triplets.
Each semantic mask captured all regions associated with a given concept within an image.
When instance annotations were present in the development set, individual object identities were used solely to train the instance decoder, while benchmarking remained strictly semantic.
The resulting downstream segmentation data comprised 378,425 image--concept--mask triplets from 322,087 images, spanning 42 anatomical sites and 141 concepts.
Data source, composition and split counts are reported in Supplementary Tables~\ref{tab:downstream-data-sources}, \ref{tab:downstream-overview} and \ref{tab:finetuning-dataset-overview}.

We followed the image preprocessing protocol of previous work~\cite{chen2025pathsegmentor}.
Whole-slide images and patches exceeding 1,500 pixels along either axis were divided into 1,024-pixel windows with uniform overlap to ensure complete coverage.
All image patches were resized to $1,024\times1,024$ pixels by bilinear interpolation, whereas masks were resized by nearest-neighbor interpolation.
Detailed window construction is provided in Supplementary Methods~\ref{sec:supp-datasets}.

%% file: sections/methods/03_architecture_and_pretraining.tex
\subsection{Model architecture and hierarchical fine-grained contrastive pretraining}\label{sec:methods-model}

\noindent\textbf{Architecture.} \ModelName{} followed the SAM~3 image-segmentation architecture while excluding its video tracker, temporal memory and video objectives~\cite{carion2026sam3}.
We initialized \ModelName{} from the pretrained SAM~3 checkpoint and continued pretraining the adapted architecture on the pathology image--concept corpus using the objectives described below.
For pretraining, visual and text representations were projected to 256 dimensions before concept-conditioned attention pooling.
The projected text representation then queried the image tokens through eight-head attention, yielding one concept-conditioned visual representation per image--concept pair.
Supplementary Methods~\ref{sec:supp-architecture} describes implementation details, while Supplementary Table~\ref{tab:methods-architecture} distinguishes module origins and trainability by stage.

\noindent\textbf{Pairwise contrastive objective.} Let $\mathbf{u}_i,\mathbf{v}_j\in\mathbb{R}^{256}$ denote $\ell_2$-normalized concept--conditioned visual and text representations.
For a batch of $N$ image--concept pairs, the logit between image $i$ and text $j$ was
\begin{equation}
s_{ij}=\exp(\alpha)\,\mathbf{u}_i^{\mathsf T}\mathbf{v}_j+\beta,
\end{equation}
where $\alpha$ and $\beta$ were learnable scalars.
The signed target $y_{ij}$ was $+1$ for matched, semantically closer or active parent--child concepts, and $-1$ otherwise.
Following the pairwise sigmoid formulation of SigLIP~\cite{zhai2023siglip}, the implemented loss was
\begin{equation}
\mathcal{L}_{\mathrm{contrastive}}
=\frac{1}{N^2}\sum_{i=1}^{N}\sum_{j=1}^{N}
\log\!\left(1+\exp(-y_{ij}s_{ij})\right).
\label{eq:maps-contrastive}
\end{equation}

\noindent\textbf{Hyperbolic hierarchy objective.} Fine-grained contrastive alignment between histological patterns and semantic concepts learns representations for dense prediction.
However, a single histological region can correspond to multiple related concepts, creating frequent false-negative pairs that induce class collisions by forcing compatible concepts apart.
We therefore used hyperbolic geometry, which can encode semantic hierarchies through partial-order constraints, to learn relations among pathology concepts and incorporate them into image--concept alignment~\cite{desai2023hyperbolic}.
We represented each directed relation as an ordered pair $(\mathbf{q},\mathbf{p})$, where $\mathbf{p}$ denotes a broader parent concept and $\mathbf{q}$ its more specific child concept.
In this geometry, the parent defined an entailment cone that should contain the child.
For Euclidean representation $\mathbf{x}$ and learnable curvature $c>0$, the implementation stored the spatial component
\begin{equation}
\operatorname{Exp}^{c}_{\mathbf{0}}(\mathbf{x})
=\frac{\sinh(\sqrt{c}\lVert\mathbf{x}\rVert_2)}
{\sqrt{c}\lVert\mathbf{x}\rVert_2}\mathbf{x},
\end{equation}
after multiplying $\mathbf{x}$ by a learnable tangent-space scale.
Its time component was reconstructed as $x_0=\sqrt{c^{-1}+\lVert\mathbf{x}\rVert_2^2}$, giving Lorentz inner product
\begin{equation}
\langle\mathbf{x},\mathbf{z}\rangle_{\mathcal L}
=\mathbf{x}^{\mathsf T}\mathbf{z}-x_0z_0.
\end{equation}
For a relation $(\mathbf{q},\mathbf{p})$, the cone half-aperture at parent $\mathbf{p}$ was
\begin{equation}
A(\mathbf{p})=\sin^{-1}\!\left(
\frac{2r_0}{\sqrt{c}\lVert\mathbf{p}\rVert_2+\epsilon}
\right),\qquad r_0=0.1,
\end{equation}
with the argument clipped to the valid numerical domain.
Let $\theta(\mathbf{p},\mathbf{q})$ be the Lorentz exterior angle between parent $\mathbf{p}$ and child $\mathbf{q}$.
The signed cone margin was $m(\mathbf{p},\mathbf{q})=A(\mathbf{p})-\theta(\mathbf{p},\mathbf{q})$, and the pair penalty was
\begin{equation}
\ell_{\mathrm{cone}}(\mathbf{p},\mathbf{q})
=\max\{0,-m(\mathbf{p},\mathbf{q})\}.
\end{equation}

Among all pretraining concepts, we used directed broad-to-specific relations identifiable through the Unified Medical Language System (UMLS) as a fixed seed set $\mathcal{H}_{s}$.
Relations not specified by UMLS were not assigned a priori and were instead inferred from the learned hyperbolic representations.
To compare relations across parents with different cone apertures, we defined the relative cone angle as
\begin{equation}
\rho(\mathbf{p},\mathbf{q})
=\frac{\theta(\mathbf{p},\mathbf{q})}{A(\mathbf{p})}.
\label{eq:maps-relative-cone-angle}
\end{equation}
During calibration, only seed relations were active.
At the end of calibration, we set the activation threshold to the 95th percentile of the seed relative cone angles.
\begin{equation}
r=\min\!\left\{1,\;Q_{0.95}\!\left(
\left\{\rho(\mathbf{p},\mathbf{q}):(\mathbf{q},\mathbf{p})\in\mathcal{H}_{s}\right\}
\right)\right\},
\end{equation}
where $Q_{0.95}$ denotes the empirical 95th percentile computed by linear interpolation.
We then encoded the complete pretraining concept vocabulary and constructed the calibrated hierarchy graph as
\begin{equation}
\widetilde{\mathcal{H}}
=\mathcal{H}_{s}\cup
\left\{(\mathbf{q},\mathbf{p})\in\mathcal{C}^{2}:\begin{array}{l}
\mathbf{p}\ne\mathbf{q},\quad \rho(\mathbf{p},\mathbf{q})\le r,\\
\rho(\mathbf{q},\mathbf{p})>r,\quad \lVert\mathbf{q}\rVert_2>\lVert\mathbf{p}\rVert_2
\end{array}\right\},
\label{eq:maps-hierarchy-update}
\end{equation}
where $\mathcal{C}$ denotes the complete pretraining concept vocabulary.
Seed relations remained active independently of the threshold, and the resulting graph was fixed for the remainder of pretraining.

The graph defined hierarchy-derived positives for the contrastive objective and parent--child pairs for the cone penalty.
The text--image term treated the concept text as parent and its image representation as child, while the text--text term imposed active parent--child relations on concept pairs.
The hierarchy loss was the mean of text--image and text--text losses when hierarchy pairs were present, and the text--image loss otherwise.
The overall objective was
\begin{equation}
\mathcal{L}_{\mathrm{total}}
=\mathcal{L}_{\mathrm{contrastive}}+\lambda\mathcal{L}_{\mathrm{hierarchy}}.
\label{eq:maps-total}
\end{equation}

\noindent\textbf{Pretraining procedure.} During pretraining, pathology images were resized to $1,008\times1,008$ and augmented with random horizontal and vertical flips.
The model was trained for 30 epochs on eight NVIDIA H800 GPUs using AdamW, bfloat16 mixed precision, and a global batch size of 512.
The base learning rates were set to $1\times10^{-4}$ for the projection and pooling layers, $5\times10^{-5}$ for the vision backbone and $1\times10^{-5}$ for the language backbone.

%% file: sections/methods/04_segmentation_evaluation.tex
\subsection{Downstream training and evaluation}\label{sec:methods-segmentation}

\noindent\textbf{Segmentation finetuning.} During semantic segmentation finetuning, we updated the last four blocks of the vision backbone and kept the rest frozen. The other modules used for semantic segmentation were all trainable.
Training images were resized and padded to $1,008\times1,008$ pixels, with each image paired with its corresponding text prompt.
Optional point and box prompts were sampled from target annotations during training, and the semantic objective combined focal and Dice losses.
The model was finetuned for 20 epochs on eight NVIDIA H800 GPUs using AdamW, bfloat16 mixed precision and a global batch size of 512.
Base learning rates were $8\times10^{-5}$ for trainable non-backbone parameters, $2.5\times10^{-5}$ for the final four vision transformer blocks and $5\times10^{-6}$ for the language backbone.
To support tumor profiling, available instance annotations were subsequently used to finetune an auxiliary instance decoder, while all shared components remained frozen.
The decoder was trained for 20 epochs using AdamW, bfloat16 mixed precision and a global batch size of 256.
Its decoder-specific matching costs and loss terms are detailed in Supplementary Methods~\ref{sec:supp-segmentation}.

\noindent\textbf{Comparison models and prompt protocols.} We compared \ModelName{} with five state-of-the-art models:
1) MedSAM is a box-prompted medical image segmentation foundation model adapted from SAM~\cite{ma2024medsam}.
2) BiomedParse is a text-guided foundation model for joint segmentation, detection and recognition across nine biomedical imaging modalities~\cite{zhao2025biomedparse}.
3) PathSegmentor is a text-prompted foundation model for pathology image segmentation~\cite{chen2025pathsegmentor}.
4) VISTA-PATH is an interactive, class-aware pathology segmentation foundation model conditioned on text and optional spatial prompts~\cite{liang2026vistapath}.
5) nnU-Net is a self-configuring biomedical segmentation framework trained separately for each internal dataset~\cite{isensee2021nnunet}.
The four foundation-model comparators were evaluated using their fine-tuned checkpoints.

In the primary semantic benchmark, text-guided models received one concept prompt per target mask and MedSAM received one union box enclosing the complete target mask.

\noindent\textbf{Spatial-prompt evaluation.} For Fig.~\ref{fig:spatial-prompts}, the same \ModelName{} checkpoint was evaluated with text only or with an additional 1, 2, 5 or 10 positive points or one union box.
Spatial prompts were generated from ground-truth masks to standardize the prompt conditions.
Point locations were selected by a distance-transform procedure that favored positions away from mask boundaries and previously selected points.
MedSAM was additionally evaluated with a separate tight box for each annotated object, using instance annotations where available and connected components otherwise.
Its instance predictions were merged into one semantic mask before Dice evaluation.
All prompt conditions used matched samples across the 46 datasets. For Fig.~\ref{fig:spatial-prompts}a and Supplementary Table~\ref{tab:finetuning-prompt-analysis}, mean Dice and bootstrap confidence intervals were calculated at the sample level. Paired tests used matched dataset-level mean Dice scores.

\noindent\textbf{Evaluation metrics.} For prediction $P$ and target $G$, binary Dice was calculated for each segmentation sample as
\begin{equation}
\operatorname{Dice}(P,G)=\frac{2\lvert P\cap G\rvert}{\lvert P\rvert+\lvert G\rvert}.
\end{equation}
Dice scores were first averaged within each dataset. These dataset-level means were the analysis units for the aggregate overall ($n=46$), internal ($n=35$) and external ($n=11$) comparisons. Within-dataset comparisons and the anatomical site, histological structure, concept and morphology stratified analyses used matched segmentation samples as the analysis unit.

For morphology-stratified evaluation, let $A_{\mathrm{img}}$ denote image area. For a tissue target with connected regions $\mathcal{C}$, component areas $A_c$ and boundary lengths $L_c$, irregularity was defined as the area-weighted complement of circularity,
\begin{equation}
I = 1-\frac{\sum_{c\in\mathcal{C}} A_c\left(4\pi A_c/L_c^2\right)}{\sum_{c\in\mathcal{C}} A_c}.
\end{equation}
For cellular targets with object set $\mathcal{O}$, object areas $A_o$ and centroids $\mathbf{z}_o$, relative instance size was defined as
\begin{equation}
S=\frac{\sum_{o\in\mathcal{O}} A_o}{\lvert\mathcal{O}\rvert A_{\mathrm{img}}}.
\end{equation}
Instance density was defined as
\begin{equation}
D=\frac{\sqrt{A_{\mathrm{img}}}}{\operatorname{median}_{o\in\mathcal{O}}\min_{o'\in\mathcal{O},\,o'\ne o}\lVert\mathbf{z}_o-\mathbf{z}_{o'}\rVert_2}.
\end{equation}
Irregularity was evaluated for tissue concepts, whereas size and density were evaluated for cellular concepts.
For each morphology measure, the matched segmentation samples were divided into ten shared equal-frequency intervals using boundaries computed once across the common sample pool for all five methods.
In Fig. 3, intervals were ordered from low to high: increasing irregularity, increasing relative instance size and increasing instance density.

Clinical prediction performance was evaluated at the patient level using the area under the receiver operating characteristic curve (AUROC) for binary classification, macro-averaged one-versus-rest AUROC for multiclass classification and the concordance index (C-index) for survival prediction.

\noindent\textbf{Statistical analysis.} Segmentation 95\% CIs were percentile intervals from 1,000 nonparametric bootstrap resamples.
Dataset-level summaries and morphology-stratified confidence intervals resampled datasets; sample-level prompt summaries and other within-dataset and stratified summaries resampled matched segmentation samples.
For clinical prediction, we used percentile intervals from 1,000 patient-level bootstrap resamples stratified by class or event status.
Two-sided paired Student's $t$-tests compared paired dataset-level means for aggregate comparisons and paired sample-level Dice scores for within-dataset and stratified comparisons.
$P<0.05$ was considered statistically significant.

%% file: sections/methods/05_tumour_profiling.tex
\subsection{Tumor profiling, clinical prediction and biomarker discovery}\label{sec:methods-tumour-profiling}

\noindent\textbf{Quantitative tumor profiles.} We used \ModelName{} to segment five tissue compartments (tumor, epithelium, stroma, blood and necrosis) and identify seven cell types (neoplastic cells, epithelial cells, lymphocytes, plasma cells, neutrophils, eosinophils and connective tissue cells) across all tumor profiling cohorts. We first identified foreground tissue on a downsampled thumbnail~\cite{lu2021clam}. We used a 32-fold downsampling factor and excluded background and marker artifacts. Tissue segmentation used $1{,}024 \times 1{,}024$-pixel windows with a 128-pixel overlap at 0.5~$\mu$m per pixel. Cell segmentation used $576 \times 576$-pixel tiles with a 64-pixel overlap at 0.25~$\mu$m per pixel. We applied a threshold of 0.5 to tissue predictions and cell detections and removed duplicate cell detections from overlapping tiles before feature computation. We used slide-resolution metadata to express areas and distances in physical units and excluded slides without valid resolution metadata. From the tissue and cellular masks, we derived a fixed vector of 1,469 quantitative pathomic features for each slide. These features described tissue and cellular composition, morphology, density, clustering and spatial organization. Spatial measurements captured cell--cell and cell--tissue relationships and included neighbor counts, proportions and minimum distances within 40- and 80-$\mu$m neighborhoods. For patients with multiple slides, we averaged the finite values of each feature across slides with equal weights to obtain the patient-level tumor profile.

\noindent\textbf{Clinical prediction tasks.} We evaluated 16 clinical prediction tasks involving 8,863 patients across 17 breast, colorectal, thyroid and gastric cancer cohorts.
For each task, we included patients with at least one tumor profile and the corresponding annotations.
One cohort per task was designated for external evaluation.
ZJ1-BRCA-A, ZJ1-BRCA-B and ZJ1-THCA were obtained from the First Affiliated Hospital, Zhejiang University School of Medicine.
ZJ1-BRCA-A contributed to the internal datasets for the estrogen receptor, progesterone receptor and HER2 tasks, whereas ZJ1-BRCA-B served as an independent external evaluation cohort.
The two cohorts were collected during distinct time periods, with no overlapping patients.
YN1-Gastric was obtained from the First Affiliated Hospital of Kunming Medical University.
YN3-Gastric was obtained from Yunnan Cancer Hospital, the Third Affiliated Hospital of Kunming Medical University.
For tasks with an internal evaluation set, 15\% of the internal patients were held out for internal test, with all these patients drawn exclusively from non-TCGA cohorts to avoid data leakage with the pretraining and segmentation data.
The remaining patients constituted the development set, on which fivefold patient-level cross-validation was performed.
Supplementary Table~\ref{tab:clinical-cohort-counts} reports the number of unique patients and slides per cohort.

\noindent\textbf{\textit{Breast cancer estrogen receptor status (2 classes).}} We classified breast tumors by estrogen receptor status (positive or negative). Internal data came from TCGA-BRCA (1,004 patients, 1,067 slides), CPTAC-BRCA (113 patients, 353 slides) and ZJ1-BRCA-A (168 patients, 368 slides). The external cohort was ZJ1-BRCA-B (1,518 patients, 1,931 slides). Of 2,803 patients, 1,092 (39.0\%) were assigned to development, 193 (6.9\%) to internal evaluation and 1,518 (54.2\%) to external evaluation.

\noindent\textbf{\textit{Breast cancer progesterone receptor status (2 classes).}} We classified breast tumors by progesterone receptor status (positive or negative). Internal data came from TCGA-BRCA (1,001 patients, 1,064 slides), CPTAC-BRCA (110 patients, 347 slides) and ZJ1-BRCA-A (169 patients, 371 slides). The external cohort was ZJ1-BRCA-B (1,526 patients, 1,939 slides). Of 2,806 patients, 1,088 (38.8\%) were assigned to development, 192 (6.8\%) to internal evaluation and 1,526 (54.4\%) to external evaluation.

\noindent\textbf{\textit{Breast cancer HER2 status (2 classes).}} We predicted whether a breast tumor was HER2-positive or HER2-negative. Internal data came from TCGA-BRCA (701 patients, 750 slides), CPTAC-BRCA (91 patients, 269 slides) and ZJ1-BRCA-A (107 patients, 233 slides). The external cohort was ZJ1-BRCA-B (1,319 patients, 1,414 slides). Of 2,218 patients, 764 (34.4\%) were assigned to development, 135 (6.1\%) to internal evaluation and 1,319 (59.5\%) to external evaluation.

\noindent\textbf{\textit{Breast cancer molecular subtype (4 classes).}} We classified breast tumors into four PAM50 expression-based molecular subtypes (luminal A, luminal B, HER2-enriched and basal-like). Internal data came from TCGA-BRCA (502 patients, 502 slides) and CPTAC-BRCA (115 patients, 378 slides). The external cohort was ZJ1-BRCA-B (1,715 patients, 2,208 slides). Of 2,332 patients, 524 (22.5\%) were assigned to development, 93 (4.0\%) to internal evaluation and 1,715 (73.5\%) to external evaluation.

\noindent\textbf{\textit{Breast cancer overall survival.}} We modelled overall survival from the recorded time to death or censoring in patients with breast cancer. Internal data came from TCGA-BRCA (1,048 patients, 1,117 slides) and SDPH-BRCA (79 patients, 79 slides). The external cohort was ZJ1-BRCA-B (451 patients, 1,222 slides). All 1,127 (71.4\%) internal patients entered development, and 451 (28.6\%) patients comprised the external evaluation set. A 15\% internal holdout was infeasible for this task because the only non-TCGA internal cohort (SDPH-BRCA) had insufficient patients.

\noindent\textbf{\textit{Breast cancer disease-free survival.}} We estimated disease-free survival in breast cancer using the recorded follow-up time and event or censoring status for each patient. Internal data came from TCGA-BRCA (901 patients, 957 slides) and SDPH-BRCA (79 patients, 79 slides). The external cohort was ZJ1-BRCA-B (451 patients, 1,222 slides). All 980 (68.5\%) internal patients entered development, and 451 (31.5\%) patients comprised the external evaluation set. A 15\% internal holdout was infeasible for this task because the only non-TCGA internal cohort (SDPH-BRCA) had insufficient patients.

\noindent\textbf{\textit{Colorectal cancer BRAF mutation status (2 classes).}} We predicted whether a colorectal tumor carried a BRAF mutation or was BRAF wild type. Internal data came from TCGA-COAD (401 patients, 409 slides), TCGA-READ (140 patients, 141 slides), CPTAC-COAD (110 patients, 229 slides), ARGO-CRC (608 patients, 2,723 slides) and Fuzhou-CRC (459 patients, 459 slides). The external cohort was Nanfang-CRC (548 patients, 591 slides). Of 2,266 patients, 1,460 (64.4\%) were assigned to development, 258 (11.4\%) to internal evaluation and 548 (24.2\%) to external evaluation.

\noindent\textbf{\textit{Colorectal cancer mismatch repair status (2 classes).}} We predicted mismatch repair status using the recorded categories of microsatellite instability (MSI) or mismatch repair (MMR) status. TCGA-COAD, TCGA-READ and ARGO-CRC provided MSI or microsatellite-stable labels, whereas CPTAC-COAD provided MSI-high or MSS labels. The external Nanfang-CRC cohort provided MMR status, with 62 tumours recorded as MMR-deficient (dMMR) and 581 as MMR-proficient (pMMR). For analysis, we grouped cohort-reported MSI or MSI-high labels with dMMR and MSS labels with pMMR, consistent with the use of MSI and MMR status to define patient groups in colorectal cancer studies~\cite{cohen2021accent, andre2020keynote177, guyot2021discordance}. Internal data came from TCGA-COAD (427 patients, 435 slides), TCGA-READ (151 patients, 151 slides), CPTAC-COAD (105 patients, 217 slides) and ARGO-CRC (595 patients, 2,650 slides). The external cohort was Nanfang-CRC (643 patients, 699 slides). Of 1,921 patients, 1,086 (56.5\%) were assigned to development, 192 (10.0\%) to internal evaluation and 643 (33.5\%) to external evaluation.

\noindent\textbf{\textit{Colorectal cancer pathological T category (2 classes).}} We classified primary colorectal tumors by depth of invasion, grouping T1--T2 and T3--T4 tumors. Internal data came from TCGA-COAD (414 patients, 422 slides), TCGA-READ (141 patients, 141 slides), CPTAC-COAD (109 patients, 226 slides), ARGO-CRC (595 patients, 2,653 slides) and Fuzhou-CRC (444 patients, 444 slides). The external cohort was Nanfang-CRC (948 patients, 1,025 slides). Of 2,651 patients, 1,447 (54.6\%) were assigned to development, 256 (9.7\%) to internal evaluation and 948 (35.8\%) to external evaluation.

\noindent\textbf{\textit{Colorectal cancer pathological N category (2 classes).}} We predicted regional lymph node involvement, distinguishing node-negative (N0) from node-positive disease. Internal data came from TCGA-COAD (415 patients, 423 slides), TCGA-READ (140 patients, 140 slides), CPTAC-COAD (109 patients, 226 slides), ARGO-CRC (597 patients, 2,662 slides) and Fuzhou-CRC (444 patients, 444 slides). The external cohort was Nanfang-CRC (948 patients, 1,025 slides). Of 2,653 patients, 1,449 (54.6\%) were assigned to development, 256 (9.6\%) to internal evaluation and 948 (35.7\%) to external evaluation.

\noindent\textbf{\textit{Colorectal cancer overall pathological stage (2 classes).}} We classified colorectal tumors by overall pathological stage, grouping stages I--II and III--IV. Internal data came from TCGA-COAD (423 patients, 431 slides), TCGA-READ (146 patients, 147 slides), CPTAC-COAD (110 patients, 229 slides), ARGO-CRC (606 patients, 2,714 slides) and Fuzhou-CRC (443 patients, 443 slides). The external cohort was Nanfang-CRC (948 patients, 1,025 slides). Of 2,676 patients, 1,468 (54.9\%) were assigned to development, 260 (9.7\%) to internal evaluation and 948 (35.4\%) to external evaluation.

\noindent\textbf{\textit{Colorectal cancer overall survival.}} We modelled overall survival from the recorded time to death or censoring in patients with colorectal cancer. Internal data came from TCGA-COAD (432 patients, 440 slides), TCGA-READ (155 patients, 156 slides), CPTAC-COAD (103 patients, 214 slides) and ARGO-CRC (608 patients, 2,723 slides). The external cohort was Nanfang-CRC (294 patients, 301 slides). Of 1,592 patients, 1,103 (69.3\%) were assigned to development, 195 (12.2\%) to internal evaluation and 294 (18.5\%) to external evaluation.

\noindent\textbf{\textit{Thyroid cancer overall survival.}} We modelled overall survival from the recorded time to death or censoring in patients with thyroid cancer. Internal data came from TCGA-THCA (506 patients, 519 slides). The external cohort was ZJ1-THCA (720 patients, 720 slides). All 506 (41.3\%) internal patients entered development, and 720 (58.7\%) patients comprised the external evaluation set. No internal holdout was drawn because TCGA-THCA was the only internal cohort.

\noindent\textbf{\textit{Thyroid cancer disease-free survival.}} We estimated disease-free survival in thyroid cancer using the recorded follow-up time and event or censoring status for each patient. Internal data came from TCGA-THCA (357 patients, 362 slides). The external cohort was ZJ1-THCA (717 patients, 717 slides). All 357 (33.2\%) internal patients entered development, and 717 (66.8\%) patients comprised the external evaluation set. No internal holdout was drawn because TCGA-THCA was the only internal cohort.

\noindent\textbf{\textit{Gastric cancer overall survival.}} We modelled overall survival from the recorded time to death or censoring in patients with gastric cancer. Internal data came from TCGA-STAD (370 patients, 395 slides), YN1-Gastric (260 patients, 260 slides) and YN3-Gastric (320 patients, 320 slides). The external cohort was Nanfang-Gastric (462 patients, 540 slides). Of 1,412 patients, 807 (57.2\%) were assigned to development, 143 (10.1\%) to internal evaluation and 462 (32.7\%) to external evaluation.

\noindent\textbf{\textit{Gastric cancer disease-free survival.}} We estimated disease-free survival in gastric cancer using the recorded follow-up time and event or censoring status for each patient. Internal data came from TCGA-STAD (237 patients, 252 slides), YN1-Gastric (260 patients, 260 slides) and YN3-Gastric (320 patients, 320 slides). The external cohort was Nanfang-Gastric (455 patients, 531 slides). Of 1,272 patients, 694 (54.6\%) were assigned to development, 123 (9.7\%) to internal evaluation and 455 (35.8\%) to external evaluation.

\noindent\textbf{Model training and evaluation.} Before fitting each task-specific model, we ranked features in the development set by absolute univariable log odds ratio or log hazard ratio per interquartile range. We applied feature-specific missing-value handling and transformations to the selected patient-level features (Supplementary Methods~\ref{sec:supp-pathomic-preprocessing}). Within each training fold, we removed features with all values missing, imputed remaining missing values using training-fold medians and excluded features with negligible variance. Retained features were standardised using training-fold means and standard deviations. The fitted preprocessing pipeline was applied unchanged to the corresponding validation fold. For classification tasks, we fitted L1-regularized logistic regression. For survival tasks, we fitted an L1-regularized discrete-time linear hazard model with interval cutpoints at the 25th, 50th, 75th, and 90th percentiles of observed event times in the training fold, using an unweighted censoring-aware likelihood. Interval hazards were then converted to survival probabilities, and risk was defined as the negative mean survival probability across the four cutpoints. All models were optimized via full-batch proximal gradient descent for up to 2,000 iterations, stopping early if the gradient mapping norm reached $10^{-7}$ or below. We limited each feature panel to a maximum of 50 features. For each task, the regularization strength and optimal panel size were selected based on mean performance across the five cross-validation folds within the development set. The final model was then refitted on the full development set using the fixed hyperparameters, yielding a single model and feature panel for each task.

\noindent\textbf{Exploratory biomarker discovery.} For each task or subtype, features with nonzero coefficients in the final development model were eligible for exploratory biomarker discovery. We ranked these features by the absolute magnitude of their development log ORs or log HRs, estimated per interquartile-range increase, and shortlisted up to ten features. We then excluded shortlisted features whose estimated effects had opposite directions in the development and external cohorts. The remaining exploratory discovered biomarkers are presented in Supplementary Table~\ref{tab:lasso-biomarker-features}. For Kaplan--Meier stratification, patients were dichotomized at the cohort-specific median predicted risk score (Fig.~\ref{fig:tme-profiling}d). We likewise stratified overall survival by one spatial immune biomarker per cancer type using cohort-specific median biomarker values (Fig.~\ref{fig:biomarker-signatures}a). For ACT analysis in colorectal cancer, we evaluated all colorectal cancer patients with available ACT annotations and dichotomized the tumor--lymphocyte proximity biomarker using its median value and applied this threshold to the stage III subgroup. In both the full patient group and the stage III subgroup, we fitted Cox models with biomarker group, ACT status and a biomarker group $\times$ ACT interaction term (Fig.~\ref{fig:biomarker-signatures}c).

%% file: sections/methods/07_ethics.tex
\subsection{Ethics approval}\label{sec:methods-ethics}

This project has been reviewed and approved by the Human and Artefacts Research Ethics Committee (HAREC) of The Hong Kong University of Science and Technology.
The protocol number is HREP-2025-0024.

%% file: sections/data_availability.tex
\section*{Data availability}

Public datasets used for pretraining and segmentation are available from the sources listed in Supplementary Tables~\ref{tab:pretraining-data-sources} and \ref{tab:downstream-data-sources}.
For tumor profiling and clinical prediction, TCGA data are available through the \href{https://portal.gdc.cancer.gov/}{NCI Genomic Data Commons}, CPTAC histopathology images through \href{https://www.cancerimagingarchive.net/research/cptac-imaging-proteomics/}{The Cancer Imaging Archive} and ARGO data through the \href{https://platform.icgc-argo.org/}{ICGC ARGO Data Platform}, subject to the respective repositories’ access requirements.
Researchers may request access to private data from participating hospitals by contacting the corresponding author.
These data include the Nanfang and PWH segmentation datasets and nine private clinical cohorts used for clinical prediction and biomarker discovery (SDPH-BRCA, ZJ1-BRCA-A, ZJ1-BRCA-B, Fuzhou-CRC, Nanfang-CRC, ZJ1-THCA, YN1-Gastric, YN3-Gastric and Nanfang-Gastric).
Access is subject to the necessary ethical approvals and the data-sharing policies of the institution that provided each dataset.

%% file: sections/code_availability.tex
\section*{Code availability}

The code and weights of PathMarker will be released upon acceptance.

%% file: sections/funding_acknowledgement.tex
\section*{Funding acknowledgment}

This work was supported by the National Key R\&D Program of China (Project No. 2023YFE0204000), Hong Kong Innovation and Technology Commission (Project No. PRP/086/24FX and ITC-SKLNSD26SC01), the Research Grants Council of the Hong Kong Special Administrative Region, China (Project No. R6003-22 and JLFS/M-604/24), Shenzhen Science and Technology Innovation Committee Fund (Project No. KCXFZ20230731094059008), the Innovative Research Team of Yunnan Province (202505AS350013 and 202405AS350016), and the First-Class Discipline Team of Kunming Medical University (2024XKTDYS08, 2024XKTDTS06, and 2024XKTDTS03).

%% file: sections/author_contributions.tex
\section*{Author contributions}

H.C. supervised the project. Q.Z. and H.C. conceived and designed the project. Q.Z. designed the framework and curated the datasets. Q.Z. developed the software and maintained the codebase. Q.Z. and D.C. conducted the experiments, and prepared the figures and visualizations. Q.Z., D.C. and H.C. wrote the manuscript. D.C., J.H., Y.W., Z.C., L.W., Y.C. (Yu Cai), A.A., S.D., Y.C. (Yuxi Chen), S.Y.S.C., D.L., Z.Z., and H.T. contributed to reviewing the results. Y.W., Y.X. (Yingxue Xu), L.L. (Ling Liang), J.M., F.Z., D.L., Z.Z., H.T., Y.X. (Yali Xu), L.Q., Z.L., Q.C., X.Z., L.L. (Li Liang) and R.C.K.C. collected and processed the clinical data.

%% file: sections/supplementary_information.tex
\begin{appendices}

\input{sections/supplementary_methods.tex}

\FloatBarrier

\section{Supplementary figures}\label{secA2}
\input{extended_figures/segmentation_distribution/segmentation_distribution.tex}\FloatBarrier
\input{extended_figures/nnunet_comparison/nnunet_comparison.tex}\FloatBarrier
\input{extended_figures/internal_benchmark/internal_benchmark.tex}\FloatBarrier
\input{extended_figures/nuclear_instance_segmentation/instance_class_examples.tex}\FloatBarrier
\input{extended_figures/finetuning_comparison/finetune_comparison.tex}\FloatBarrier
\input{extended_figures/segmentation_ablations/segmentation_ablations.tex}\FloatBarrier
\input{extended_figures/external_clinical_performance/external_clinical_performance.tex}\FloatBarrier
\input{extended_figures/spatial_biomarker_visualization/spatial_biomarker_visualization.tex}\FloatBarrier

\section{Supplementary tables}\label{secA1}

\input{extended_tables/pretraining/pretrain_sources.tex}\FloatBarrier
\input{extended_tables/pretraining/pretrain_datasets.tex}\FloatBarrier
\input{extended_tables/pretraining/pretrain_overview.tex}\FloatBarrier
\input{extended_tables/datasets/downstream_sources.tex}\FloatBarrier
\input{extended_tables/datasets/downstream_overview.tex}\FloatBarrier
\input{extended_tables/finetuning/ft_datasets.tex}\FloatBarrier
\input{extended_tables/finetuning/histological_structure_summary.tex}\FloatBarrier
\input{extended_tables/finetuning/concept_summary.tex}\FloatBarrier

\input{extended_tables/methods/methods_architecture.tex}\FloatBarrier
\input{extended_tables/methods/methods_implementation_configuration.tex}\FloatBarrier
\input{extended_tables/methods/methods_training_configuration.tex}\FloatBarrier
\input{extended_tables/finetuning/ft_internal.tex}\FloatBarrier
\input{extended_tables/finetuning/internal_by_histological_structure.tex}\FloatBarrier
\input{extended_tables/finetuning/internal_by_concept.tex}\FloatBarrier
\input{extended_tables/finetuning/ft_external.tex}\FloatBarrier
\input{extended_tables/finetuning/external_by_histological_structure.tex}\FloatBarrier
\input{extended_tables/finetuning/external_by_concept.tex}\FloatBarrier
\input{extended_tables/finetuning/ft_irregularity.tex}\FloatBarrier
\input{extended_tables/finetuning/ft_size.tex}\FloatBarrier
\input{extended_tables/finetuning/ft_density.tex}\FloatBarrier
\input{extended_tables/finetuning/ft_prompts.tex}\FloatBarrier
\input{extended_tables/finetuning/ft_pastel_prompt_internal.tex}\FloatBarrier
\input{extended_tables/finetuning/ft_pastel_prompt_external.tex}\FloatBarrier
\input{extended_tables/nuclear_classification/nuclear_classification_benchmark.tex}\FloatBarrier


\input{extended_tables/biomarkers/lasso_performance.tex}\FloatBarrier
\input{extended_tables/biomarkers/biomarker_features.tex}\FloatBarrier
\input{extended_tables/biomarkers/clinical_cohort_counts.tex}\FloatBarrier

\end{appendices}

\renewcommand{\refname}{Supplementary References}
\bibliographystyle{bst/sn-nature}
\bibliography{sn-bibliography}

%% file: sections/supplementary_methods.tex
\section{Supplementary Methods}\label{sec:supp-methods}

\input{sections/supplementary_methods/01_data_preparation.tex}

\input{sections/supplementary_methods/02_concept_extraction.tex}

\input{sections/supplementary_methods/03_pretraining_implementation.tex}

\input{sections/supplementary_methods/04_segmentation_implementation.tex}
\input{sections/supplementary_methods/05_pathomic_feature_preprocessing.tex}

%% file: sections/supplementary_methods/01_data_preparation.tex
\subsection{Data preparation and split construction}\label{sec:supp-datasets}

The public source, original task and licence URL for each dataset are listed in Supplementary Tables~\ref{tab:pretraining-data-sources} and \ref{tab:downstream-data-sources}.
For each record, we retained the source dataset, original image identifier, anatomical site, canonical concept, corresponding mask identifier where applicable, and any available patient-level identifier.
Potential overlap with pretraining was assessed using dataset provenance and identifier matching.
Verified overlapping cases were removed from pretraining.
For CPM and PanNuke, where patient-level overlap could not be quantified, the 20\% of patches least similar to same-cancer PathGen patches were held out.

Whole-slide images and patche exceeding 1,500 pixels along either axis were partitioned into 1,024-pixel windows.
For an axis of length $D>1,500$ pixels, $K=\lceil D/1,024\rceil$ windows were placed with adjacent overlap $(1,024K-D)/(K-1)$ pixels.
The same window coordinates were applied to the corresponding masks.

%% file: sections/supplementary_methods/02_concept_extraction.tex
\subsection{Pretraining concept extraction}\label{sec:supp-concepts}

DeepSeek-V3.1-Terminus received the pathology report as its input.
The model was instructed to extract explicitly supported, spatially localizable entities with high precision.
The complete system prompt, user template and output schema are reproduced in Supplementary Note~1.

\noindent\textbf{Supplementary Note 1. Exact concept-extraction prompt.} The system message was:

\begin{lstlisting}[basicstyle=\ttfamily\footnotesize,breaklines=true,columns=fullflexible]
You are an expert computational pathologist specializing in high-precision medical entity extraction from pathology text.

Task:
Extract all pathology-relevant biological entities from the provided pathology description.
[IMPORTANT] Your objective is high PRECISION rather than high recall. Only extract entities that are explicitly supported by the input text or can be inferred with high confidence from standard pathology usage. Do not invent entities, diagnoses, or morphological attributes that are not grounded in the text.

Guidelines:
1. Extract only entities explicitly supported by the text that correspond to a spatially localizable and annotatable biological object, tissue structure, cell or nuclear object/population, lesion, or diagnostic region.
2. Prefer concrete pathological entities over abstract, weakly grounded, global, or stylistic descriptions.
3. EXCLUDE abstract or overly broad morphology phrases such as "dense architecture/structure/feature/pattern". DO NOT extract generic entities such as tissue, cells, or nuclei.
4. Normalize to canonical pathology phrases, preserving only diagnostically informative modifiers and excluding vague, stylistic, redundant, or biologically uninformative descriptors.
5. Merge duplicate within the same histological structure level (e.g., tissue and cellular levels) into a single canonical entity.
6. For cellular or nuclei extraction, prefer concrete localizable objects over feature phrases describing size, shape, or other characteristics alone.
7. EXCLUDE negated, absent, speculative, suspicious, or low-value phrases.
8. Return no more than 4 entities for one description. If no valid entity is supported, return an empty list.

Output requirements:
Return the result in valid JSON only, using the following schema:
{
  "finding": [
    {"entity": "..."}
  ]
}
\end{lstlisting}

The user message template was:

\begin{lstlisting}[basicstyle=\ttfamily\footnotesize,breaklines=true,columns=fullflexible]
Now extract entities from the following pathology description:

{pathology_text}
\end{lstlisting}

%% file: sections/supplementary_methods/03_pretraining_implementation.tex
\subsection{\ModelName{} pretraining implementation}\label{sec:supp-architecture}

\noindent\textbf{Architecture and training configuration.} Supplementary Table~\ref{tab:methods-architecture} identifies the origin and trainability of each component.
For each image--concept pair, the pretraining wrapper called the SAM~3 image encoder~\cite{carion2026sam3} once and concatenated tokens from the final two feature-pyramid levels.
The concept representation then queried the image tokens through concept-conditioned attention to produce the aligned image representation.
The hyperbolic parameters were learnt jointly with the resulting image and text representations.
Parameter initialization, numerical bounds and optimizer-specific settings are reported in Supplementary Table~\ref{tab:methods-implementation}.
The stage-level training schedule is reported in Supplementary Table~\ref{tab:methods-training}.

\noindent\textbf{Hierarchy calibration.} Calibration ended after 1,000 valid training forwards.
A forward was valid when the globally gathered batch contained at least one seed parent--child pair.
Throughout pretraining, matched text--image pairs were regularized for every concept.
During calibration, text--text and additional parent-text--child-image constraints were restricted to seed relations.
At the end of calibration, we encoded the complete pretraining concept vocabulary once using the current text encoder.
The activation threshold was the linearly interpolated empirical 95th percentile (Q95) of the seed relative cone angles.
Specifically, for $M$ seed angles sorted as $s_{(1)}\le\cdots\le s_{(M)}$, we set $h=0.95(M-1)$, $k=\lfloor h\rfloor$ and $w=h-k$, giving $Q_{0.95}=(1-w)s_{(k+1)}+w s_{(\min\{k+2,M\})}$.
The snapshot and relation selection were detached from gradient computation, and the resulting graph was frozen for the remainder of pretraining.
Model parameters continued to update, with relation-based constraints applied to all stored relations represented in each batch.

%% file: sections/supplementary_methods/04_segmentation_implementation.tex
\subsection{Segmentation implementation and supplementary analyses}\label{sec:supp-segmentation}

\noindent\textbf{Finetuning, prompting and evaluation configuration.} Each training sample was paired with the concept extracted from its dataset metadata and could additionally receive a spatial prompt.
When enabled, point prompts were sampled within the target mask and box prompts were generated by perturbing its tight bounding box.
The semantic objective combined focal and soft Dice losses.
Input transformations, prompt perturbations and loss settings are reported in Supplementary Table~\ref{tab:methods-implementation}.

Instance masks used the same image partitions as semantic finetuning.
Empty targets were discarded, and the auxiliary instance decoder was trained with a binary focal Hungarian matcher.
Its query count, matching costs and loss weights are reported in Supplementary Table~\ref{tab:methods-implementation}.
The patching rules and post-processing settings are reported in the same table.

All predicted masks were resized to the original sample dimensions before Dice calculation.
Point prompts were drawn once from each target mask and saved, ensuring that every compatible method received the same prompt set.
For fair comparison, we finetuned MedSAM, BiomedParse, PathSegmentor, and VISTA-PATH on \ModelName{}'s training samples using their respective original settings, and trained nnU-Net on each internal dataset following its official configuration.

\noindent\textbf{Supplementary Note 2. Reference analysis of instance segmentation and classification.} We benchmarked \ModelName{} against publicly released HoVer-Net checkpoints~\cite{graham2020hovernet} on our held-out samples.
The evaluation included PanNuke (1,484 images), CoNSeP (14 images), MoNuSAC2020 (78 images) and CoNIC2022 (981 images).
For \ModelName{} images requiring multiple tiles, each tile included a 32-pixel context margin.
Instances were matched one-to-one within shared context at mask IoU greater than 0.5 and their masks were merged before full-image instance IDs were assigned, the highest-confidence prediction determined the class of each merged instance.
Evaluation metrics comprised class-specific F1 scores and mean class panoptic quality (mPQ), capturing nuclear detection, classification and segmentation performance (Supplementary Table~\ref{tab:instance-segmentation-reference}).
For nuclear class $c$, panoptic quality was defined as
\begin{equation}
\mathrm{PQ}_c = \frac{\sum_{(g,p)\in\mathcal{T}_c}\operatorname{IoU}(g,p)}{|\mathcal{T}_c|+\tfrac{1}{2}\mathrm{FP}_c+\tfrac{1}{2}\mathrm{FN}_c},
\end{equation}
where $\mathcal{T}_c$ denotes matched ground-truth and predicted instances of class $c$ with intersection over union (IoU) greater than 0.5.
$\mathrm{FP}_c$ and $\mathrm{FN}_c$ denote unmatched predicted and ground-truth instances, respectively.
For evaluation, counts and matched IoUs were pooled across images, with
\begin{equation}
\mathrm{F1}_c = \frac{2|\mathcal{T}_c|}{2|\mathcal{T}_c|+\mathrm{FP}_c+\mathrm{FN}_c},
\qquad
\mathrm{mPQ} = \frac{1}{C}\sum_{c=1}^{C}\mathrm{PQ}_c,
\end{equation}
where $C$ is the number of evaluated nuclear classes.

\ModelName{} achieved broadly comparable mPQ values to HoVer-Net.
The HoVer-Net checkpoints were optimized using dataset-specific hyperparameters, and their training splits may overlap with our held-out samples.
These results therefore constitute a reference comparison under differing training and evaluation conditions.
Visualizations of representative instance segmentations are presented in Supplementary Fig.~\ref{fig:instance-class-examples}.

\noindent\textbf{Supplementary ablation analyses.} Both ablation analyses used dataset-level mean Dice scores from the 46 downstream datasets evaluated across all configurations. 
The objective ablation compared \ModelName{} without pretraining, \ModelName{} pretrained without the hierarchy loss and \ModelName{} pretrained with the overall objective (Supplementary Fig.~\ref{fig:segmentation-ablations}a).
The data-scale analysis evaluated \ModelName{} pretrained with 0\%, 20\% and 100\% image--concept pairs.
CONCH~\cite{lu2024conch}, pretrained on 1.17 million image--caption pairs, was included as a reference and finetuned on the same downstream data using the same training configuration as \ModelName{} (Supplementary Fig.~\ref{fig:segmentation-ablations}b).
95\% confidence intervals were estimated from 1,000 bootstrap resamples at the dataset level.

%% file: sections/supplementary_methods/05_pathomic_feature_preprocessing.tex
\subsection{Pathomic feature preprocessing}\label{sec:supp-pathomic-preprocessing}

Features were preprocessed after patient-level aggregation of slide-level features. Non-finite values were replaced with zero for neighbour-type proportions, fractions of cells with at least one specified neighbour, Calinski--Harabasz and Ball--Hall indices, cluster-extent, cluster-size and within-cluster-dispersion, and largest cluster size. For minimum-distance features defined within a fixed neighbourhood, non-finite values were replaced with the corresponding search radius (40 or 80~$\mu$m). Area, count, distance, perimeter, axis-length, cluster-size, cluster-extent and within-cluster-dispersion features were $\log(1 + x)$-transformed, with negative values treated as missing. All other features retained their original scale.

Within each training fold, entirely missing features were excluded, and remaining missing values were imputed using training-fold medians. Features with a standard deviation $\leq 10^{-8}$ were removed, and retained features were standardised using training-fold means and standard deviations. The fitted preprocessing parameters were applied unchanged to the corresponding validation fold.

%% file: extended_figures/segmentation_distribution/segmentation_distribution.tex
\begin{figure}[!h]
\centering
\includegraphics[width=\textwidth,height=0.80\textheight,keepaspectratio]{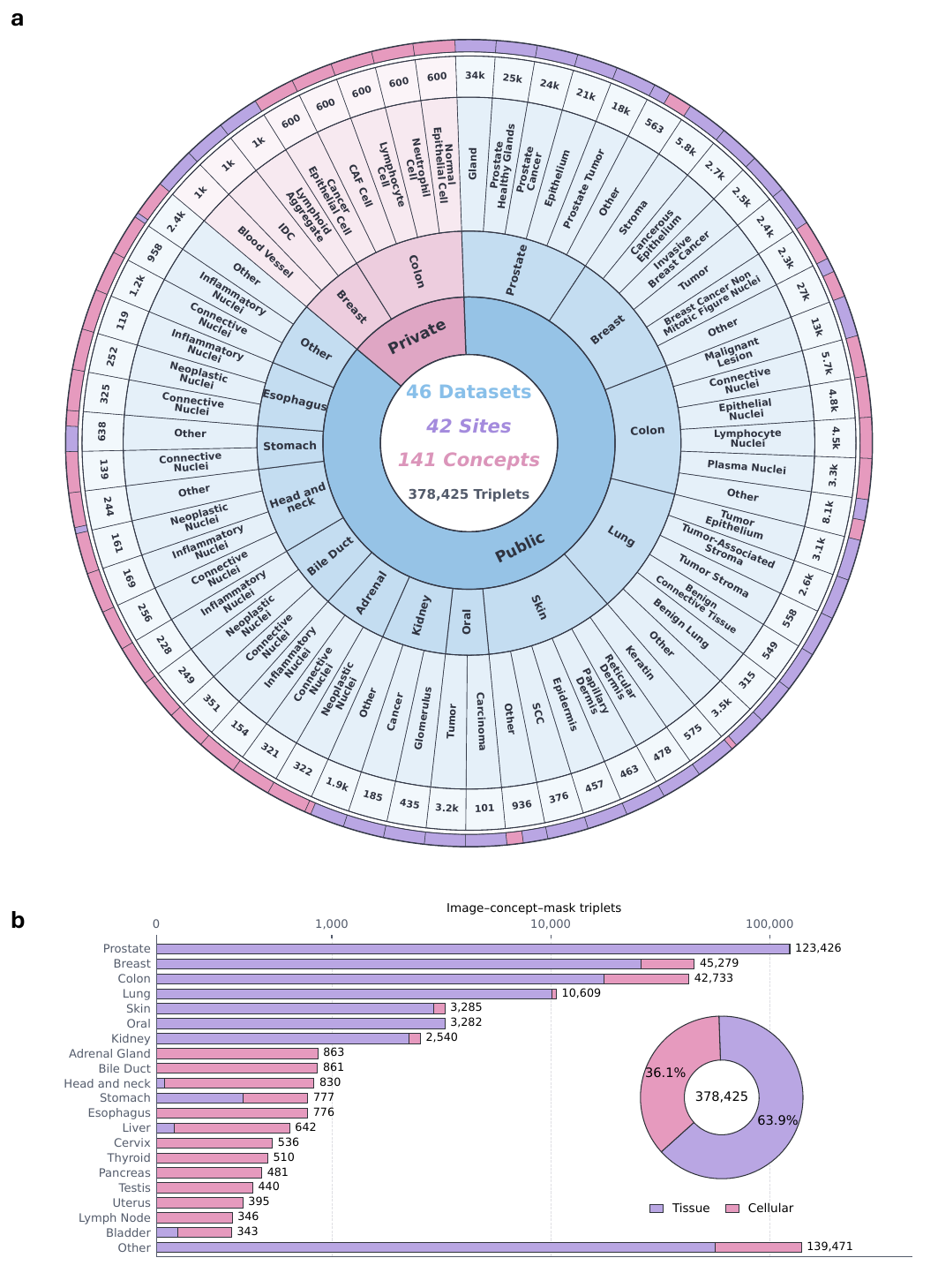}
\caption{\textbf{Composition of the segmentation benchmark.}
a, Public/private sources, anatomical sites and pathology concepts.
b, Image-concept-mask triplets across the 20 most represented sites. Other includes remaining and unspecified sites.}
\label{fig:segmentation-benchmark-distribution}
\end{figure}
\clearpage

%% file: extended_figures/nnunet_comparison/nnunet_comparison.tex
\begin{figure}[p]
\centering
\makebox[\textwidth][c]{\includegraphics[width=180mm]{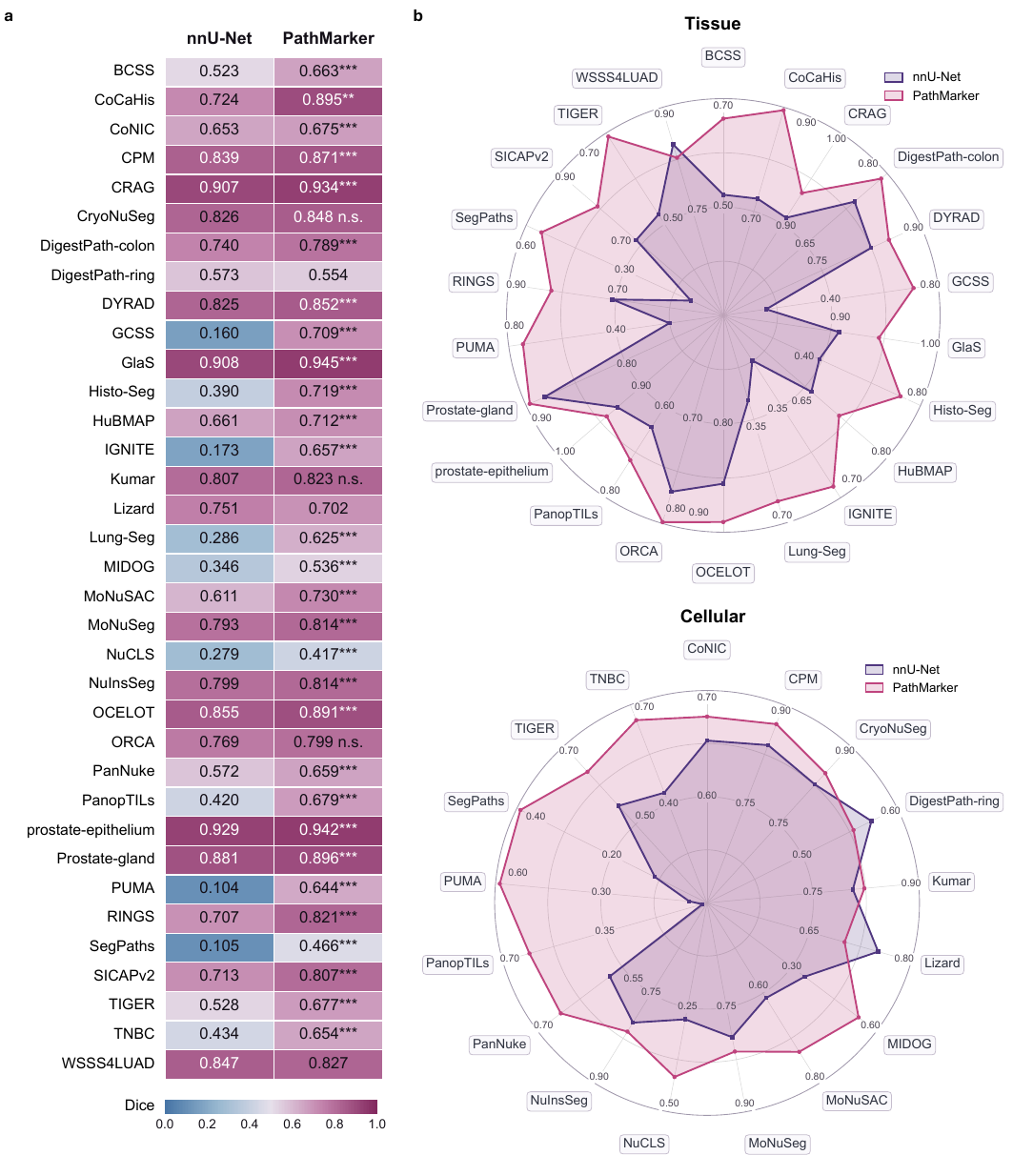}}
\caption{\textbf{Comparison of \ModelName{} and nnU-Net on internal segmentation datasets.}
\textbf{a}, Mean Dice scores across the 35 internal datasets. Asterisks mark datasets where \ModelName{} achieved a higher mean Dice than nnU-Net and the difference was significant in a two-sided paired Student's $t$-test: *$P<0.05$, **$P<0.01$ and ***$P<0.001$.
\textbf{b}, Mean Dice scores for tissue (top) and cellular (bottom) targets. Each spoke represents one dataset.}
\label{fig:nnunet-comparison}
\end{figure}
\clearpage

%% file: extended_figures/internal_benchmark/internal_benchmark.tex
\begin{figure}[p]
\centering
\makebox[\textwidth][c]{\includegraphics[page=1,width=180mm]{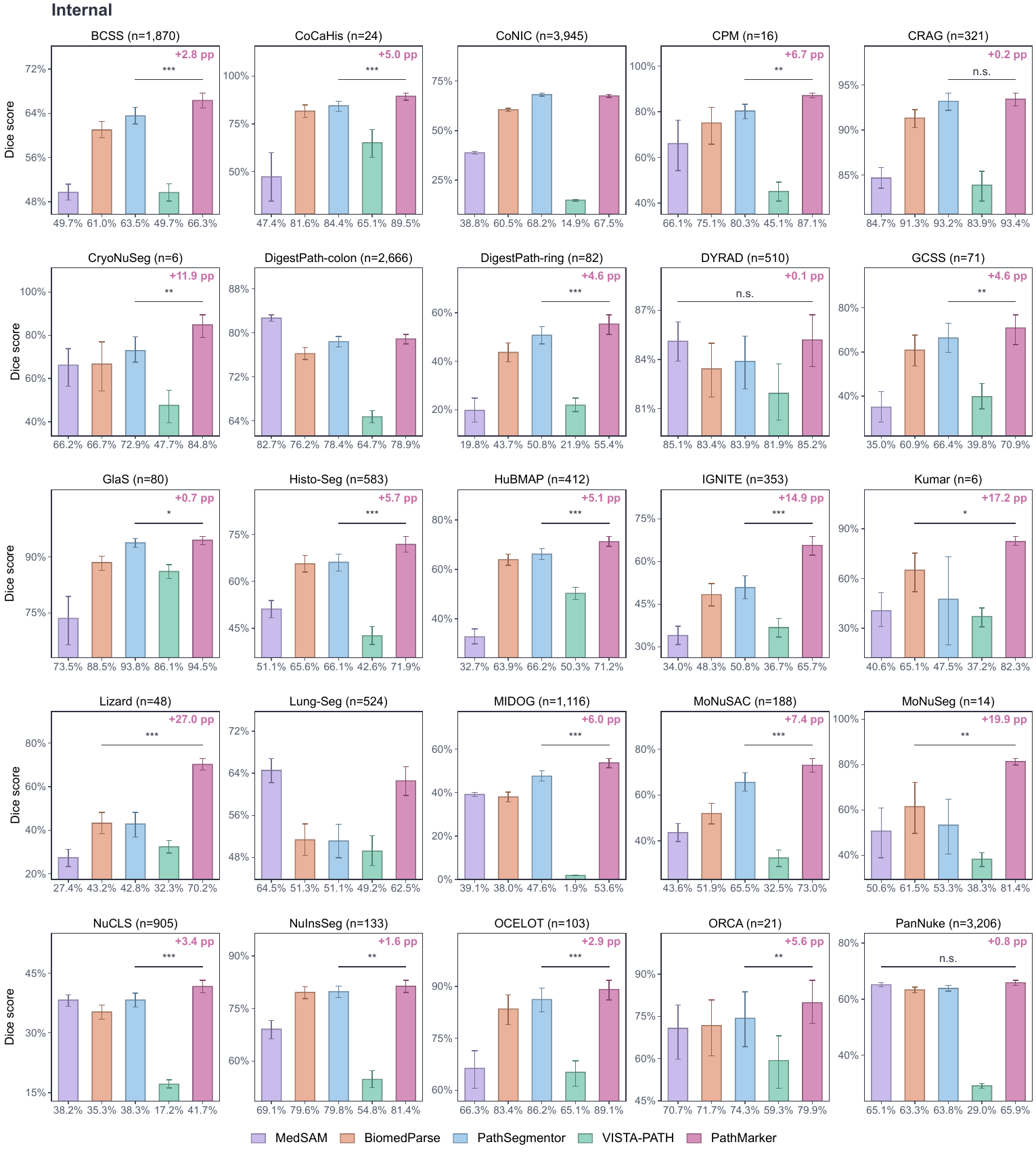}}
\caption{\textbf{Segmentation performance across 46 internal and external datasets.}
Bars show sample-level mean Dice scores with 95\% bootstrap CIs. Dataset titles report the number of evaluated segmentation samples (63,215 internal and 12,772 external in total). Labels below bars report mean Dice as percentages. Pink annotations show the absolute gain over the strongest foundation model baseline in percentage points (pp). Horizontal lines indicate two-sided paired Student's $t$-tests: *$P<0.05$, **$P<0.01$ and ***$P<0.001$. n.s., not significant.}
\label{fig:internal-benchmark}
\end{figure}
\clearpage
\begin{figure}[p]
\ContinuedFloat
\centering
\makebox[\textwidth][c]{\includegraphics[page=2,width=180mm]{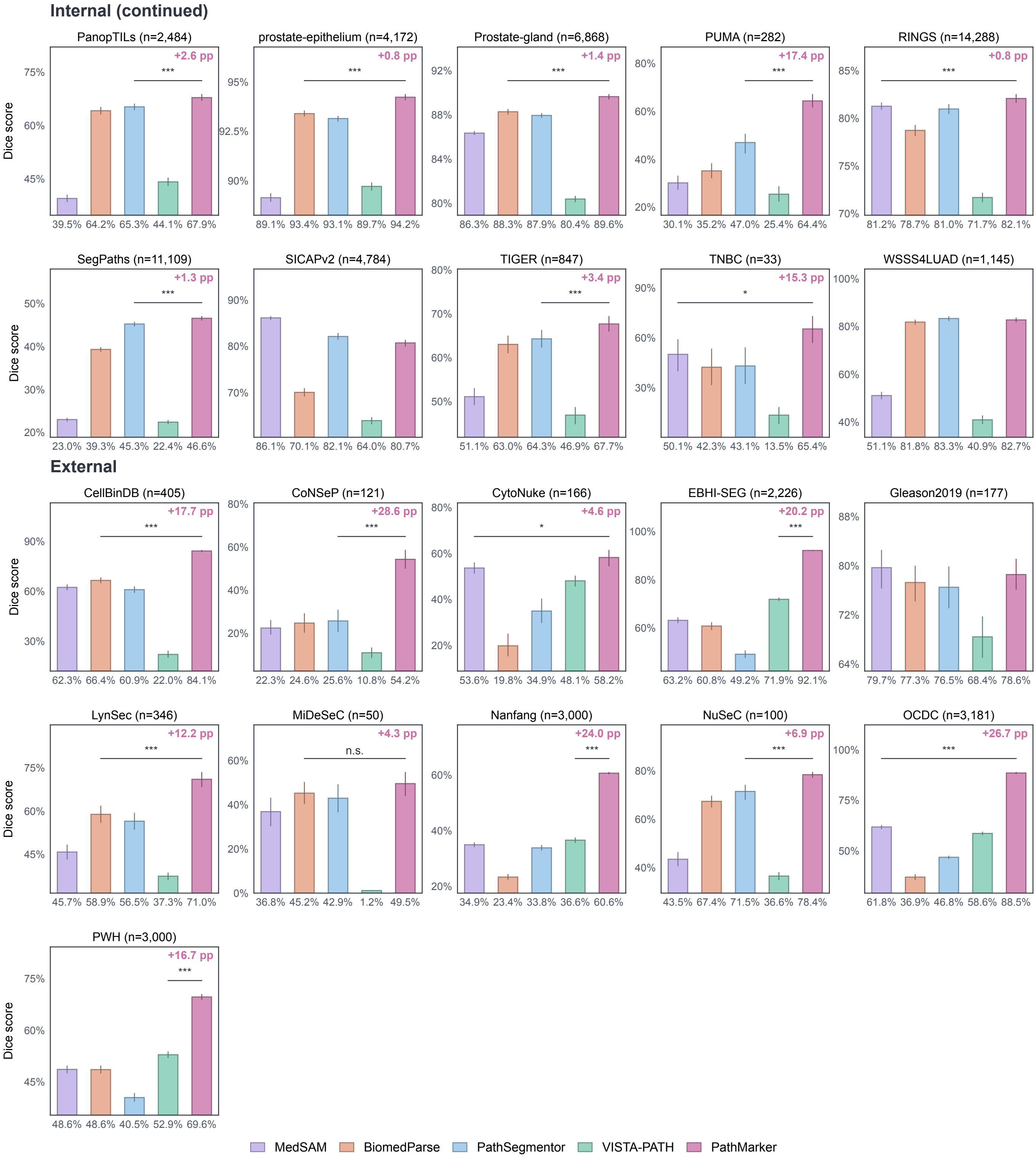}}
\caption[]{\textbf{Segmentation performance across 46 internal and external datasets (continued).}}
\end{figure}
\clearpage

%% file: extended_figures/nuclear_instance_segmentation/instance_class_examples.tex
\clearpage
\begin{figure}[p]
\centering
\makebox[\textwidth][c]{\includegraphics[width=180mm]{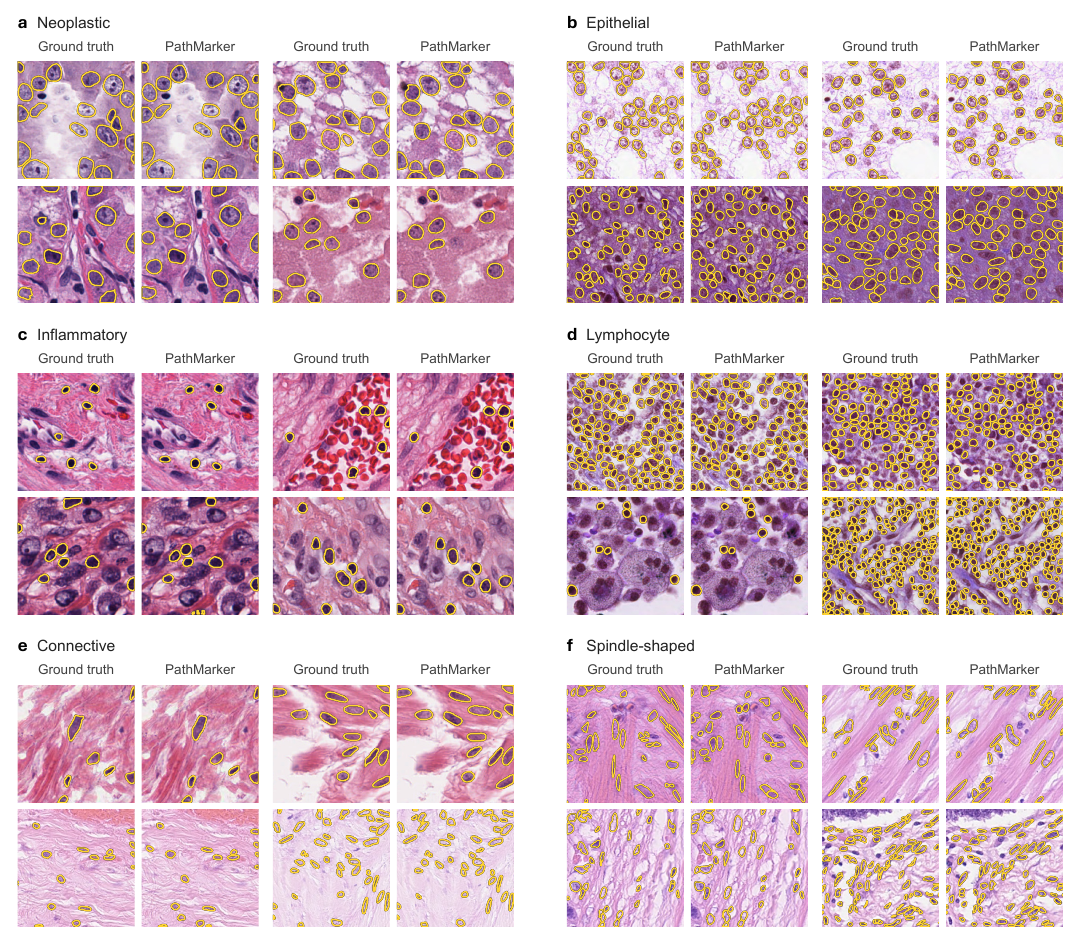}}
\caption{\textbf{Qualitative examples of nuclear instance segmentation.} \textbf{a--f}, Neoplastic, epithelial, inflammatory, lymphocyte, connective and spindle-shaped annotation categories. Four selected fields are shown per category. Each pair compares ground-truth annotations (left) with \ModelName{} predictions (right) on the same H\&E field. Gold contours delineate individual nuclei belonging to the indicated category. The spindle-shaped category groups fibroblast, muscle and endothelial nuclei according to the CoNSeP annotation scheme.}
\label{fig:instance-class-examples}
\end{figure}
\clearpage
\begin{figure}[p]
\ContinuedFloat
\centering
\makebox[\textwidth][c]{\includegraphics[width=180mm]{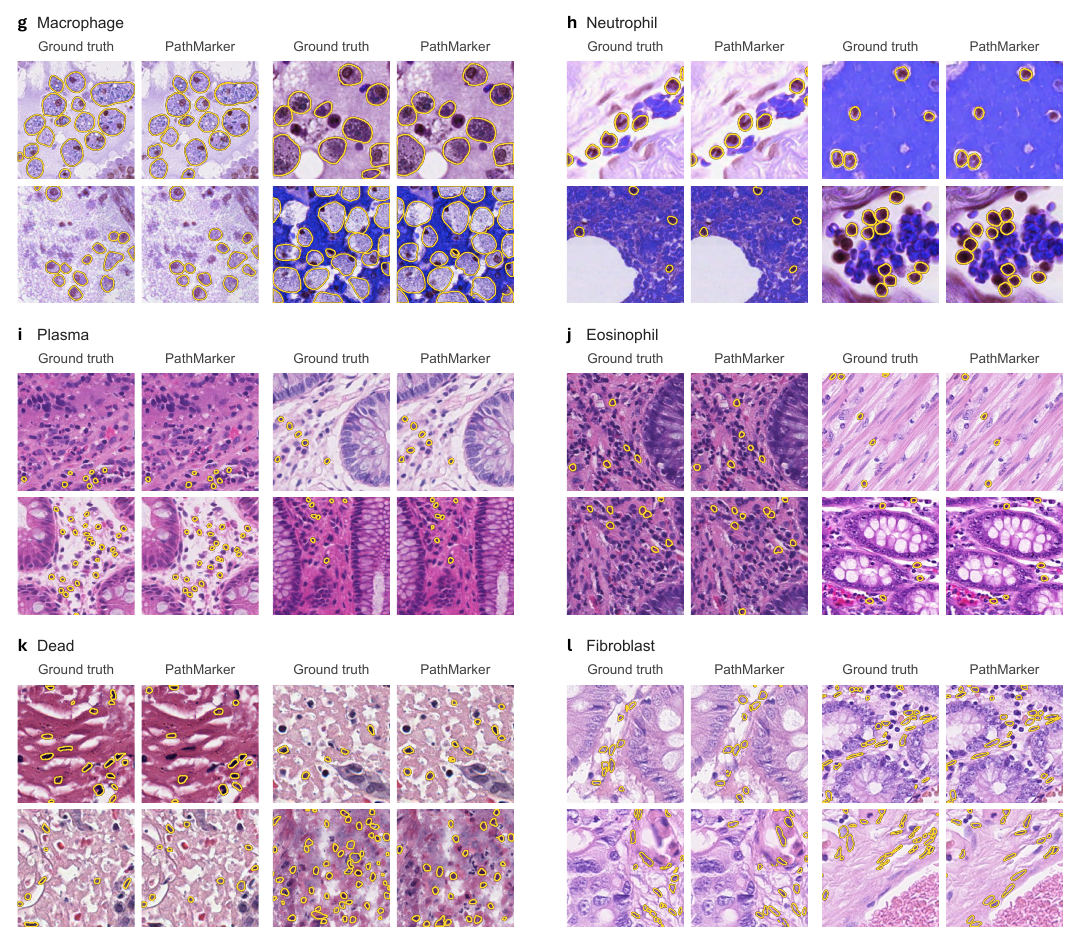}}
\caption{\textbf{Nuclear instance segmentation examples (continued).} \textbf{g--l}, Macrophages, neutrophils, plasma cells, eosinophils, dead nuclei and fibroblasts. Fibroblasts are shown separately in \textbf{l}, in addition to the combined spindle-shaped category in \textbf{f}. Display conventions are as in \textbf{a--f}.}
\end{figure}
\clearpage

%% file: extended_figures/finetuning_comparison/finetune_comparison.tex
\begin{figure}[htbp]
\centering
\includegraphics[width=\textwidth]{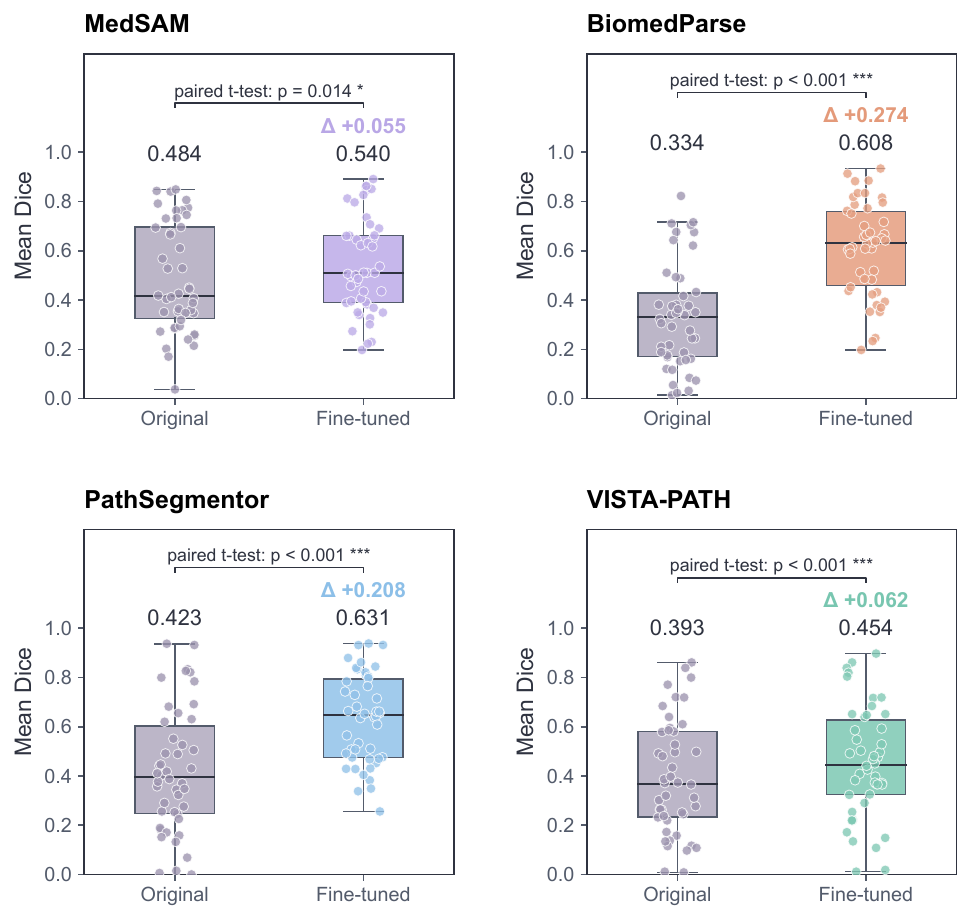}
\caption{Original versus fine-tuned baseline performance across canonical datasets. Each panel compares original (gray) and fine-tuned (colored) dataset-level mean Dice scores. Points denote datasets, boxes show medians and interquartile ranges, and whiskers extend to 1.5 times the interquartile range. Labels show means and mean Dice changes. Brackets indicate two-sided paired Student's $t$-tests: *$P<0.05$, **$P<0.01$ and ***$P<0.001$.}
\label{fig:finetune-comparison}
\end{figure}

%% file: extended_figures/segmentation_ablations/segmentation_ablations.tex
\begin{figure}[p]
\centering
\includegraphics[width=\textwidth]{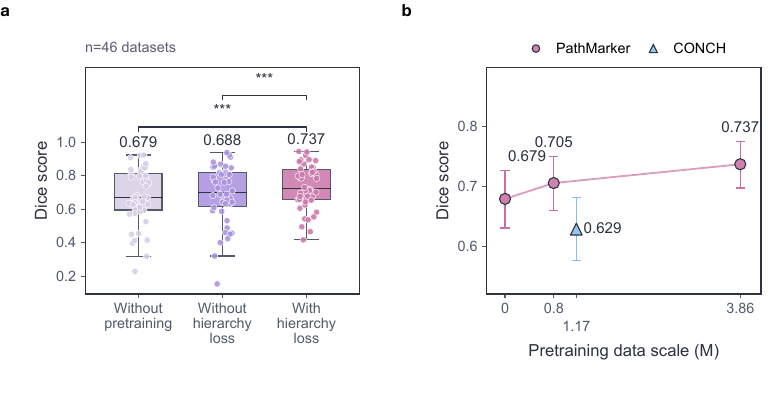}
\caption{\textbf{Effects of pretraining data scale and hierarchy loss on downstream segmentation.} a, Dataset-level Dice scores for \ModelName{} without pretraining, without hierarchy loss and with the complete objective ($n=46$ datasets). Points denote datasets. b, Mean Dice scores across pretraining data scales, with CONCH~\cite{lu2024conch} as a reference. Error bars show 95\% dataset-bootstrap CIs. Two-sided paired Student's $t$-tests in a: ***$P<0.001$.}
\label{fig:segmentation-ablations}
\end{figure}

%% file: extended_figures/external_clinical_performance/external_clinical_performance.tex
\begin{figure}[p]
\centering
\makebox[\textwidth][c]{\includegraphics[width=180mm]{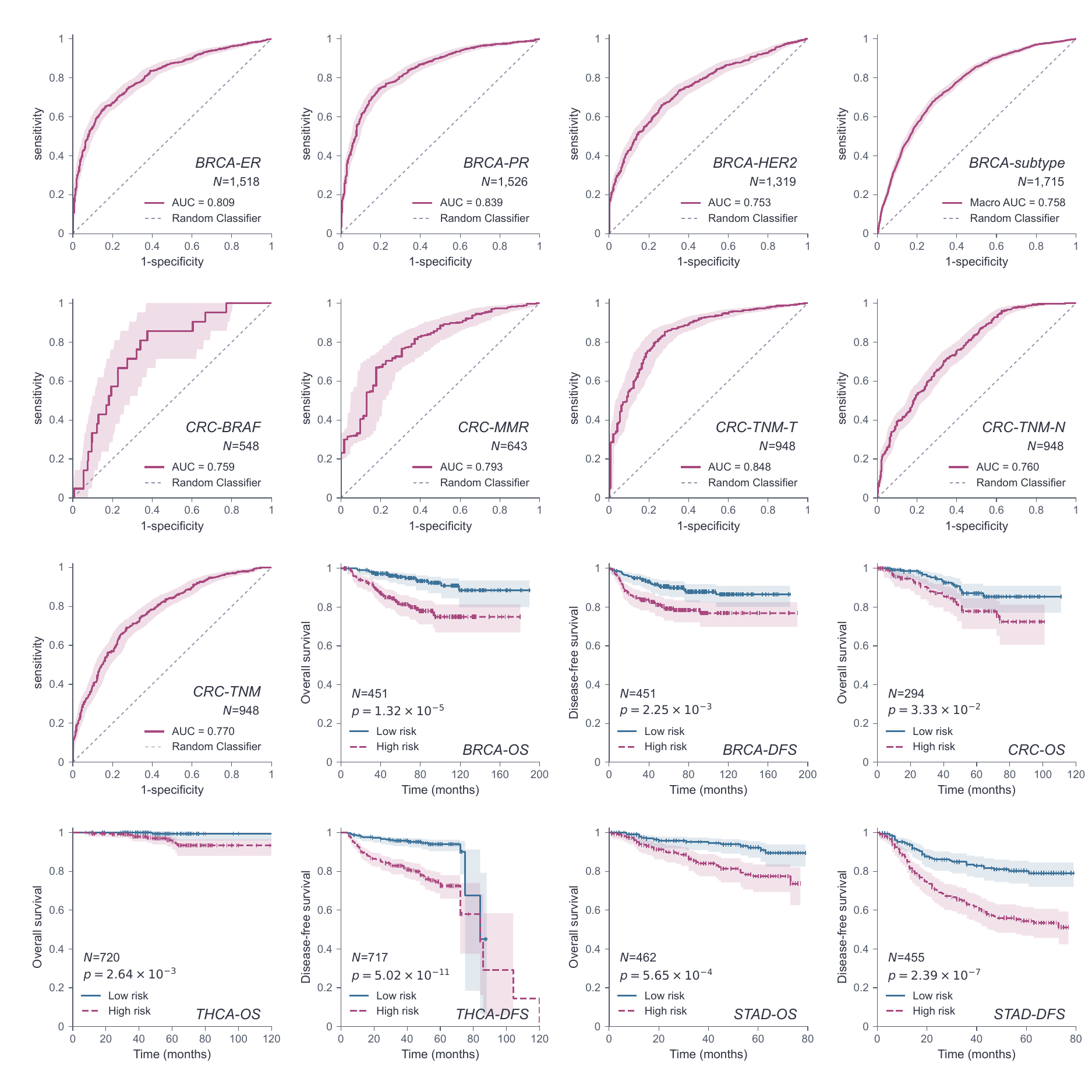}}
\caption{\textbf{External performance of the \ModelName{} framework across 16 clinical tasks.} Receiver operating characteristic (ROC) curves are shown for nine classification tasks, with the area under the curve (AUC) reported for each task. Breast cancer molecular subtype classification uses a macro-averaged one-versus-rest ROC curve. Kaplan--Meier curves are shown for seven survival tasks, with patients stratified by the median predicted risk score in the corresponding external cohort. Shaded bands indicate pointwise 95\% confidence intervals, and tick marks on the survival curves indicate censoring. Each panel shows the number of patients evaluated, and survival panels report two-sided log-rank $P$ values.}
\label{fig:external-clinical-performance}
\end{figure}
\clearpage

%% file: extended_figures/spatial_biomarker_visualization/spatial_biomarker_visualization.tex
\clearpage
\begin{figure}[p]
\centering
\captionsetup{width=164mm}
\makebox[\textwidth][c]{\includegraphics[width=164mm]{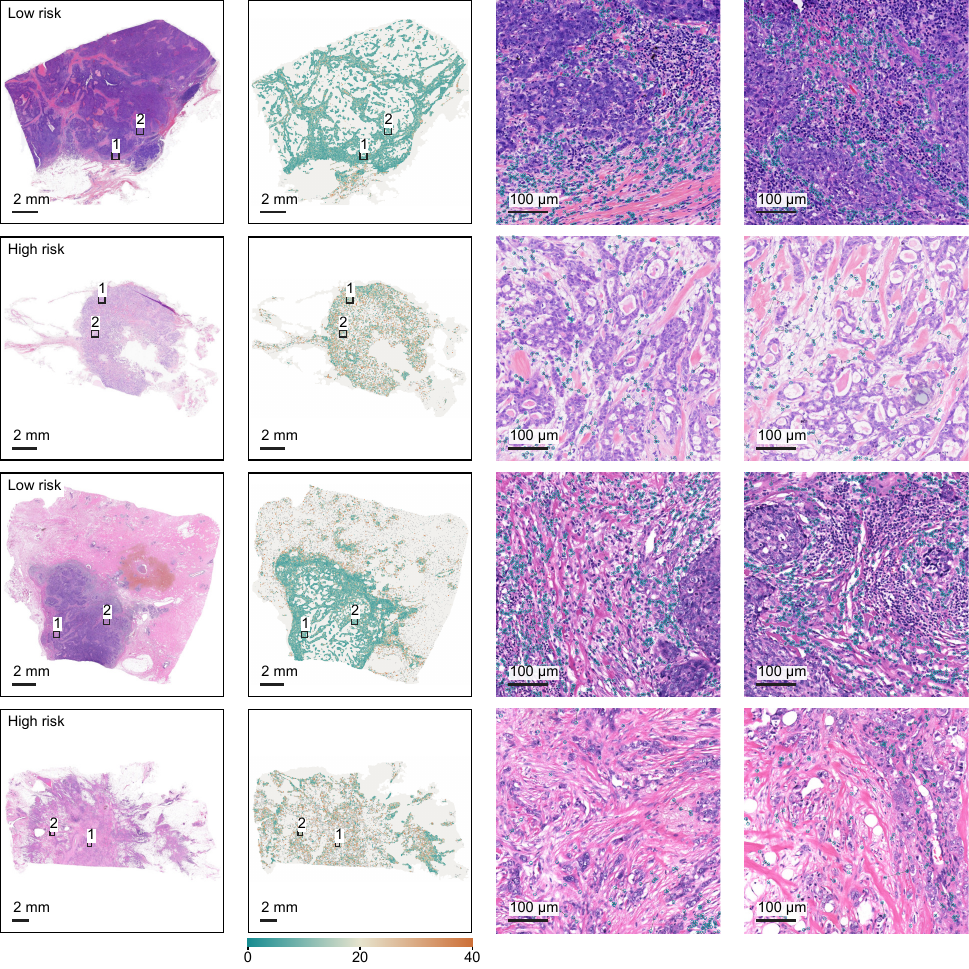}}
\caption{\textbf{Spatial biomarker examples in BRCA.} From left to right, H\&E, spatial map and two boxed fields. Map colors show the distance ($\mu$m) from each predicted stromal lymphocyte (LYM) to its nearest LYM within 40\,$\mu$m. Gray indicates no neighbor within range. In the fields, cyan rings mark LYM and lines connect nearest neighbors within range.}
\label{fig:spatial-biomarker-examples}
\end{figure}
\clearpage
\begin{figure}[p]
\ContinuedFloat
\centering
\captionsetup{width=164mm}
\makebox[\textwidth][c]{\includegraphics[width=164mm]{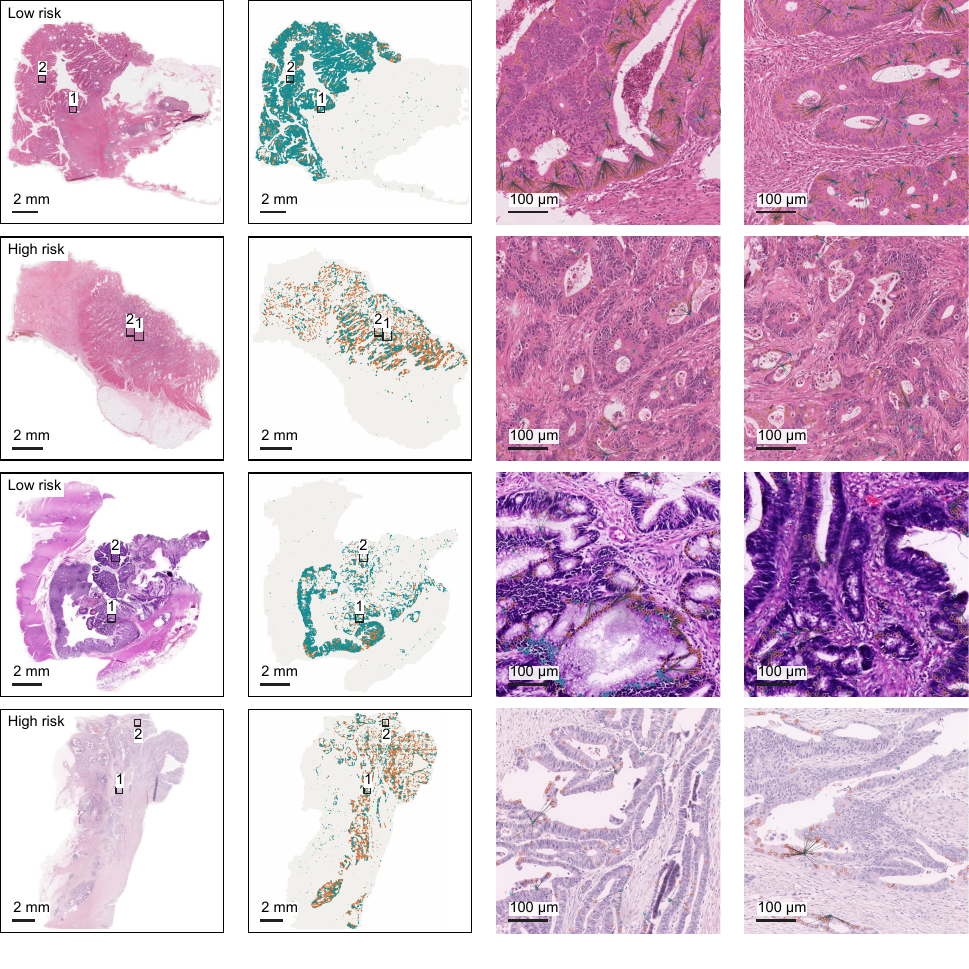}}
\caption{\textbf{Spatial biomarker examples in CRC (continued).} From left to right, H\&E, spatial map and two boxed fields. Teal map points mark predicted neoplastic cells in epithelial tissue with a lymphocyte (LYM) within 80\,$\mu$m. Orange indicates no LYM within range. Rings mark neoplastic cells (coral) and LYM (cyan), with lines to the nearest LYM within range.}
\end{figure}
\clearpage
\begin{figure}[p]
\ContinuedFloat
\centering
\captionsetup{width=164mm}
\makebox[\textwidth][c]{\includegraphics[width=164mm]{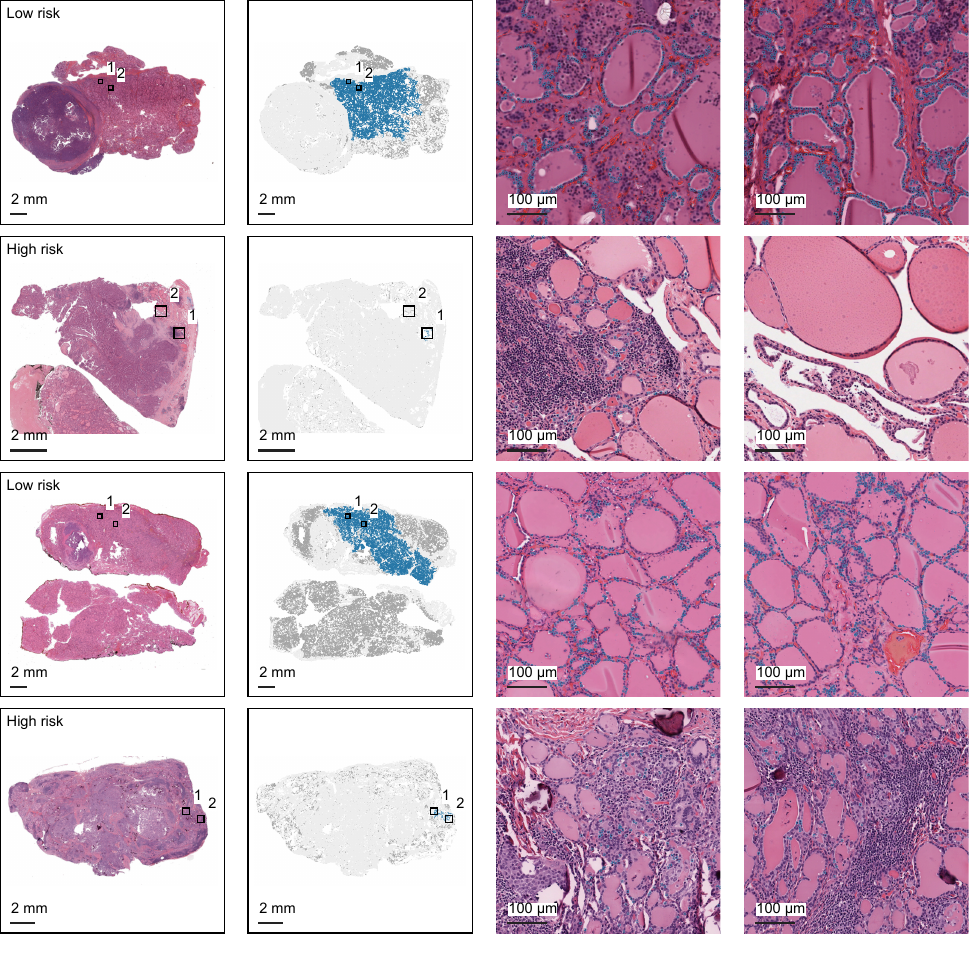}}
\caption{\textbf{Spatial biomarker examples in THCA (continued).} From left to right, H\&E, spatial map and two boxed fields. The spatial map highlights the largest lymphocyte cluster in epithelial tissue. Gray points mark the remaining epithelial lymphocytes. Blue circles in the magnified fields identify lymphocytes belonging to the largest cluster.}
\end{figure}
\clearpage
\begin{figure}[p]
\ContinuedFloat
\centering
\captionsetup{width=164mm}
\makebox[\textwidth][c]{\includegraphics[width=164mm]{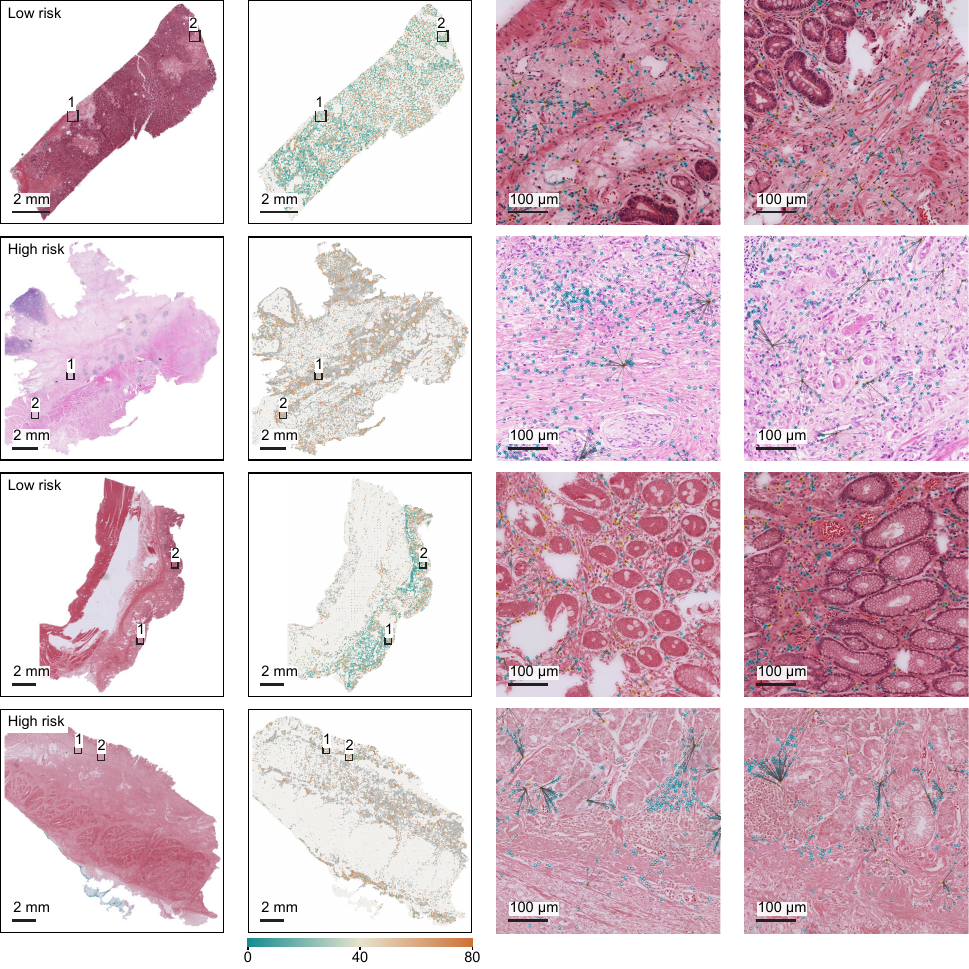}}
\caption{\textbf{Spatial biomarker examples in STAD (continued).} From left to right, H\&E, spatial map and two boxed fields. Map colors show the distance ($\mu$m) from each predicted stromal lymphocyte (LYM) to its nearest eosinophil (EOS) within 80\,$\mu$m. Gray indicates no EOS within range. Rings mark LYM (cyan) and EOS (gold), with lines to the nearest EOS within range.}
\end{figure}
\clearpage

%% file: extended_tables/pretraining/pretrain_sources.tex
\begingroup
\scriptsize
\setlength{\tabcolsep}{2.0pt}
\renewcommand{\arraystretch}{1.05}
\begin{longtable}{@{}p{0.18\textwidth}p{0.76\textwidth}@{}}
\caption{Pretraining data sources.}\label{tab:pretraining-data-sources}\\
\toprule
Dataset & Link \\
\midrule
\endfirsthead
\multicolumn{2}{@{}l@{}}{\textit{Continued from previous page}} \\
\toprule
Dataset & Link \\
\midrule
\endhead
\midrule
\multicolumn{2}{r@{}}{\textit{Continued on the next page}} \\
\endfoot
\bottomrule
\endlastfoot
ADPv2 & \url{https://zenodo.org/records/15307021} \\
BACH & \url{https://zenodo.org/records/3632035} \\
BCSS-WSSS & \url{https://drive.google.com/drive/folders/1iS2Z0DsbACqGp7m6VDJbAcgzeXNEFr77} \\
BreaKHis & \url{https://web.inf.ufpr.br/vri/databases/breast-cancer-histopathological-database-breakhis/} \\
BreCaHAD & \url{https://www.kaggle.com/datasets/truthisneverlinear/brecahad} \\
Chaoyang & \url{https://drive.google.com/drive/folders/1xsrHjn-WyHGazYtpMqHo9h2w349eYCYO} \\
HunCRC & \url{https://wiki.cancerimagingarchive.net/pages/viewpage.action?pageId=91357370} \\
LC25000 & \url{https://www.kaggle.com/datasets/javaidahmadwani/lc25000} \\
LUAD-HistoSeg & \url{https://drive.google.com/drive/folders/1E3Yei3Or3xJXukHIybZAgochxfn6FJpr} \\
PathGen & \url{https://huggingface.co/datasets/jamessyx/PathGen} \\
SPIDER & \url{https://huggingface.co/collections/histai/spider-models-and-datasets} \\
WSSS4LUAD & \url{https://wsss4luad.grand-challenge.org/} \\
\end{longtable}
\endgroup

%% file: extended_tables/pretraining/pretrain_datasets.tex
\begin{tableorg}[htbp]
\centering
\caption{Pretraining dataset composition. AS denotes anatomical site, and text denotes image-text annotations.}\label{tab:pretraining-dataset-composition}
\scriptsize
\setlength{\tabcolsep}{3.2pt}
\renewcommand{\arraystretch}{0.98}
\begin{tabular}{@{}llrrr@{}}
\toprule
Dataset & AS & \#Concept & \#Image & \#Text \\
\midrule
PathGen & 26 AS & 52 & 1,390,536 & 3,066,276 \\
SPIDER & 4 AS & 59 & 408,235 & 408,235 \\
ADPv2 & Colon & 33 & 17,520 & 171,262 \\
HunCRC & Colon & 6 & 96,809 & 97,994 \\
BCSS-WSSS & Breast & 4 & 23,422 & 39,968 \\
LUAD-HistoSeg & Lung & 4 & 16,678 & 29,919 \\
LC25000 & Colon, Lung & 3 & 25,000 & 25,000 \\
WSSS4LUAD & Lung & 3 & 10,091 & 15,490 \\
Chaoyang & Colon & 4 & 6,160 & 6,160 \\
BreaKHis & Breast & 8 & 1,995 & 1,995 \\
BreCaHAD & Breast & 4 & 162 & 401 \\
BACH & Breast & 4 & 400 & 400 \\
\bottomrule
\end{tabular}
\end{tableorg}

%% file: extended_tables/pretraining/pretrain_overview.tex
\begin{tableorg}[htbp]
\centering
\caption{Overview of pretraining data by anatomical site. Concept counts use histological structure-aware concept names, and text denotes image-text annotations.}\label{tab:pretraining-overview}
\scriptsize
\setlength{\tabcolsep}{5pt}
\renewcommand{\arraystretch}{0.90}
\begin{tabular}{@{}lrrr@{}}
\toprule
AS & \#Concept & \#Image & \#Text \\
\midrule
Colon & 93 & 286,550 & 552,509 \\
Lung & 56 & 223,055 & 488,004 \\
Breast & 78 & 258,630 & 448,745 \\
Kidney & 52 & 162,933 & 341,517 \\
Thyroid & 52 & 105,214 & 251,240 \\
Uterus & 50 & 104,018 & 231,953 \\
Skin & 66 & 177,820 & 195,000 \\
Head and neck & 48 & 81,646 & 184,867 \\
Prostate & 47 & 71,187 & 166,746 \\
Bladder & 52 & 72,774 & 149,962 \\
Liver & 50 & 62,212 & 134,993 \\
Cervix & 49 & 47,073 & 106,505 \\
Pancreas & 50 & 36,266 & 82,695 \\
Thorax & 14 & 78,307 & 78,307 \\
Rectum & 49 & 29,755 & 71,546 \\
Esophagus & 51 & 24,073 & 52,095 \\
Adrenal & 52 & 26,496 & 47,353 \\
Brain & 49 & 30,155 & 45,449 \\
Soft Tissue & 51 & 22,150 & 42,861 \\
Thymus & 48 & 19,958 & 37,758 \\
Stomach & 46 & 16,518 & 35,704 \\
Ovary & 47 & 13,462 & 28,339 \\
Testis & 48 & 13,522 & 24,969 \\
Eye & 47 & 12,504 & 22,972 \\
Pleura & 47 & 9,706 & 18,287 \\
Bile Duct & 47 & 7,087 & 15,653 \\
Lymphoid & 38 & 3,937 & 7,071 \\
\bottomrule
\end{tabular}
\end{tableorg}

%% file: extended_tables/datasets/downstream_sources.tex
\begingroup
\scriptsize
\setlength{\tabcolsep}{2.0pt}
\renewcommand{\arraystretch}{1.05}
\begin{longtable}{@{}p{0.18\textwidth}p{0.76\textwidth}@{}}
\caption{Downstream data sources for the 46 canonical benchmark datasets.}\label{tab:downstream-data-sources}\\
\toprule
Dataset & Link \\
\midrule
\endfirsthead
\multicolumn{2}{@{}l@{}}{\textit{Continued from previous page}} \\
\toprule
Dataset & Link \\
\midrule
\endhead
\midrule
\multicolumn{2}{r@{}}{\textit{Continued on the next page}} \\
\endfoot
\bottomrule
\endlastfoot
BCSS & \url{https://github.com/PathologyDataScience/BCSS} \\
CellBinDB & \url{https://db.cngb.org/data_resources/project/CNP0006370/} \\
CoCaHis & \url{https://cocahis.irb.hr/} \\
CoNIC & \url{https://conic-challenge.grand-challenge.org/} \\
CoNSeP & \url{https://github.com/vqdang/hover_net} \\
CPM & \url{https://drive.google.com/drive/folders/1l55cv3DuY-f7-JotDN7N5nbNnjbLWchK} \\
CRAG & \url{https://warwick.ac.uk/fac/cross_fac/tia/data/mildnet/} \\
CryoNuSeg & \url{https://www.kaggle.com/datasets/ipateam/segmentation-of-nuclei-in-cryosectioned-he-images} \\
\end{longtable}
\endgroup

%% file: extended_tables/datasets/downstream_overview.tex
\begingroup
\scriptsize
\setlength{\tabcolsep}{5pt}
\renewcommand{\arraystretch}{0.90}
\begin{longtable}{@{}lrrrr@{}}
\caption{Overview of downstream segmentation data by anatomical site. Concept counts use histological structure-aware concept names, and the HS column reports the number of histological structures.}\label{tab:downstream-overview}\\
\toprule
AS & \#HS & \#Concept & \#Image & \#Mask \\
\midrule
\endfirsthead
\multicolumn{5}{@{}l@{}}{\textit{Continued from previous page}} \\
\toprule
AS & \#HS & \#Concept & \#Image & \#Mask \\
\midrule
\endhead
\midrule
\multicolumn{5}{r@{}}{\textit{Continued on the next page}} \\
\endfoot
\bottomrule
\endlastfoot
Unspecified & 2 & 31 & 136,980 & 138,636 \\
Prostate & 2 & 10 & 117,764 & 123,426 \\
Breast & 2 & 66 & 23,025 & 45,279 \\
Colon & 2 & 28 & 26,713 & 42,733 \\
Lung & 2 & 34 & 5,907 & 10,609 \\
Skin & 2 & 14 & 1,445 & 3,285 \\
Oral & 1 & 2 & 3,282 & 3,282 \\
Kidney & 2 & 8 & 2,114 & 2,540 \\
Adrenal & 1 & 5 & 436 & 863 \\
Bile Duct & 1 & 5 & 395 & 861 \\
Head and neck & 2 & 8 & 447 & 830 \\
Stomach & 2 & 10 & 339 & 777 \\
Esophagus & 1 & 6 & 469 & 776 \\
Liver & 2 & 7 & 381 & 642 \\
Cervix & 1 & 5 & 259 & 536 \\
Thyroid & 1 & 5 & 221 & 510 \\
Pancreas & 1 & 6 & 272 & 481 \\
Testis & 1 & 5 & 201 & 440 \\
Uterus & 1 & 5 & 186 & 395 \\
Lymph Node & 1 & 3 & 320 & 346 \\
Bladder & 2 & 6 & 240 & 343 \\
Ovarian & 1 & 5 & 179 & 323 \\
Endometrium & 1 & 1 & 100 & 100 \\
Salivary & 1 & 1 & 44 & 44 \\
Fat & 1 & 1 & 42 & 42 \\
Spleen & 1 & 1 & 41 & 41 \\
Placenta & 1 & 1 & 40 & 40 \\
Tongue & 1 & 1 & 40 & 40 \\
Muscle & 1 & 1 & 37 & 37 \\
Heart & 1 & 1 & 28 & 28 \\
Brain & 1 & 1 & 24 & 24 \\
Cardia & 1 & 1 & 12 & 12 \\
Melanoma & 1 & 1 & 12 & 12 \\
Peritoneum & 1 & 1 & 12 & 12 \\
Pylorus & 1 & 1 & 12 & 12 \\
Rectum & 1 & 1 & 12 & 12 \\
Tonsile & 1 & 1 & 12 & 12 \\
Epiglottis & 1 & 1 & 11 & 11 \\
Umbilical & 1 & 1 & 11 & 11 \\
Jejunum & 1 & 1 & 10 & 10 \\
Femur & 1 & 1 & 6 & 6 \\
Thymus & 1 & 1 & 6 & 6 \\
\end{longtable}
\endgroup

%% file: extended_tables/finetuning/ft_datasets.tex
\begin{tableorg}[htbp]
\centering
\caption{Fine-tuning dataset overview by anatomical site. HS denotes the number of broad structure levels, tissue and cellular.}\label{tab:finetuning-dataset-overview}
\tiny
\setlength{\tabcolsep}{3.4pt}
\renewcommand{\arraystretch}{0.94}
\resizebox{0.98\textwidth}{!}{%
\begin{tabular}{llrrcc}
\toprule
Data Source & AS & \#HS & \#Concept & \#Image & \#Mask (\#Train/\#Test) \\
\midrule
\multicolumn{6}{l}{\textit{Internal}} \\
BCSS & Breast & 1 & 18 & 2,914 & 9,192 (7,322/1,870) \\
CoCaHis & Liver & 1 & 1 & 82 & 82 (58/24) \\
CoNIC & Colon & 1 & 6 & 4,841 & 19,332 (15,387/3,945) \\
CPM & Unspecified & 1 & 1 & 79 & 79 (63/16) \\
CRAG & Colon & 1 & 1 & 1,750 & 1,750 (1,429/321) \\
CryoNuSeg & Unspecified & 1 & 1 & 30 & 30 (24/6) \\
\bottomrule
\end{tabular}%
}
\end{tableorg}

%% file: extended_tables/finetuning/histological_structure_summary.tex
\begin{tableorg}[htbp]
\centering
\caption{Downstream annotations summarized by histological structure.}\label{tab:finetuning-histological-structure-summary}
\scriptsize
\setlength{\tabcolsep}{3.2pt}
\renewcommand{\arraystretch}{1.10}
\begin{tabular}{@{}lrrrr@{}}
\toprule
\textbf{HS} & \textbf{\#AS} & \textbf{\#Concept} & \textbf{\#Image} & \textbf{\#Mask} \\
\midrule
Tissue & 13 & 81 & 218,029 & 241,787 \\
Cellular & 40 & 60 & 106,209 & 136,638 \\
\bottomrule
\end{tabular}
\end{tableorg}

%% file: extended_tables/finetuning/concept_summary.tex
\begingroup
\scriptsize
\setlength{\tabcolsep}{2.5pt}
\renewcommand{\arraystretch}{0.98}
\begin{longtable}{@{}lrrr@{}}
\caption{Downstream annotations summarized by concept.}\label{tab:finetuning-concept-summary}\\
\toprule
\textbf{Concept} & \textbf{\#AS} & \textbf{\#Image} & \textbf{\#Mask} \\
\midrule
\endfirsthead
\multicolumn{4}{@{}l@{}}{\textit{Continued from previous page}} \\
\toprule
\textbf{Concept} & \textbf{\#AS} & \textbf{\#Image} & \textbf{\#Mask} \\
\midrule
\endhead
\midrule
\multicolumn{4}{r@{}}{\textit{Continued on the next page}} \\
\endfoot
\bottomrule
\endlastfoot
Epithelium & 2 & 46,446 & 46,446 \\
Gland & 3 & 36,326 & 36,326 \\
Smooth Muscle Cells & 1 & 30,122 & 30,122 \\
Prostate Healthy Glands & 1 & 25,333 & 25,333 \\
Prostate Cancer & 1 & 23,924 & 23,924 \\
Leukocytes cell & 1 & 22,318 & 22,318 \\
Red blood cells & 1 & 20,544 & 20,544 \\
Prostate Tumor & 1 & 18,406 & 18,406 \\
\end{longtable}
\endgroup

%% file: extended_tables/methods/methods_architecture.tex
\begin{table*}[htbp]
\centering
\caption{Model components and trainability by stage. T (trainable), F (frozen) and N/A (not used).}
\label{tab:methods-architecture}
\small
\resizebox{\textwidth}{!}{%
\begin{tabular}{@{}llccc@{}}
\toprule
Component & Origin & Pretraining & Semantic finetuning & Instance finetuning \\
\midrule
Vision transformer & SAM~3 & T & T (last 4 blocks) & F \\
Feature-pyramid neck & SAM~3 & T & T & F \\
Text transformer & SAM~3 & T & T & F \\
Image and text projections & \ModelName{} & T & N/A & N/A \\
Concept-conditioned pooling & \ModelName{} & T & N/A & N/A \\
Geometry encoder & SAM~3 & N/A & T & F \\
Transformer encoder & SAM~3 & N/A & T & F \\
Semantic pixel decoder and head & \ModelName{} & N/A & T & F \\
Instance pixel decoder and head & \ModelName{} & N/A & N/A & T \\
\bottomrule
\end{tabular}%
}
\end{table*}

%% file: extended_tables/methods/methods_implementation_configuration.tex
\clearpage
\begingroup
\small
\begin{longtable}{@{}>{\raggedright\arraybackslash}p{0.17\textwidth}>{\raggedright\arraybackslash}p{0.53\textwidth}>{\raggedright\arraybackslash}p{0.20\textwidth}@{}}
\caption{Key hyperparameters for \ModelName{} pretraining and segmentation finetuning. Training schedules are reported in Supplementary Table~\ref{tab:methods-training}.}\label{tab:methods-implementation}\\
\toprule
Stage & Hyperparameter & Value \\
\midrule
\endfirsthead
\multicolumn{3}{l}{\small\itshape Supplementary Table~\ref{tab:methods-implementation} continued}\\
\toprule
Stage & Hyperparameter & Value \\
\midrule
\endhead
\midrule
\multicolumn{3}{r}{\small\itshape Continued on next page}\\
\endfoot
\bottomrule
\endlastfoot
\multirow{12}{=}{Pretraining} & Contrastive logit scale (initial) & $1$ \\*
& Contrastive logit bias (initial) & $1$ \\*
& Curvature (initial) & $1$ \\*
& Curvature clipping range & $10^{-4}$--$10$ \\*
& Tangent-space scale (initial) & $0.05$ \\*
& Tangent-space scale clipping range & $10^{-4}$--$1$ \\*
& Cone aperture multiplier & $1$ \\*
& Cone minimum radius & $0.1$ \\*
& Hierarchy loss weight $\lambda$ & $0.1$ \\*
& AdamW weight decay & $0.1$ \\*
& Vision-backbone layer-wise learning-rate decay & $0.9$ \\*
& Hierarchy valid-step calibration count & $1{,}000$ \\
\midrule
\multirow{6}{=}{Semantic finetuning} & Point-prompt probability & $0.5$ \\*
& Box-prompt probability & $0.5$ \\*
& Focal loss $\alpha$ & $0.6$ \\*
& Focal loss $\gamma$ & $2$ \\*
& Focal loss weight & $20$ \\*
& Soft Dice loss weight & $30$ \\
\midrule
\multirow{8}{=}{Instance finetuning} & Decoder queries & $300$ \\*
& Focal matcher $\alpha$ & $0.25$ \\*
& Focal matcher $\gamma$ & $2$ \\*
& Classification matching cost & $2$ \\*
& Box matching cost & $5$ \\*
& GIoU matching cost & $2$ \\*
& Confidence threshold & $0.5$ \\*
& Mask NMS threshold & $0.7$ \\
\end{longtable}
\endgroup

%% file: extended_tables/methods/methods_training_configuration.tex
\begin{table*}[htbp]
\centering
\caption{Principal training configurations for \ModelName{}. Batch size denotes the global batch size. Non-backbone learning rate denotes the projection and pooling layers during pretraining and segmentation modules during finetuning.}
\label{tab:methods-training}
\small
\resizebox{\textwidth}{!}{%
\begin{tabular}{llllll}
\toprule
Stage & Epochs & Batch size & Non-backbone LR & Vision LR & Text LR \\
\midrule
Hierarchy pretraining & 30 & 512 & $1.0\times10^{-4}$ & $5.0\times10^{-5}$ & $1.0\times10^{-5}$ \\
Semantic finetuning & 20 & 512 & $8.0\times10^{-5}$ & $2.5\times10^{-5}$ & $5.0\times10^{-6}$ \\
Instance finetuning & 20 & 256 & $8.0\times10^{-5}$ & - & - \\
\bottomrule
\end{tabular}%
}
\end{table*}

%% file: extended_tables/finetuning/ft_internal.tex
\begin{tableorg}[htbp]
\centering
\caption{Internal fine-tuning Dice performance by dataset. Dataset rows show mean Dice with 95\% CIs, and the final row reports the average across datasets.}\label{tab:finetuning-internal}
\tiny
\setlength{\tabcolsep}{1.8pt}
\renewcommand{\arraystretch}{1.06}
\resizebox{0.98\textwidth}{!}{%
\begin{tabular}{lccccccc}
\toprule
Dataset & nnUNet & MedSAM & BiomedParse & PathSegmentor & VISTA-PATH & \ModelName{} & P-value \\
\midrule
\multirow{2}{*}{BCSS} & 0.523 & 0.497 & 0.610 & \underline{0.635} & 0.497 & \textbf{0.663} & \multirow{2}{*}{$<0.001$} \\
 & (0.506,0.539) & (0.483,0.512) & (0.596,0.625) & (0.621,0.651) & (0.481,0.512) & (0.649,0.676) &  \\[0.7pt]
\multirow{2}{*}{CoCaHis} & 0.724 & 0.474 & 0.816 & \underline{0.844} & 0.651 & \textbf{0.895} & \multirow{2}{*}{$<0.001$} \\
 & (0.633,0.809) & (0.347,0.599) & (0.783,0.848) & (0.815,0.869) & (0.576,0.719) & (0.873,0.910) &  \\[0.7pt]
\multirow{2}{*}{CoNIC} & 0.653 & 0.388 & 0.605 & \textbf{0.682} & 0.149 & \underline{0.675} & \multirow{2}{*}{-} \\
 & (0.645,0.660) & (0.381,0.395) & (0.597,0.613) & (0.674,0.689) & (0.144,0.154) & (0.668,0.682) &  \\[0.7pt]
\multirow{2}{*}{CPM} & \underline{0.839} & 0.661 & 0.751 & 0.803 & 0.451 & \textbf{0.871} & \multirow{2}{*}{$<0.001$} \\
\bottomrule
\end{tabular}%
}
\end{tableorg}

%% file: extended_tables/finetuning/internal_by_histological_structure.tex
\begingroup
\fontsize{6}{7.2}\selectfont
\setlength{\LTleft}{0.01\textwidth plus 1fil}
\setlength{\LTright}{0.01\textwidth plus 1fil}
\setlength{\tabcolsep}{1.4pt}
\renewcommand{\arraystretch}{1.04}
\begin{longtable}{@{\extracolsep{\fill}}p{0.20\textwidth}ccccccc@{}}
\caption{Internal Dice performance by histological structure. Values are sample-level arithmetic means, with the second line for each HS reporting the sample-level 95\% CI.}\label{tab:finetuning-performance-by-histological-structure}\\
\toprule
\textbf{HS} & nnUNet & MedSAM & BiomedParse & PathSegmentor & VISTA-PATH & \ModelName{} & P-value \\
\midrule
\endfirsthead
\multicolumn{8}{@{}l@{}}{\textit{Continued from previous page}} \\
\toprule
\textbf{HS} & nnUNet & MedSAM & BiomedParse & PathSegmentor & VISTA-PATH & \ModelName{} & P-value \\
\midrule
\endhead
\midrule
\multicolumn{8}{r@{}}{\textit{Continued on the next page}} \\
\endfoot
\bottomrule
\endlastfoot
Tissue & 0.668 & 0.715 & 0.751 & \underline{0.780} & 0.665 & \textbf{0.794} & $<0.001$ \\*
 & (0.665,0.672) & (0.712,0.717) & (0.748,0.753) & (0.777,0.783) & (0.662,0.667) & (0.792,0.797) &  \\
Cellular & 0.365 & 0.386 & 0.475 & \underline{0.527} & 0.156 & \textbf{0.546} & $<0.001$ \\*
 & (0.359,0.370) & (0.382,0.389) & (0.470,0.479) & (0.523,0.532) & (0.153,0.159) & (0.541,0.549) &  \\
\end{longtable}
\endgroup

%% file: extended_tables/finetuning/internal_by_concept.tex
\begingroup
\fontsize{6}{7.2}\selectfont
\setlength{\LTleft}{0.01\textwidth plus 1fil}
\setlength{\LTright}{0.01\textwidth plus 1fil}
\setlength{\tabcolsep}{1.4pt}
\renewcommand{\arraystretch}{1.04}
\begin{longtable}{@{\extracolsep{\fill}}>{\raggedright\arraybackslash}p{0.22\textwidth}ccccccc@{}}
\caption{Internal Dice performance by concept. Values are arithmetic means across samples, with sample-level 95\% confidence intervals reported on the second line. Only concepts with at least five samples are shown.}\label{tab:finetuning-performance-by-concept}\\
\toprule
\textbf{Concept} & nnUNet & MedSAM & BiomedParse & PathSegmentor & VISTA-PATH & \ModelName{} & P-value \\
\midrule
\endfirsthead
\multicolumn{8}{@{}l@{}}{\textit{Continued from previous page}} \\
\toprule
\textbf{Concept} & nnUNet & MedSAM & BiomedParse & PathSegmentor & VISTA-PATH & \ModelName{} & P-value \\
\midrule
\endhead
\midrule
\multicolumn{8}{r@{}}{\textit{Continued on the next page}} \\
\endfoot
\bottomrule
\endlastfoot
\multirow{2}{=}{\raggedright Prostate Healthy Glands} & 0.676 & \underline{0.776} & 0.737 & 0.765 & 0.681 & \textbf{0.781} & $<0.05$ \\*
 & (0.667,0.684) & (0.770,0.782) & (0.729,0.745) & (0.758,0.772) & (0.673,0.688) & (0.774,0.788) &  \\
\multirow{2}{=}{\raggedright Gland} & 0.881 & 0.860 & \underline{0.883} & 0.881 & 0.805 & \textbf{0.898} & $<0.001$ \\*
 & (0.878,0.883) & (0.858,0.862) & (0.880,0.885) & (0.879,0.884) & (0.802,0.808) & (0.896,0.900) &  \\
\multirow{2}{=}{\raggedright Tumor} & 0.735 & 0.829 & 0.840 & \underline{0.858} & 0.757 & \textbf{0.863} & $<0.001$ \\*
 & (0.728,0.743) & (0.824,0.834) & (0.835,0.845) & (0.853,0.863) & (0.752,0.762) & (0.859,0.869) &  \\
\multirow{2}{=}{\raggedright Epithelium} & 0.682 & 0.675 & 0.836 & \underline{0.842} & 0.775 & \textbf{0.853} & $<0.001$ \\*
 & (0.672,0.690) & (0.667,0.684) & (0.831,0.842) & (0.837,0.847) & (0.769,0.781) & (0.848,0.859) &  \\
\end{longtable}
\endgroup

%% file: extended_tables/finetuning/ft_external.tex
\begin{tableorg}[htbp]
\centering
\caption{External Dice performance by dataset. Dataset rows show mean Dice with 95\% CIs, and the final row reports the average across datasets.}\label{tab:finetuning-external}
\tiny
\setlength{\tabcolsep}{1.8pt}
\renewcommand{\arraystretch}{1.06}
\resizebox{0.98\textwidth}{!}{%
\begin{tabular}{lcccccc}
\toprule
Dataset & MedSAM & BiomedParse & PathSegmentor & VISTA-PATH & \ModelName{} & P-value \\
\midrule
\multirow{2}{*}{CellBinDB} & 0.623 & \underline{0.664} & 0.609 & 0.220 & \textbf{0.841} & \multirow{2}{*}{$<0.001$} \\
 & (0.605,0.640) & (0.647,0.682) & (0.589,0.629) & (0.200,0.242) & (0.834,0.847) &  \\[0.7pt]
\multirow{2}{*}{CoNSeP} & 0.223 & 0.246 & \underline{0.256} & 0.108 & \textbf{0.542} & \multirow{2}{*}{$<0.001$} \\
 & (0.192,0.261) & (0.202,0.292) & (0.205,0.308) & (0.083,0.133) & (0.499,0.586) &  \\[0.7pt]
\multirow{2}{*}{CytoNuke} & \underline{0.536} & 0.198 & 0.349 & 0.481 & \textbf{0.582} & \multirow{2}{*}{$<0.05$} \\
 & (0.512,0.560) & (0.152,0.250) & (0.297,0.403) & (0.456,0.503) & (0.544,0.615) &  \\[0.7pt]
\multirow{2}{*}{EBHI-SEG} & 0.632 & 0.608 & 0.492 & \underline{0.719} & \textbf{0.921} & \multirow{2}{*}{$<0.001$} \\
\bottomrule
\end{tabular}%
}
\end{tableorg}

%% file: extended_tables/finetuning/external_by_histological_structure.tex
\begingroup
\fontsize{6}{7.2}\selectfont
\setlength{\LTleft}{0.01\textwidth plus 1fil}
\setlength{\LTright}{0.01\textwidth plus 1fil}
\setlength{\tabcolsep}{1.4pt}
\renewcommand{\arraystretch}{1.04}
\begin{longtable}{@{\extracolsep{\fill}}p{0.20\textwidth}cccccc@{}}
\caption{External Dice performance by tissue and cellular structure levels. Values are sample-level arithmetic means, with 95\% CIs reported on the second line.}\label{tab:finetuning-external-performance-by-histological-structure}\\
\toprule
\textbf{HS} & MedSAM & BiomedParse & PathSegmentor & VISTA-PATH & \ModelName{} & P-value \\
\midrule
\endfirsthead
\multicolumn{7}{@{}l@{}}{\textit{Continued from previous page}} \\
\toprule
\textbf{HS} & MedSAM & BiomedParse & PathSegmentor & VISTA-PATH & \ModelName{} & P-value \\
\midrule
\endhead
\midrule
\multicolumn{7}{r@{}}{\textit{Continued on the next page}} \\
\endfoot
\bottomrule
\endlastfoot
Tissue & 0.579 & 0.480 & 0.458 & \underline{0.602} & \textbf{0.826} & $<0.001$ \\*
 & (0.573,0.586) & (0.471,0.488) & (0.451,0.465) & (0.597,0.608) & (0.822,0.830) &  \\
Cellular & 0.391 & 0.317 & \underline{0.391} & 0.345 & \textbf{0.637} & $<0.001$ \\*
 & (0.383,0.399) & (0.307,0.326) & (0.382,0.401) & (0.338,0.352) & (0.632,0.643) &  \\
\end{longtable}
\endgroup

%% file: extended_tables/finetuning/external_by_concept.tex
\begingroup
\fontsize{6}{7.2}\selectfont
\setlength{\LTleft}{0.01\textwidth plus 1fil}
\setlength{\LTright}{0.01\textwidth plus 1fil}
\setlength{\tabcolsep}{1.4pt}
\renewcommand{\arraystretch}{1.04}
\begin{longtable}{@{\extracolsep{\fill}}>{\raggedright\arraybackslash}p{0.22\textwidth}cccccc@{}}
\caption{External Dice performance by concept. Values are sample-level arithmetic means. The second line reports the sample-level 95\% CI. Only concepts with at least five samples are shown.}\label{tab:finetuning-external-performance-by-concept}\\
\toprule
\textbf{Concept} & MedSAM & BiomedParse & PathSegmentor & VISTA-PATH & \ModelName{} & P-value \\
\midrule
\endfirsthead
\multicolumn{7}{@{}l@{}}{\textit{Continued from previous page}} \\
\toprule
\textbf{Concept} & MedSAM & BiomedParse & PathSegmentor & VISTA-PATH & \ModelName{} & P-value \\
\midrule
\endhead
\midrule
\multicolumn{7}{r@{}}{\textit{Continued on the next page}} \\
\endfoot
\bottomrule
\endlastfoot
\multirow{2}{=}{\raggedright Tumor} & \underline{0.618} & 0.369 & 0.468 & 0.586 & \textbf{0.885} & $<0.001$ \\*
 & (0.608,0.627) & (0.355,0.383) & (0.460,0.476) & (0.577,0.595) & (0.880,0.890) &  \\
\multirow{2}{=}{\raggedright Blood Vessel} & \underline{0.482} & 0.172 & 0.101 & 0.380 & \textbf{0.738} & $<0.001$ \\*
 & (0.459,0.503) & (0.161,0.182) & (0.092,0.112) & (0.364,0.395) & (0.724,0.751) &  \\
\multirow{2}{=}{\raggedright Invasive Ductal Carcinoma} & 0.497 & \underline{0.749} & 0.711 & 0.705 & \textbf{0.767} & $<0.01$ \\*
 & (0.479,0.515) & (0.735,0.764) & (0.692,0.728) & (0.695,0.714) & (0.755,0.778) &  \\
\multirow{2}{=}{\raggedright Lymphoid Aggregate} & 0.481 & \underline{0.536} & 0.401 & 0.502 & \textbf{0.584} & $<0.001$ \\*
 & (0.463,0.498) & (0.521,0.551) & (0.384,0.419) & (0.485,0.518) & (0.569,0.599) &  \\
\end{longtable}
\endgroup

%% file: extended_tables/finetuning/ft_irregularity.tex
\begin{tableorg}[htbp]
\centering
\caption{Segmentation performance across increasing irregularity deciles. Values are sample-level arithmetic means within shared equal-frequency intervals.}\label{tab:finetuning-irregularity-intervals}
\scriptsize
\setlength{\tabcolsep}{3.2pt}
\renewcommand{\arraystretch}{1.04}
\resizebox{0.98\textwidth}{!}{%
\begin{tabular}{@{}lrcccccc@{}}
\toprule
Interval & Avg. Irregularity & MedSAM & BiomedParse & PathSegmentor & VISTA-PATH & \ModelName{} & \#Sample \\
\midrule
{[0.21,0.34)} & 0.245 & 0.921 & 0.935 & \underline{0.939} & 0.821 & \textbf{0.951} & 5,477 \\
{[0.34,0.46)} & 0.413 & \underline{0.812} & 0.775 & 0.781 & 0.730 & \textbf{0.846} & 5,476 \\
{[0.46,0.53)} & 0.500 & \underline{0.773} & 0.736 & 0.748 & 0.701 & \textbf{0.822} & 5,477 \\
{[0.53,0.59)} & 0.563 & \underline{0.761} & 0.725 & 0.744 & 0.674 & \textbf{0.810} & 5,476 \\
{[0.59,0.65)} & 0.621 & \underline{0.742} & 0.700 & 0.718 & 0.647 & \textbf{0.781} & 5,470 \\
{[0.65,0.72)} & 0.683 & 0.711 & 0.688 & \underline{0.714} & 0.629 & \textbf{0.762} & 5,483 \\
{[0.72,0.79)} & 0.752 & 0.658 & 0.675 & \underline{0.701} & 0.609 & \textbf{0.746} & 5,476 \\
{[0.79,0.86)} & 0.825 & 0.572 & 0.649 & \underline{0.669} & 0.566 & \textbf{0.712} & 5,477 \\
{[0.86,0.94)} & 0.904 & 0.471 & 0.641 & \underline{0.660} & 0.542 & \textbf{0.727} & 5,476 \\
{[0.94,1.00)} & 0.972 & 0.512 & 0.560 & 0.622 & \underline{0.631} & \textbf{0.836} & 5,477 \\
\bottomrule
\end{tabular}%
}
\end{tableorg}

%% file: extended_tables/finetuning/ft_size.tex
\begin{tableorg}[htbp]
\centering
\caption{Segmentation performance across increasing instance size deciles. Values are sample-level arithmetic means within shared equal-frequency intervals.}\label{tab:finetuning-instance-size-intervals}
\scriptsize
\setlength{\tabcolsep}{3.2pt}
\renewcommand{\arraystretch}{1.04}
\resizebox{0.98\textwidth}{!}{%
\begin{tabular}{@{}lrcccccc@{}}
\toprule
Interval & Avg. Instance size & MedSAM & BiomedParse & PathSegmentor & VISTA-PATH & \ModelName{} & \#Sample \\
\midrule
{[2.835e-05,6.256e-04)} & 0.0004581 & 0.393 & 0.516 & \underline{0.536} & 0.115 & \textbf{0.686} & 754 \\
{[6.256e-04,8.24e-04)} & 0.0007259 & 0.378 & 0.596 & \textbf{0.679} & 0.105 & \underline{0.675} & 762 \\
{[8.24e-04,1.014e-03)} & 0.0009148 & 0.348 & 0.612 & \textbf{0.693} & 0.111 & \underline{0.686} & 761 \\
{[1.014e-03,1.274e-03)} & 0.001131 & 0.310 & 0.608 & \underline{0.661} & 0.158 & \textbf{0.683} & 759 \\
{[1.274e-03,1.706e-03)} & 0.00147 & 0.364 & 0.671 & \underline{0.708} & 0.242 & \textbf{0.731} & 758 \\
{[1.706e-03,2.487e-03)} & 0.002034 & 0.464 & 0.712 & \underline{0.735} & 0.330 & \textbf{0.750} & 759 \\
{[2.487e-03,4.279e-03)} & 0.003372 & 0.563 & 0.633 & \underline{0.661} & 0.283 & \textbf{0.682} & 759 \\
{[4.279e-03,6.156e-03)} & 0.005203 & 0.625 & 0.657 & \underline{0.662} & 0.308 & \textbf{0.682} & 759 \\
{[6.156e-03,8.979e-03)} & 0.007421 & 0.637 & 0.678 & \underline{0.682} & 0.397 & \textbf{0.714} & 759 \\
{[8.979e-03,6.369e-02)} & 0.01261 & 0.685 & \underline{0.709} & 0.705 & 0.522 & \textbf{0.762} & 759 \\
\bottomrule
\end{tabular}%
}
\end{tableorg}

%% file: extended_tables/finetuning/ft_density.tex
\begin{tableorg}[htbp]
\centering
\caption{Segmentation performance across increasing instance density deciles. Values are sample-level arithmetic means within shared equal-frequency intervals.}\label{tab:finetuning-instance-density-intervals}
\scriptsize
\setlength{\tabcolsep}{3.2pt}
\renewcommand{\arraystretch}{1.04}
\resizebox{0.98\textwidth}{!}{%
\begin{tabular}{@{}lrcccccc@{}}
\toprule
Interval & Avg. Instance density & MedSAM & BiomedParse & PathSegmentor & VISTA-PATH & \ModelName{} & \#Sample \\
\midrule
{[0.74,3.9)} & 2.485 & 0.523 & 0.501 & \underline{0.536} & 0.095 & \textbf{0.565} & 759 \\
{[3.9,5.9)} & 4.942 & 0.537 & 0.605 & \textbf{0.651} & 0.234 & \underline{0.647} & 759 \\
{[5.9,7.4)} & 6.699 & 0.557 & 0.666 & \underline{0.691} & 0.323 & \textbf{0.699} & 759 \\
{[7.4,9.2)} & 8.258 & 0.549 & 0.668 & \underline{0.687} & 0.327 & \textbf{0.710} & 759 \\
{[9.2,11)} & 10.204 & 0.483 & 0.632 & \underline{0.672} & 0.271 & \textbf{0.686} & 758 \\
{[11,14)} & 12.369 & 0.429 & 0.626 & \underline{0.672} & 0.241 & \textbf{0.701} & 759 \\
{[14,17)} & 15.048 & 0.403 & 0.676 & \underline{0.722} & 0.215 & \textbf{0.733} & 759 \\
{[17,20)} & 18.153 & 0.415 & 0.708 & \underline{0.737} & 0.261 & \textbf{0.771} & 759 \\
{[20,24)} & 21.839 & 0.435 & 0.709 & \underline{0.731} & 0.320 & \textbf{0.782} & 759 \\
{[24,2.6e+02)} & 34.918 & 0.437 & 0.604 & \underline{0.625} & 0.281 & \textbf{0.758} & 759 \\
\bottomrule
\end{tabular}%
}
\end{tableorg}

%% file: extended_tables/finetuning/ft_prompts.tex
\clearpage
\begingroup
\scriptsize
\setlength{\tabcolsep}{3.0pt}
\renewcommand{\arraystretch}{1.00}
\begin{longtable}{@{}lllcr@{}}
\caption{Prompt efficiency by histological structure. Values are sample-level mean Dice scores with 95\% sample-bootstrap CIs. Approximate sample-weighted average instance counts are reported for the MedSAM Instance Box setting. Prompt abbreviations are T (text), UB (union box), IB (instance box) and P-$k$ ($k$ point prompts).}\label{tab:finetuning-prompt-analysis}\\
\toprule
HS & Model & Prompt & Mean Dice (95\% CI) & Avg. instances \\
\midrule
\endfirsthead
\multicolumn{5}{@{}l@{}}{\textit{Continued from previous page}} \\
\toprule
HS & Model & Prompt & Mean Dice (95\% CI) & Avg. instances \\
\midrule
\endhead
\midrule
\multicolumn{5}{r@{}}{\textit{Continued on the next page}} \\
\endfoot
\bottomrule
\endlastfoot
\multirow{12}{*}{Overall} & \multirow{1}{*}{BiomedParse} & T & 0.635 (0.632,0.637) & \multirow{12}{*}{38} \\
\cmidrule{2-4}
 & \multirow{2}{*}{MedSAM} & UB & 0.608 (0.605,0.610) &  \\
 &  & IB & 0.760 (0.758,0.762) &  \\
\cmidrule{2-4}
 & \multirow{1}{*}{PathSegmentor} & T & 0.666 (0.663,0.668) &  \\
\cmidrule{2-4}
 & \multirow{2}{*}{VISTA-PATH} & T & 0.526 (0.523,0.528) &  \\
 &  & UB & 0.549 (0.546,0.551) &  \\
\cmidrule{2-4}
 & \multirow{6}{*}{\ModelName{}} & T & 0.734 (0.732,0.735) &  \\
 &  & P-1 & 0.778 (0.776,0.780) &  \\
\end{longtable}
\endgroup

%% file: extended_tables/finetuning/ft_pastel_prompt_internal.tex
\begingroup
\fontsize{6}{7.2}\selectfont
\setlength{\LTleft}{0.01\textwidth plus 1fil}
\setlength{\LTright}{0.01\textwidth plus 1fil}
\setlength{\tabcolsep}{2.4pt}
\renewcommand{\arraystretch}{1.06}
\begin{longtable}{@{\extracolsep{\fill}}lcccccc@{}}
\caption{\ModelName{} internal dataset Dice performance under each prompt setting. Values are mean Dice, with the second line reporting the 95\% CI.}\label{tab:pastel-prompt-internal}\\
\toprule
Dataset & Text only & +1 Point & +2 Point & +5 Point & +10 Point & +Union Box \\
\midrule
\endfirsthead
\multicolumn{7}{@{}l@{}}{\textit{Continued from previous page}} \\
\toprule
Dataset & Text only & +1 Point & +2 Point & +5 Point & +10 Point & +Union Box \\
\midrule
\endhead
\midrule
\multicolumn{7}{r@{}}{\textit{Continued on the next page}} \\
\endfoot
\bottomrule
\endlastfoot
\multirow{2}{*}{BCSS} & 0.663 & 0.723 & 0.750 & 0.790 & 0.811 & 0.770 \\
 & (0.649,0.676) & (0.711,0.733) & (0.739,0.759) & (0.782,0.798) & (0.803,0.818) & (0.760,0.779) \\
\multirow{2}{*}{CoCaHis} & 0.895 & 0.894 & 0.894 & 0.895 & 0.877 & 0.901 \\
 & (0.873,0.910) & (0.874,0.909) & (0.875,0.910) & (0.874,0.911) & (0.830,0.908) & (0.888,0.913) \\
\multirow{2}{*}{CoNIC} & 0.675 & 0.727 & 0.758 & 0.803 & 0.827 & 0.762 \\
 & (0.668,0.682) & (0.722,0.731) & (0.754,0.762) & (0.800,0.805) & (0.825,0.829) & (0.758,0.766) \\
\multirow{2}{*}{CPM} & 0.871 & 0.872 & 0.872 & 0.873 & 0.874 & 0.868 \\
 & (0.860,0.882) & (0.862,0.882) & (0.862,0.882) & (0.863,0.884) & (0.865,0.885) & (0.855,0.880) \\
\end{longtable}
\endgroup

%% file: extended_tables/finetuning/ft_pastel_prompt_external.tex
\begingroup
\fontsize{6}{7.2}\selectfont
\setlength{\LTleft}{0.01\textwidth plus 1fil}
\setlength{\LTright}{0.01\textwidth plus 1fil}
\setlength{\tabcolsep}{2.4pt}
\renewcommand{\arraystretch}{1.06}
\begin{longtable}{@{\extracolsep{\fill}}lcccccc@{}}
\caption{\ModelName{} external dataset Dice performance under each prompt setting. Values are mean Dice, with the second line reporting the 95\% CI.}\label{tab:pastel-prompt-external}\\
\toprule
Dataset & Text only & +1 Point & +2 Point & +5 Point & +10 Point & +Union Box \\
\midrule
\endfirsthead
\multicolumn{7}{@{}l@{}}{\textit{Continued from previous page}} \\
\toprule
Dataset & Text only & +1 Point & +2 Point & +5 Point & +10 Point & +Union Box \\
\midrule
\endhead
\midrule
\multicolumn{7}{r@{}}{\textit{Continued on the next page}} \\
\endfoot
\bottomrule
\endlastfoot
\multirow{2}{*}{CellBinDB} & 0.841 & 0.848 & 0.848 & 0.847 & 0.843 & 0.846 \\
 & (0.835,0.848) & (0.844,0.852) & (0.844,0.852) & (0.843,0.851) & (0.839,0.848) & (0.842,0.850) \\
\multirow{2}{*}{CoNSeP} & 0.542 & 0.584 & 0.613 & 0.657 & 0.677 & 0.636 \\
 & (0.496,0.589) & (0.544,0.624) & (0.578,0.648) & (0.627,0.687) & (0.651,0.703) & (0.603,0.670) \\
\multirow{2}{*}{CytoNuke} & 0.582 & 0.675 & 0.708 & 0.737 & 0.751 & 0.684 \\
 & (0.547,0.617) & (0.650,0.700) & (0.689,0.728) & (0.723,0.752) & (0.737,0.764) & (0.659,0.708) \\
\multirow{2}{*}{EBHI-SEG} & 0.921 & 0.923 & 0.925 & 0.928 & 0.930 & 0.923 \\
 & (0.919,0.923) & (0.921,0.925) & (0.923,0.926) & (0.927,0.930) & (0.929,0.931) & (0.921,0.925) \\
\end{longtable}
\endgroup

%% file: extended_tables/nuclear_classification/nuclear_classification_benchmark.tex
\begin{tableorg}[p]
\centering
\caption{Nuclear instance segmentation and classification benchmark comparing \ModelName{} with HoVer-Net. Released HoVer-Net checkpoints were used for all datasets. The table reports class-specific F1 and mPQ. Values are dataset-level scores, and $n$ is the number of test images. See Supplementary Note~2 for the evaluation definitions.}\label{tab:instance-segmentation-reference}
\scriptsize
\setlength{\tabcolsep}{3pt}
\renewcommand{\arraystretch}{1.14}
\resizebox{\textwidth}{!}{%
\begin{tabular}{@{}lccccccc@{}}
\toprule
\multicolumn{8}{@{}l}{\textbf{PanNuke} ($n=1484$ images)}\\
Model & mPQ & \shortstack{F1\\Neoplastic} & \shortstack{F1\\Epithelial} & \shortstack{F1\\Inflammatory} & \shortstack{F1\\Connective} & \shortstack{F1\\Dead} &  \\
\midrule
\ModelName{} & 0.447 & 0.541 & 0.446 & 0.551 & 0.544 & 0.177 &  \\
HoVer-Net & 0.454 & 0.616 & 0.527 & 0.501 & 0.459 & 0.190 &  \\
\addlinespace[7pt]
\multicolumn{8}{@{}l}{\textbf{CoNSeP} ($n=14$ images)}\\
Model & mPQ & \shortstack{F1\\Inflammatory} & \shortstack{F1\\Epithelial} & \shortstack{F1\\Spindle} &  &  &  \\
\midrule
\ModelName{} & 0.456 & 0.691 & 0.591 & 0.506 &  &  &  \\
HoVer-Net & 0.441 & 0.635 & 0.586 & 0.489 &  &  &  \\
\addlinespace[7pt]
\multicolumn{8}{@{}l}{\textbf{MoNuSAC} ($n=78$ images)}\\
Model & mPQ & \shortstack{F1\\Epithelial} & \shortstack{F1\\Lymphocyte} & \shortstack{F1\\Macrophage} & \shortstack{F1\\Neutrophil} &  &  \\
\midrule
\ModelName{} & 0.556 & 0.753 & 0.788 & 0.539 & 0.602 &  &  \\
HoVer-Net & 0.541 & 0.791 & 0.857 & 0.359 & 0.723 &  &  \\
\addlinespace[7pt]
\multicolumn{8}{@{}l}{\textbf{CoNIC} ($n=981$ images)}\\
Model & mPQ & \shortstack{F1\\Neutrophil} & \shortstack{F1\\Epithelial} & \shortstack{F1\\Lymphocyte} & \shortstack{F1\\Plasma} & \shortstack{F1\\Eosinophil} & \shortstack{F1\\Connective} \\
\midrule
\ModelName{} & 0.517 & 0.458 & 0.773 & 0.767 & 0.573 & 0.526 & 0.694 \\
HoVer-Net & 0.554 & 0.513 & 0.750 & 0.777 & 0.643 & 0.659 & 0.702 \\
\addlinespace[7pt]
\bottomrule
\end{tabular}}
\end{tableorg}

%% file: extended_tables/biomarkers/lasso_performance.tex
\clearpage
\begingroup
\fontsize{9}{11}\selectfont
\setlength{\tabcolsep}{2pt}
\renewcommand{\arraystretch}{1.15}
\begin{longtable}{@{}>{\raggedright\arraybackslash}p{0.30\linewidth}>{\centering\arraybackslash}p{0.32\linewidth}>{\centering\arraybackslash}p{0.32\linewidth}@{}}
\caption{Downstream model performance across 16 clinical tasks. Values are estimates (95\% CI).}\label{tab:lasso-performance}\\
\toprule
Task & Internal & External\\
\midrule
\endfirsthead
\multicolumn{3}{@{}l@{}}{\textit{Supplementary Table~\ref{tab:lasso-performance} continued}}\\
\toprule
Task & Internal & External\\
\midrule
\endhead
\midrule
\multicolumn{3}{r@{}}{\textit{Continued on the next page}}\\
\endfoot
\bottomrule
\endlastfoot
\multicolumn{3}{@{}l}{\textbf{Classification (AUROC)}}\\*
BRCA-ER & 0.893 (0.835--0.940) & 0.809 (0.786--0.831)\\[2pt]
BRCA-PR & 0.827 (0.761--0.887) & 0.839 (0.817--0.857)\\[2pt]
BRCA-HER2 & 0.751 (0.608--0.869) & 0.753 (0.724--0.779)\\[2pt]
BRCA-subtype & 0.771 (0.696--0.835) & 0.758 (0.743--0.773)\\[2pt]
CRC-BRAF & 0.894 (0.810--0.955) & 0.759 (0.665--0.842)\\[2pt]
CRC-MMR & 0.838 (0.738--0.922) & 0.793 (0.738--0.849)\\[2pt]
CRC-TNM-T & 0.803 (0.715--0.879) & 0.848 (0.811--0.880)\\[2pt]
CRC-TNM-N & 0.741 (0.670--0.804) & 0.760 (0.728--0.787)\\[2pt]
CRC-TNM & 0.749 (0.689--0.806) & 0.770 (0.738--0.798)\\[2pt]
\midrule
\multicolumn{3}{@{}l}{\textbf{Survival (C-index)}}\\*
BRCA-OS & --- & 0.721 (0.649--0.791)\\[2pt]
BRCA-DFS & --- & 0.661 (0.594--0.723)\\[2pt]
CRC-OS & 0.701 (0.638--0.767) & 0.674 (0.588--0.758)\\[2pt]
THCA-OS & --- & 0.761 (0.663--0.852)\\[2pt]
THCA-DFS & --- & 0.711 (0.665--0.763)\\[2pt]
STAD-OS & 0.657 (0.588--0.731) & 0.685 (0.604--0.761)\\[2pt]
STAD-DFS & 0.613 (0.508--0.716) & 0.666 (0.613--0.720)\\[2pt]
\end{longtable}
\endgroup

%% file: extended_tables/biomarkers/biomarker_features.tex
\clearpage
\begin{landscape}
\pagestyle{empty}
\AddToHook{shipout/foreground}[c27-landscape-page-number]{%
  \put(0,0){%
    \hspace*{\dimexpr\paperwidth-28pt\relax}%
    \raisebox{-.5\paperheight}{%
      \makebox[0pt][c]{\rotatebox[origin=c]{90}{\normalfont\normalsize\thepage}}%
    }%
  }%
}
\begingroup
\footnotesize
\setlength{\tabcolsep}{2pt}
\renewcommand{\arraystretch}{1.15}
\begin{longtable}{@{}>{\raggedright\arraybackslash}p{0.34\linewidth}>{\raggedright\arraybackslash}p{0.10\linewidth}>{\raggedright\arraybackslash}p{0.10\linewidth}>{\raggedright\arraybackslash}p{0.10\linewidth}>{\raggedright\arraybackslash}p{0.10\linewidth}>{\raggedright\arraybackslash}p{0.10\linewidth}>{\raggedright\arraybackslash}p{0.10\linewidth}@{}}
\caption{\textbf{Pathomic biomarkers from exploratory discovery.} Effects are odds ratios (ORs) or hazard ratios (HRs) per interquartile-range increase in each feature. For panels with at least ten nonzero features, the ten features with the largest absolute log ORs or log HRs in the development cohorts were shortlisted. All these features were shortlisted for panels with fewer than ten. The table reports the shortlisted features after excluding those with opposite effect directions in all cohorts. Within each panel, rows are ordered by decreasing development OR or HR.}\label{tab:lasso-biomarker-features}\\
\toprule
Feature & \multicolumn{3}{c}{Development} & \multicolumn{3}{c}{External}\\
\cmidrule(lr){2-4}\cmidrule(l){5-7}
 & OR/HR & $P$ & FDR $P$ & OR/HR & $P$ & FDR $P$\\
\midrule
\endfirsthead
\multicolumn{7}{@{}l@{}}{\textit{Supplementary Table~\ref{tab:lasso-biomarker-features} continued}}\\
\toprule
Feature & \multicolumn{3}{c}{Development} & \multicolumn{3}{c}{External}\\
\cmidrule(lr){2-4}\cmidrule(l){5-7}
 & OR/HR & $P$ & FDR $P$ & OR/HR & $P$ & FDR $P$\\
\midrule
\endhead
\midrule
\multicolumn{7}{r@{}}{\textit{Continued on the next page}}\\
\endfoot
\bottomrule
\endlastfoot
\multicolumn{7}{@{}l}{\textbf{BRCA-ER}}\\*
1. TUM cells / NEU in TUM & 8.166 & $4.48\times10^{-51}$ & $6.57\times10^{-48}$ & 3.422 & $3.82\times10^{-48}$ & $3.51\times10^{-46}$\\[2pt]
2. EPI cells / NEU in EPI & 4.311 & $1.61\times10^{-32}$ & $1.08\times10^{-30}$ & 2.782 & $1.50\times10^{-36}$ & $5.36\times10^{-35}$\\[2pt]
3. TUM cells / NEU in EPI & 3.985 & $1.14\times10^{-30}$ & $6.98\times10^{-29}$ & 2.608 & $4.26\times10^{-34}$ & $1.10\times10^{-32}$\\[2pt]
4. Mean nearest LYM $\rightarrow$ LYM distance (STR, 80 $\mu$m) & 3.649 & $2.20\times10^{-25}$ & $5.87\times10^{-24}$ & 2.744 & $5.06\times10^{-30}$ & $1.08\times10^{-28}$\\[2pt]
5. Mean nearest LYM $\rightarrow$ LYM distance (STR, 40 $\mu$m) & 3.324 & $1.12\times10^{-25}$ & $3.28\times10^{-24}$ & 2.973 & $5.17\times10^{-33}$ & $1.27\times10^{-31}$\\[2pt]
6. Mean nearest plasma $\rightarrow$ LYM distance (STR, 80 $\mu$m) & 3.110 & $4.13\times10^{-22}$ & $6.32\times10^{-21}$ & 3.018 & $4.09\times10^{-34}$ & $1.07\times10^{-32}$\\[2pt]
7. LYM density around LYM in STR (80 $\mu$m) & 0.332 & $4.00\times10^{-25}$ & $1.01\times10^{-23}$ & 0.379 & $1.95\times10^{-29}$ & $4.04\times10^{-28}$\\
\end{longtable}
\endgroup
\end{landscape}
\RemoveFromHook{shipout/foreground}[c27-landscape-page-number]

%% file: extended_tables/biomarkers/clinical_cohort_counts.tex
\begin{table}[!htbp]
\centering
\caption{Cases and whole-slide images by clinical cohort.}
\label{tab:clinical-cohort-counts}
\begin{tabular}{@{}llrr@{}}
\toprule
Cancer & Cohort & Cases & Slides \\
\midrule
Breast & TCGA-BRCA & 1,054 & 1,124 \\
 & CPTAC-BRCA & 115 & 378 \\
 & SDPH-BRCA & 79 & 79 \\
 & ZJ1-BRCA-A & 170 & 373 \\
 & ZJ1-BRCA-B & 2,032 & 3,274 \\
\addlinespace
Colorectal & TCGA-COAD & 433 & 441 \\
 & TCGA-READ & 155 & 156 \\
 & CPTAC-COAD & 110 & 229 \\
 & ARGO-CRC & 608 & 2,723 \\
 & Fuzhou-CRC & 460 & 460 \\
 & Nanfang-CRC & 1,008 & 1,086 \\
\addlinespace
Thyroid & TCGA-THCA & 506 & 519 \\
 & ZJ1-THCA & 721 & 721 \\
\addlinespace
Gastric & TCGA-STAD & 370 & 395 \\
 & YN1-Gastric & 260 & 260 \\
 & YN3-Gastric & 320 & 320 \\
 & Nanfang-Gastric & 462 & 540 \\
\midrule
\multicolumn{2}{@{}l}{\textbf{Total}} & \textbf{8,863} & \textbf{13,078} \\
\bottomrule
\end{tabular}
\end{table}